\documentclass[10pt,twocolumn,letterpaper]{article}

\usepackage[pagenumbers]{cvpr}

\usepackage[T1]{fontenc}
\usepackage{anyfontsize}
\usepackage{colortbl}
\usepackage{tabularx}
\usepackage{multirow}
\newif\ifswmorevision\swmorevisionfalse
\definecolor{swmoblue}{HTML}{0055FF}

\definecolor{revpink}{HTML}{C2185B}

\definecolor{placeholderpurple}{HTML}{8E44AD}

\newcommand{\phbox}[3]{\fcolorbox{placeholderpurple}{placeholderpurple!6}{\parbox[c][#2][c]{\dimexpr#1-2\fboxsep-2\fboxrule\relax}{\centering\small\color{placeholderpurple}#3}}}

\usepackage{needspace}
\usepackage[breakable]{tcolorbox}
\usepackage{fvextra}
\tcbset{promptbox/.style={breakable,colback=gray!5,colframe=black!70,
sharp corners,boxrule=0.4pt,left=1.5mm,right=1.5mm,top=1.5mm,bottom=1.5mm,
fonttitle=\bfseries\small}}

\newlength{\floatcaptionskip}
\usepackage{tikz}
\usetikzlibrary{arrows.meta,positioning,calc}

\newlength{\paragraphstartskip}
\newcommand{\paragraphstart}{\par\vspace{\paragraphstartskip}\noindent}

\usepackage{capt-of}
\usepackage{etoc}
\etocsettocstyle{\section*{Appendix}}{}

\definecolor{cvprblue}{rgb}{0.21,0.49,0.74}
\definecolor{linkred}{RGB}{190,30,45}
\usepackage[pagebackref,breaklinks,colorlinks,allcolors=cvprblue,linkcolor=linkred]{hyperref}

\def\confName{CVPR}
\def\confYear{2027}

\ifdefined\FigureLayoutDraft
\title{Working Draft: Analysis Figures}
\else
\title{Rethinking Active Perception with Passive VLMs}
\fi

\author{Sangoh Lee\\
POSTECH, GSAI\\
{\tt\small solee@dblab.postech.ac.kr}
\and
Sangwoo Mo\thanks{Co-corresponding authors.}\\
POSTECH, IME\\
{\tt\small sangwoo.mo@postech.ac.kr}
\and
Wook-Shin Han\footnotemark[2]\\
POSTECH, GSAI\\
{\tt\small wshan@dblab.postech.ac.kr}
}

\begin{document}
\etocdepthtag.toc{mtchapter}
\etocsettagdepth{mtchapter}{subsection}
\etocsettagdepth{mtappendix}{none}
\setcounter{footnote}{1}
\maketitle
\raggedbottom
\begin{abstract}

Vision-language models (VLMs) excel at interpreting what they see, but the evidence a question needs is often out of view, e.g., inside a closed container or behind an occluding object.
Active perception acquires such missing evidence, yet choosing an informative action requires anticipating a view not yet seen.
This choice often comes from an exploration strategy developed separately from the model that interprets observations.
We show that pretrained VLMs already know how to explore, and identify the conditions under which this capability approaches oracle-view accuracy.
One frozen VLM selects camera and interaction commands and decides when to answer, without additional active perception training or an external exploration strategy.
We elicit this capability by having the model state the evidence it needs, predict what an action will reveal, and review the resulting observation before choosing its next action.
Across 17 tasks and 2,420 ESI-Bench questions, Qwen3.8-27B and Muse Glimmer-30B reach 72.8\% and 68.3\% average task accuracy, within 0.7 and 2.5 points of their oracle-view accuracies, and on held-out scenes Qwen exceeds the strongest of five exploration baselines by 11.2 points with fewer actions.
This elicitation helps when the model reasons over it, raising Qwen's accuracy over the benchmark's original setup by 5.9 points with reasoning but only 0.5 points without it.
Most remaining errors come from answering incorrectly despite sufficient evidence or stopping before acquiring it, not from running out of actions.
On a physical mobile manipulator, Qwen answers 66.9\% of 160 questions across eight tasks, against 24.4\% from the initial view and 71.9\% from oracle views captured by a human operator.
\par\noindent{\small Project page: \href{https://leesangoh.github.io/rethinking-active-perception/}{leesangoh.github.io/rethinking-active-perception}}

\end{abstract}

\section{Introduction}
\label{sec:intro}
\begin{figure*}[t]
  \centering
  \includegraphics[width=\textwidth]{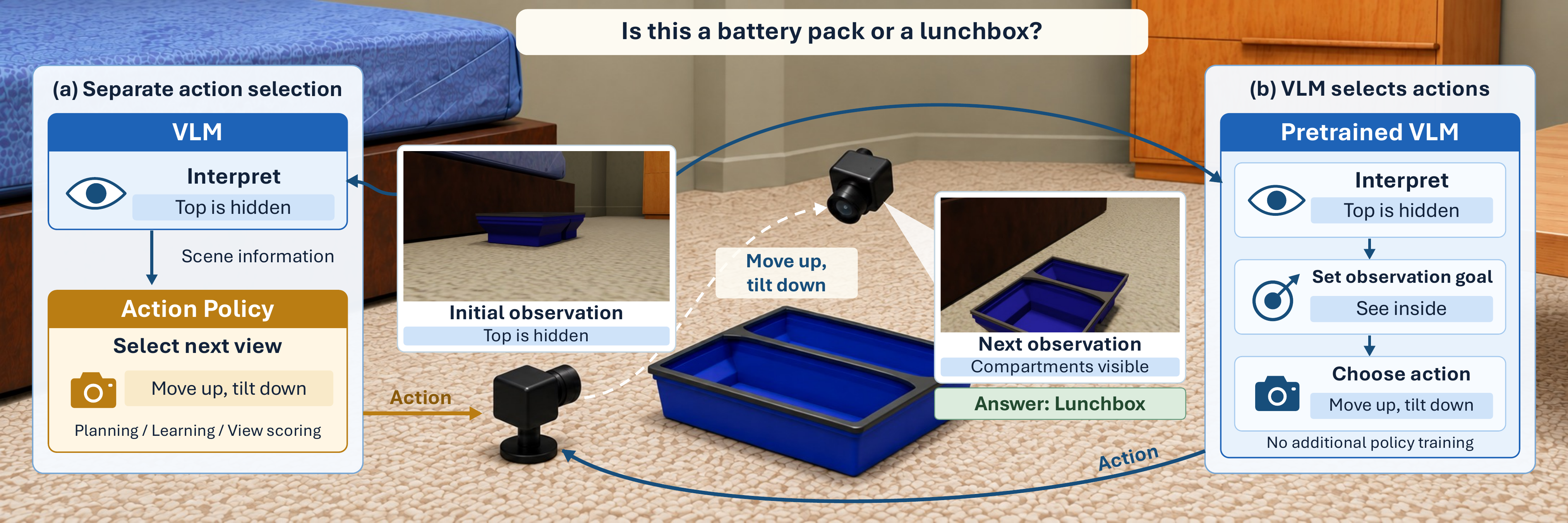}
  \caption{%
\textbf{Passive VLMs already know how to explore.}
  A common prior design separates a VLM that interprets observations from an action module that plans, learns, or ranks observation choices.
  Our pretrained VLM already has the knowledge for choosing actions that acquire task evidence.
  Both designs share the same ESI-Bench observations from Figure~\ref{fig:acquired-view} to illustrate evidence revealed by action.
  Action descriptions and model-generated observation records make the VLM's existing knowledge available for these decisions.
  Controlled comparisons examine when that capability approaches oracle-view accuracy without additional active perception training.}
  \label{fig:concept}
\end{figure*}

Pretrained vision-language models (VLMs) have shown strong visual reasoning across diverse scenes, e.g., knowing what a container can hold from its appearance.
However, a passive VLM that only interprets given images cannot tell what is inside a closed box.
To find out, an embodied agent must open the box and look inside.
Many other tasks also require changing viewpoints or testing objects physically, e.g., checking whether objects align in a row or whether a stack stays upright.
Active perception~\cite{bajcsy1988active,bohg2017interactive} acquires such missing evidence by controlling where the agent looks and how it interacts.
Thus, active perception remains essential for embodied agents, even with strong VLMs.
Accordingly, prior studies have pursued two complementary directions: building stronger models to understand observations and designing better strategies to collect them~\cite{ren2024explore,koo2025ambulatory} (Figure~\ref{fig:concept}a).

Designing such an exploration strategy is challenging because the agent must choose an informative action before seeing its result.
The agent must anticipate which action would reveal what remains unknown and revise its choice when the result is inconclusive, while each uninformative action spends the budget.
Assuming that a recognition model alone cannot anticipate what an action would reveal, prior studies have traditionally built action selection as a separate module along three main lines.
Planners predict future views with an observation model and balance their cost against expected decision errors~\cite{atanasov2014nonmyopic}, policies learn from task objectives~\cite{das2018embodied} or task-agnostic reconstruction and curiosity rewards~\cite{jayaraman2018lookaround,pathak2017curiosity}, and semantic-guided search ranks regions by relevance~\cite{ren2024explore}.
This separation persists even with VLMs, e.g., recent systems still train dedicated view selectors~\cite{koo2025ambulatory} or pair VLM judgments with map-based exploration~\cite{ren2024explore}.
Indeed, when ESI-Bench~\cite{hong2026esibench} lets frozen VLMs choose raw camera and interaction commands directly, it attributes most of their failures to action blindness, i.e., poor action choices that yield uninformative views.
Together, these works suggest that deciding what to observe requires an exploration strategy developed apart from the model that interprets the resulting observations.

We show that this premise no longer holds, since pretrained VLMs already know how to explore.
The knowledge that lets a VLM interpret a scene also tells it what an action would reveal, e.g., knowing that a lid hides the contents implies that opening it will show them.
Thus, the same model can interpret the current observation and decide what to observe next (Figure~\ref{fig:concept}b).
We let one frozen VLM choose raw camera and interaction commands and decide when to answer, without additional active perception training or an external exploration strategy.
This broadens the role of pretrained VLM knowledge in embodied action.
Beyond guiding actions toward a task goal, as in vision-language-action models~\cite{brohan2023rt}, it can also guide actions that reveal what the agent needs to know.

We demonstrate this capability on ESI-Bench~\cite{hong2026esibench}, where frozen VLMs direct their own exploration to answer 2,420 questions across 17 tasks about spatial arrangements, hidden states, and physical outcomes within 30 decision rounds.
Even under the benchmark's original setup, the observations that Qwen3.8-27B~\cite{qwen38} collects raise accuracy from 59.7\% with the initial input to 63.1\%, compared with 69.5\% from oracle views.
Used this way, it also outperforms naive, planning, policy-learning, and semantic-guided search baselines on 758 held-out questions, exceeding the strongest by 5.6 points in average task accuracy with fewer actions and less model time (Table~\ref{tab:strategy-summary}).
When the model also states what it needs to see and reviews each outcome, Qwen reaches 72.8\% average task accuracy, only 0.7 points below the same model given oracle views (73.5\%), and widens its margin over the strongest baseline on these held-out questions to 11.2 points.
Muse Glimmer-30B~\cite{meta2026museglimmer} shows the same pattern, reaching 68.3\% against 70.8\% with oracle views.
Separately developed strategies thus offer no advantage over the model's own observation choices here.

We elicit this capability by having the VLM explicitly state what it needs to observe, choose an action, and predict what that action will reveal, and then compare the resulting view with its prediction to revise its goal and next action when the result is inconclusive.
Action descriptions and the retained goals, predictions, and reviews provide context for subsequent decisions, and this context becomes effective when the model reasons over it.
Indeed, with extended reasoning, our configuration raises average task accuracy relative to the benchmark setup from 66.9\% to 72.8\% for Qwen and from 65.8\% to 68.3\% for Muse Glimmer, whereas without reasoning, Qwen improves only from 59.6\% to 60.1\%.
Reasoning helps at two stages, during exploration mainly when the model keeps this record, and during answering by revisiting the views already collected without further action.
On a LeKiwi mobile manipulator, goals and outcome review raise Qwen's accuracy over basic action instructions from 60.6\% to 66.9\% across eight tasks that require moving the camera or an object, against 71.9\% from oracle views.

In summary, our main contributions are:

\begin{itemize}[leftmargin=*,topsep=6pt,itemsep=5pt,parsep=0pt]
\item \textbf{We uncover active perception in passive VLMs.}
Without additional training or an external exploration strategy, frozen VLMs choose their own camera movements and object interactions, come within 0.7 and 2.5 points of oracle-view accuracy, and on held-out scenes Qwen exceeds the strongest of five baselines by 11.2 points.
\item \textbf{We elicit this capability through evidence goals and outcome review.}
Having the model state the evidence it needs, predict what an action will reveal, and review the result improves the accuracy of both VLMs by 5.9 and 2.5 points when they reason over these records.
\item \textbf{We examine its scope across models, tasks, and simulated and real environments.}
We evaluate two frozen VLMs on 17 spatial and physical tasks in simulation and Qwen on eight tasks with a physical robot, where most remaining errors come from answering incorrectly despite sufficient evidence or stopping before acquiring it, rather than from running out of actions.
\end{itemize}

\section{Related Work}
\label{sec:related-work}

\paragraphstart\textbf{Active Perception.}
Active perception studies how an agent controls its sensors and physical interactions to achieve a perceptual goal, such as revealing hidden object properties~\cite{bajcsy1985active,bajcsy1988active,bajcsy2018revisiting,bohg2017interactive}.
Prior studies have traditionally built observation selection as a separate module along three main lines: (a) planning, (b) policy learning, and (c) semantic-guided search.
First, building on early active vision~\cite{aloimonos1988active,ballard1991animate}, planners evaluate future views by optimizing information gain~\cite{wenhardt2006information} or balancing action costs against expected decision errors~\cite{atanasov2014nonmyopic}, using observation models built by hand or learned from video~\cite{ebert2018visualforesight}.
Second, policy learning trains action selectors from demonstrations or interaction objectives, e.g., object recognition~\cite{jayaraman2016lookahead}, scene completion~\cite{jayaraman2018lookaround}, or curiosity and coverage~\cite{pathak2017curiosity,burda2019rnd,ramakrishnan2021exploration,chaplot2020activeneuralslam,goli2026recuriosity}.
Third, semantic-guided search directs exploration by relevance to the question, e.g., VLM-guided frontier exploration~\cite{ren2024explore} or scene-graph search for target objects~\cite{tan2023knowledge}.
In contrast, a single frozen VLM can both interpret observations and choose actions, outperforming our adaptations of representative methods from all three lines within the same action budget (Table~\ref{tab:strategy-summary}).

\paragraphstart\textbf{Vision-Language Models for Exploration.}
Embodied question answering provides a setting for acquiring evidence through navigation and interaction~\cite{das2018embodied,gordon2018iqa,majumdar2024openeqa,hong2026esibench}, and recent studies increasingly use VLMs in this setting, mostly with additional training or external exploration modules.
Policy-learning methods fine-tune VLMs or train dedicated modules via reinforcement learning to select frontiers, tool calls, or camera poses~\cite{zhu2025mtu3d,zhai2025tooleqa,koo2025ambulatory,huang2026iperceive,liu2026sapave}, and semantic-search methods use VLMs to score candidate regions~\cite{ren2024explore} while adding external memory of snapshots, graphs, or hypotheses~\cite{yang2025threedmem,saxena2025grapheqa,zhai2025memory,yuan2026pred} or reducing search cost~\cite{frahm2026prunethenplan,zhang2026fasteqa}.
A few works let a frozen VLM issue commands directly, e.g., AP-VLM controls cameras~\cite{sripada2024scene} and ESI-Bench runs frozen VLMs over raw camera and interaction commands~\cite{hong2026esibench}, yet ESI-Bench attributes most of their failures to action blindness, raising the question of when a frozen VLM can use this capability.
SHAPER improves frozen agents by evolving textual skills and context-building code from rollouts, including on ESI-Bench~\cite{wang2026shaper}, and AgentSpec finds that the compatibility of reasoning, memory, reflection, and action modules affects performance~\cite{chen2026agentspec}.
In contrast, we show that a frozen VLM can already explore effectively when it reasons over its own observation goals, predicted outcomes, and outcome reviews, approaching its oracle-view accuracy without rollout-based evolution or policy training.

\paragraphstart\textbf{Vision-Language Models as Policies.}
Vision-language-action (VLA) models fine-tune pretrained VLMs to map images and instructions directly to motor commands~\cite{brohan2023rt,kim2024openvla}, turning a passive scene interpreter into a goal-directed policy.
We show that a frozen VLM can also act as an explorer, choosing actions that reveal what it needs to know without additional policy training (Appendix~\ref{app:related-work}).

\section{Evaluation Protocol}
\label{sec:setup}
We evaluate whether pretrained VLMs can select actions to gather the evidence needed to answer a question.
Both our simulation and physical-robot experiments follow the same observation procedure and evaluation metrics, which separate evidence gathering from answer interpretation, while each environment defines its own tasks, action space, reasoning effort, and interaction budget.

\paragraphstart\textbf{Models.}
\phantomsection
\label{sec:setup-models}
We evaluate Qwen3.8-27B~\cite{qwen38} and Muse Glimmer-30B~\cite{meta2026museglimmer}, both frozen with their pretrained weights throughout exploration and answering, on the same questions and action spaces to test whether our findings hold across model families.

\paragraphstart\textbf{Observation procedure.}
At each step, the VLM receives the question, current views, retained history, and execution feedback, and decides on its own what to observe next.
Our configuration with explicit goals and outcome review (denoted as \emph{Goals/review}) adds descriptions of the available actions and asks the model to state its observation goal, select an action, predict the visible outcome, and review the resulting view.
By keeping this record of goals, predictions, and reviews, the model can revise its next decision whenever an action fails to reveal the intended evidence.
Goals/review also replaces confidence-based termination with explicit answer submission within the given budget.
Appendices~\ref{app:prompts} and~\ref{app:execution} provide the full prompts and implementation details.

\phantomsection
\label{sec:setup-conditions}
\paragraphstart\textbf{Reasoning settings.}
We compare three reasoning settings.
\emph{Non-thinking} (\texttt{off}) disables extended reasoning throughout the episode, \emph{Answer-only} enables maximum reasoning (\texttt{xhigh}) only for the final answer on a stored Non-thinking trajectory without further actions, and \emph{Full-thinking} enables \texttt{xhigh} for both action selection and final answering in a new exploration run.
For Muse Glimmer, \emph{Low} (\texttt{low}) replaces Non-thinking as the lower-effort setting.

\phantomsection
\label{sec:setup-metrics}
\paragraphstart\textbf{Evaluation metrics.}
To separate failures in gathering evidence from failures in interpreting it, we evaluate evidence sufficiency independently of answer correctness.
We report final-answer accuracy, counting abstentions and parsing failures as incorrect, alongside the number of actions to the first sufficient view, total executed actions, model response time, token usage, and wall-clock time.

\section{Simulation Experiments}
\label{sec:experiments}

We first test whether a frozen VLM can gather useful evidence and approach its oracle-view accuracy, and then evaluate how reasoning over explicit goals and outcome reviews brings out this capability.

\subsection{Setup}
\label{sec:simulation-setup}
\label{sec:formulation}
\label{sec:setup-tasks}
\paragraphstart\textbf{Benchmark.}
We evaluate active perception~\cite{bajcsy1988active,bohg2017interactive} on ESI-Bench~\cite{hong2026esibench}, where an agent gathers visual evidence to answer questions that the initial view may not resolve.
After each camera translation, rotation, or task-specific interaction, the agent receives a new view and execution feedback, and it continues acting or submits an answer within a fixed interaction budget.
We evaluate Qwen and Muse Glimmer on 2,420 questions in 17 tasks on spatial arrangements, occlusion, reflection, and physical outcomes, excluding 12 task types with answer-position biases, scene mismatches, unstable physics, or missing GT renderings (Appendix~\ref{app:benchmark}).

\paragraphstart\textbf{Observation strategies.}
\label{sec:setup-baselines}
We compare direct VLM action selection against naive baselines and one representative method from each of the three active perception lines discussed in Section~\ref{sec:related-work}.
From each line, we choose a method whose objective can be defined by the question and implement its learned or semantic components with the same Qwen model used for direct selection:
\begin{enumerate}[leftmargin=*,label=\textbf{\arabic*)},topsep=3pt,itemsep=2pt,parsep=0pt]
    \item \textbf{Naive baselines.} Uniformly random actions and a fixed camera scan collect views without considering the question, extending ESI-Bench's random multi-view baseline~\cite{hong2026esibench}, and the VLM decides when to answer.
    \item \textbf{Planning.} A one-step approximation of the view planner by Atanasov et al.~\cite{atanasov2014nonmyopic} scores simulator previews of candidate actions with the frozen VLM and balances action costs against posterior answer uncertainty with a Bayes-risk stopping rule, planning views and termination jointly as answering within a budget requires.
    \item \textbf{Policy learning.} A \emph{VG-AVS-style selector}~\cite{koo2025ambulatory} adapts Qwen to the benchmark's native commands through supervised fine-tuning on reference trajectories and reinforcement learning with answer rewards on disjoint training scenes, testing whether dedicated training improves the same model's observation choices.
    \item \textbf{Semantic-guided search.} \emph{Explore-EQA}~\cite{ren2024explore} projects question-relevant VLM scores onto a map and selects frontiers for subsequent views, a combination that later EQA systems share~\cite{yang2025threedmem,yuan2026pred}.
\end{enumerate}
Appendices~\ref{app:atanasov} to~\ref{app:explore-eqa} give details, and Table~\ref{tab:esi-bench-published} reports published scores for GPT-5, Gemini 3.1, and humans~\cite{hong2026esibench}.
\begin{table*}[t]
\centering
\caption{\textbf{Direct VLM observation selection versus separately developed strategies.}
Accuracy and mean cost on 758 test questions across 17 ESI-Bench tasks, with training and test scenes kept disjoint. All strategies share the Qwen starting checkpoint, frozen xhigh final reader, native actions, 28-image window, and 30-round budget.}
\label{tab:strategy-summary}
\begingroup
\footnotesize
\setlength{\tabcolsep}{5pt}
\renewcommand{\arraystretch}{1.12}
\definecolor{esiobject}{RGB}{255,245,226}
\definecolor{esigeometry}{RGB}{245,237,249}
\definecolor{esitemporal}{RGB}{231,246,241}
\definecolor{esiseparator}{RGB}{184,188,193}
\begin{tabular}{llcc
 !{\hspace{2pt}{\color{esiseparator}\vrule width 0.3pt}\hspace{2pt}}
 cc
 !{{\color{esiseparator}\vrule width 0.3pt}}
 cc}
\toprule
 & \multicolumn{3}{c}{\textbf{Observation selection}} & \multicolumn{2}{c}{\textbf{Accuracy (\%)}} & \multicolumn{2}{c}{\textbf{Cost}} \\
\cmidrule(lr){2-4}\cmidrule(lr){5-6}\cmidrule(lr){7-8}
\textbf{Group} & \textbf{Strategy} & \shortstack{VLM\\training} & \shortstack{Candidate\\views} & Macro & Micro & \shortstack{Executed\\actions} & \shortstack{Model\\time (s)} \\
\midrule
\rowcolor{esiobject}
 & Uniform random~\cite{hong2026esibench} & None & No & 64.3 & 59.9 & 9.0 & 342.1 \\
\rowcolor{esiobject}
\multirow{-2}{*}{\textbf{Naive baselines}} & Fixed camera scan & None & No & 58.0 & 59.0 & 11.8 & 582.2 \\
\midrule
\rowcolor{esigeometry}
 & Atanasov-style planner~\cite{atanasov2014nonmyopic} & None & Yes & 59.7 & 52.5 & 2.9 & 96.9 \\
\rowcolor{esigeometry}
 & VG-AVS-style selector~\cite{koo2025ambulatory} & SFT/RL & No & 63.9 & 60.7 & 11.1 & 379.7 \\
\rowcolor{esigeometry}
\multirow{-3}{*}{\textbf{Active perception strategies}} & Explore-EQA~\cite{ren2024explore} & None & No & 60.2 & 58.6 & 13.7 & 904.7 \\
\midrule
\rowcolor{esitemporal}
 & Benchmark setup, Full-thinking & None & No & 69.9 & 63.1 & 4.5 & 266.6 \\
\rowcolor{esitemporal}
\multirow{-2}{*}{\textbf{Direct pretrained VLM}} & \textbf{Goals/review, Full-thinking} & \textbf{None} & \textbf{No} & \textbf{75.5} & \textbf{67.8} & \textbf{6.2} & \textbf{530.2} \\
\bottomrule
\end{tabular}
\endgroup
\par\vspace{4pt}
\begin{minipage}{\textwidth}\footnotesize
Costs are means per question. Candidate views are simulator previews used for action selection. Explore-EQA also receives depth and poses. Stopping rules and validation are detailed in Appendix~\ref{app:strategy-split}.
\end{minipage}
\end{table*}

\paragraphstart\textbf{Evaluation conditions and budget.}
Under each reasoning setting of Section~\ref{sec:setup}, we compare answers from views gathered by the frozen model with answers from benchmark-provided oracle views (GT).
We evaluate both the default benchmark setup (\emph{Active}) and our configuration (\emph{Goals/review}), so this comparison evaluates the additions of Section~\ref{sec:setup} together.
Both use ESI-Bench's task-specific instructions, except that Goals/review rewrites their output and stopping clauses and, for the three mirror tasks, adds guidance on distinguishing reflections from real scenes, which the original instructions leave undefined (Appendix~\ref{app:task-prompts}).
Both use a 30-round decision budget with at most 29 executed actions, and we report macro accuracy across the 17 tasks and micro accuracy across all 2,420 questions, which weights larger tasks more.

For the strategy comparison in Table~\ref{tab:strategy-summary}, all methods are evaluated on a held-out split of 758 questions from 14 scenes, with the remaining 37 scenes reserved for policy training and hyperparameter tuning, under the shared settings listed in the table (Appendix~\ref{app:strategy-split}).

\subsection{Main results}
\label{sec:rq1}\label{sec:rq-baselines}
\begin{table*}[t]
\centering
\caption{\textbf{Taskwise active and oracle-view accuracy across two VLMs.}
Accuracy (\%) on the same 17 tasks and 2,420 questions. Benchmark setup and Goals/review use maximum reasoning during exploration and answering. GT uses maximum answer reasoning.}
\label{tab:esi-bench-results}
\begingroup
\footnotesize
\setlength{\tabcolsep}{3pt}
\renewcommand{\arraystretch}{1.12}
\definecolor{esiobject}{RGB}{255,245,226}
\definecolor{esigeometry}{RGB}{245,237,249}
\definecolor{esitemporal}{RGB}{231,246,241}
\definecolor{esiseparator}{RGB}{184,188,193}
\begin{tabular}{llc !{\hspace{2pt}{\color{esiseparator}\vrule width 0.3pt}\hspace{2pt}} cccc !{{\color{esiseparator}\vrule width 0.3pt}} cccc}
\toprule
\multicolumn{3}{c}{} & \multicolumn{4}{c}{\textbf{Qwen3.8-27B}} & \multicolumn{4}{c}{\textbf{Muse Glimmer-30B}} \\
\cmidrule(lr){4-7}\cmidrule(lr){8-11}
\textbf{Category} & \textbf{Task} & $n$
 & \shortstack{Benchmark\\setup} & \shortstack{\textbf{Goals/}\\\textbf{review}} & GT & \shortstack{$\Delta_{\rm GT}$\\(pp)}
 & \shortstack{Benchmark\\setup} & \shortstack{\textbf{Goals/}\\\textbf{review}} & GT & \shortstack{$\Delta_{\rm GT}$\\(pp)} \\
\midrule
\rowcolor{esiobject}
 & View Hallucination & 437 & 69.8 & \textbf{71.9} & 78.7 & $-6.8$ & 76.7 & \textbf{74.4} & 78.5 & $-4.1$ \\
\rowcolor{esiobject}
\multirow{-2}{*}{\textbf{Perceptual Grounding}} & Material Transparency & 146 & 85.6 & \textbf{85.6} & 84.9 & $+0.7$ & 80.8 & \textbf{84.2} & 74.7 & $+9.5$ \\
\midrule
\rowcolor{esiobject}
\textbf{Physical Structure} & Rigid Containment & 79 & 77.2 & \textbf{82.3} & 82.3 & $0.0$ & 62.0 & \textbf{69.6} & 81.0 & $-11.4$ \\
\midrule
\rowcolor{esiobject}
 & Inclined Plane & 47 & 80.9 & \textbf{91.5} & 97.9 & $-6.4$ & 89.4 & \textbf{87.2} & 95.7 & $-8.5$ \\
\rowcolor{esiobject}
\multirow{-2}{*}{\textbf{Physical Dynamics}} & Stacking \& Stability & 75 & 74.7 & \textbf{88.0} & 90.7 & $-2.7$ & 81.3 & \textbf{84.0} & 82.7 & $+1.3$ \\
\midrule
\rowcolor{esiobject}
 & Reflection Authoring & 98 & 51.0 & \textbf{67.3} & 73.5 & $-6.2$ & 61.2 & \textbf{69.4} & 74.5 & $-5.1$ \\
\rowcolor{esiobject}
 & Spatial Relations & 112 & 39.3 & \textbf{51.8} & 55.4 & $-3.6$ & 41.1 & \textbf{48.2} & 54.5 & $-6.3$ \\
\rowcolor{esiobject}
\multirow{-3}{*}{\textbf{Specular Reflection}} & Correspondence & 88 & 53.4 & \textbf{56.8} & 58.0 & $-1.2$ & 40.9 & \textbf{42.0} & 45.5 & $-3.5$ \\
\midrule
\rowcolor{esigeometry}
 & Linear Alignment & 94 & 79.8 & \textbf{84.0} & 74.5 & $+9.5$ & 63.8 & \textbf{70.2} & 73.4 & $-3.2$ \\
\rowcolor{esigeometry}
 & Geometric Configuration & 568 & 41.9 & \textbf{50.9} & 49.1 & $+1.8$ & 27.6 & \textbf{27.8} & 27.1 & $+0.7$ \\
\rowcolor{esigeometry}
\multirow{-3}{*}{\textbf{Spatial Relations}} & Physical Contact & 119 & 73.9 & \textbf{73.9} & 79.8 & $-5.9$ & 73.9 & \textbf{73.9} & 82.4 & $-8.5$ \\
\midrule
\rowcolor{esigeometry}
\textbf{Metric Comparison} & Spatial Distance & 152 & 63.8 & \textbf{65.1} & 67.8 & $-2.7$ & 66.4 & \textbf{69.1} & 71.7 & $-2.6$ \\
\midrule
\rowcolor{esigeometry}
 & Connectivity & 60 & 66.7 & \textbf{78.3} & 80.0 & $-1.7$ & 66.7 & \textbf{70.0} & 75.0 & $-5.0$ \\
\rowcolor{esigeometry}
 & Traversable Passage & 60 & 68.3 & \textbf{71.7} & 78.3 & $-6.6$ & 76.7 & \textbf{65.0} & 75.0 & $-10.0$ \\
\rowcolor{esigeometry}
 & Regional Boundary & 80 & 61.2 & \textbf{60.0} & 60.0 & $0.0$ & 60.0 & \textbf{63.8} & 66.2 & $-2.4$ \\
\rowcolor{esigeometry}
\multirow{-4}{*}{\textbf{Cognitive Mapping}} & Long-Term Navigation & 60 & 53.3 & \textbf{65.0} & 46.7 & $+18.3$ & 53.3 & \textbf{66.7} & 50.0 & $+16.7$ \\
\midrule
\rowcolor{esitemporal}
\textbf{Temporal Understanding} & Unobserved Change & 145 & 96.6 & \textbf{93.8} & 91.7 & $+2.1$ & 95.9 & \textbf{95.9} & 95.2 & $+0.7$ \\
\midrule
\multicolumn{2}{l}{\textbf{Micro average}} & 2,420 & 63.1 & \textbf{68.4} & 69.5 & $-1.1$ & 60.2 & \textbf{61.7} & 63.6 & $-1.9$ \\
\multicolumn{2}{l}{\textbf{Macro average}} & -- & 66.9 & \textbf{72.8} & 73.5 & $-0.7$ & 65.8 & \textbf{68.3} & 70.8 & $-2.5$ \\
\bottomrule
\end{tabular}
\endgroup
\par\vspace{4pt}
\begin{minipage}{\textwidth}\footnotesize
Goals/review denotes explicit goals and outcome review. $\Delta_{\rm GT}$ is Goals/review minus GT (pp). All conditions: Tables~\ref{tab:esi-bench-qwen-full} and~\ref{tab:esi-bench-muse-full}.
\end{minipage}
\end{table*}

\begin{figure}[t]
  \centering
  \includegraphics[width=\linewidth]{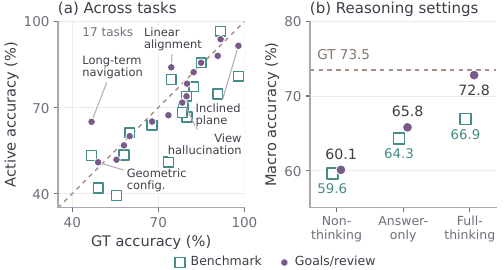}
  \caption{\textbf{A frozen VLM approaches its oracle-view accuracy.}
  Frozen Qwen3.8-27B on 2,420 ESI-Bench questions, without additional active perception training.
Full-thinking task accuracies compare benchmark setup with explicit goals and outcome review (a), and macro accuracies compare three reasoning settings (b).
  Goals/review adds action descriptions, model-generated goals, and outcome reviews to the common task instructions.
  Answer-only reasons over stored Non-thinking trajectories without further actions, while Full-thinking reasons during exploration and final answering.
  GT supplies oracle views with answer reasoning (Section~\ref{sec:setup-conditions}).
  The context--reasoning comparison identifies conditions for expressing the existing observation capability.}
  \label{fig:intro-active-gt}
\end{figure}

With explicit goals and outcome review under Full-thinking, Qwen achieves 72.8\% macro and 68.4\% micro accuracy without additional active perception training, within 0.7 and 1.1 points of the same model supplied with GT oracle views (73.5\% and 69.5\%, Table~\ref{tab:esi-bench-results} and Figure~\ref{fig:intro-active-gt}a).
On questions whose initial view lacks the required evidence, micro accuracy rises from 57.2\% with the initial view alone to 68.6\%, against 72.0\% with GT views (Appendix~\ref{app:performance-analysis}).
Thus, a frozen VLM can select informative views on its own and recover most of the accuracy that oracle views add where observation is needed.

Muse Glimmer shows a similar pattern on the same questions, reaching 68.3\% macro and 61.7\% micro accuracy compared with 70.8\% and 63.6\% from GT (Table~\ref{tab:esi-bench-results}).
Although its overall accuracy differs from Qwen's, each model closely approaches its own oracle-view accuracy under Full-thinking (Appendix~\ref{app:cross-model}).

Furthermore, the views collected by the frozen model improve answer accuracy over the initial view.
With Goals/review and maximum answer reasoning, Qwen's micro accuracy across all 2,420 questions rises from 58.7\% using only the initial input (59.7\% with the benchmark prompt) to 68.4\% using the collected record, a gain of 9.7 points that comes from the record the model chose to collect (Figure~\ref{fig:reasoning-support}a and Appendix~\ref{app:analysis}).

\par\smallskip
Direct VLM action selection also outperforms all five baselines on the 758-question test split (Table~\ref{tab:strategy-summary}).
Even under the default benchmark setup, Qwen exceeds the strongest baseline by 5.6 points in macro accuracy (uniform random) and 2.4 points in micro accuracy (VG-AVS) while using fewer actions and less model time, and Goals/review widens these margins to 11.2 and 7.1 points.
Uniform random leads the baselines in macro accuracy because its random actions occasionally execute the manipulations required by the four tasks with physical commands. On the other 13 tasks, which require only camera motion, Goals/review still exceeds the strongest baseline by 6.2 points (70.7\% vs.\ 64.5\%, Table~\ref{tab:split-action}).
Under these adaptations, the active perception strategies fall short of direct VLM selection.
One interpretation is that they collect views for their own objectives, i.e., reducing uncertainty, reaching reference viewpoints, or covering unexplored space, which do not necessarily contain the evidence a question requires, although the methods also differ in action coverage, stopping, and adaptation to these scenes (Appendix~\ref{app:baseline-analysis}).
Each baseline nonetheless operates as designed: the planner reduces its belief entropy after 85\% of executed actions, VG-AVS chooses the labeled action in 45.3\% of held-out validation states against 10\% by chance, and Explore-EQA turns toward its selected frontier in 77\% of its actions.

Goals/review uses 6.2 executed actions on average, fewer than every baseline except the Atanasov-style planner, which uses 2.9 actions but reaches only 59.7\% macro and 52.5\% micro accuracy.
Its model response time of 530.2 seconds exceeds that of uniform random and VG-AVS but remains below that of fixed scan and Explore-EQA (Table~\ref{tab:strategy-summary}).
Overall, direct selection by a frozen VLM achieves higher accuracy within the same budget, and our configuration trades additional inference for further gains.

\subsection{Eliciting active perception}
\label{sec:rq2}

How can a frozen VLM use its pretrained knowledge to decide where to look next?
Goals/review asks the model to state the missing evidence as a goal, predict what an action will reveal, and compare the new view against that prediction, so that it can revise its goal when an action fails to reveal the expected view.
We first evaluate this complete configuration and then separate the effects of reasoning during exploration and final answering.

\begin{figure*}[t]
\centering
\includegraphics[width=\linewidth]{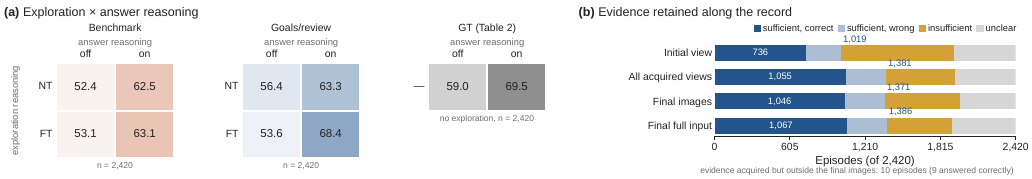}
\caption{\textbf{Answer reasoning improves both configurations, while exploration reasoning helps only with goals and outcome review.} (a) Exploration and answer reasoning with the benchmark setup or explicit goals and outcome review, each on the same 2,420 questions. Each configuration retains its original final input, with answer reasoning varied on fixed records. (b) Evidence sufficiency at four stages of these episodes, with correct answers in darker blue. Re-answering conditions appear in Appendix~\ref{app:reader-diagnostic}.}
\label{fig:layout-S7}
\end{figure*}
\begin{figure*}[t]
\centering
\includegraphics[width=\linewidth]{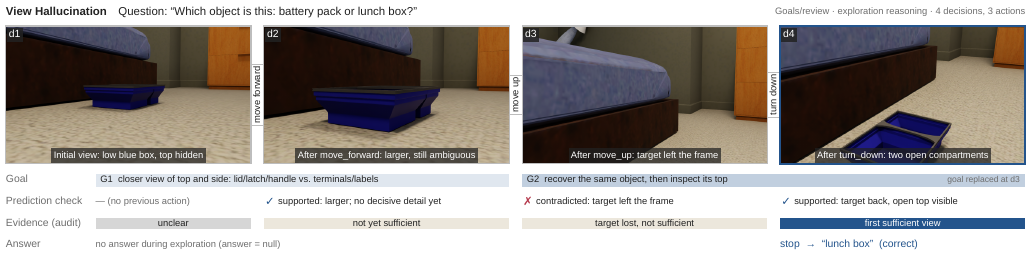}
\caption{\textbf{Revising an observation after a failed prediction.} An upward move loses the target. The model revises its goal and tilts downward, revealing the compartments that identify a lunchbox.}
\label{fig:acquired-view}
\end{figure*}

Our configuration is most effective with extended reasoning.
Compared with the benchmark setup, macro accuracy under Full-thinking rises from 66.9\% to 72.8\% for Qwen, whereas under Non-thinking it changes only from 59.6\% to 60.1\% (Figure~\ref{fig:intro-active-gt}b).
Muse Glimmer shows the same trend, improving from 65.8\% to 68.3\% under Full-thinking but dropping slightly from 65.3\% to 63.8\% under Low (Table~\ref{tab:esi-bench-muse-full}).
Thus, the added context yields little benefit unless the model reasons over it.

We next isolate the effect of reasoning during exploration by holding the final answering setting fixed.
Under the benchmark setup, exploration reasoning changes micro accuracy by less than one point with or without answer reasoning (Figure~\ref{fig:layout-S7}a).
In contrast, with explicit goals and outcome review, it raises accuracy from 63.3\% to 68.4\% when answer reasoning is enabled (Figure~\ref{fig:layout-S7}a).
Figure~\ref{fig:acquired-view} illustrates how the model uses this record: when an upward camera move loses the target object, the model revises its goal and turns downward, revealing the inner compartments that identify the object as a lunchbox.

Conversely, on fixed exploration trajectories, answer reasoning improves micro accuracy by about 10 points under the benchmark setup and by 6.9 and 14.8 points with our configuration on Non-thinking and Full-thinking trajectories, without taking any new actions (Figure~\ref{fig:layout-S7}a).
Reasoning at the answering stage thus helps the model interpret the views it has already gathered.

\paragraphstart Together, these comparisons show that reasoning during exploration benefits from the explicit record, while reasoning during answering improves judgments on the collected trajectory.
Replacing the goal-prediction-review record with ReAct-style free-form reasoning~\cite{{yao2023react}}, with the same model, actions, memory, reasoning budget, and every other component unchanged, lowers end-to-end accuracy from 68.4\% to 65.0\% (macro 72.8\% to 67.9\%), as the agent less often turns an initially insufficient view into sufficient evidence (322 vs.\ 356 episodes) and answers these episodes less accurately (82\% vs.\ 88\%, Appendix~\ref{app:record-control}).

\paragraphstart\textbf{Remaining failures.}\label{sec:rq3}
Finally, our human evidence audit on Qwen separates failures in gathering evidence from failures in interpreting it.
Among 765 incorrect answers, 319 already have sufficient evidence in their final input, 191 stop voluntarily before gathering sufficient evidence, 20 exhaust the budget, 234 remain indeterminate, and one loses acquired evidence from its final input.
Re-answering the episodes with sufficient input from the acquired images alone recovers 39\% of these errors, identifying an opportunity to use the collected views better.
For early-stopping errors, re-answering recovers only 6\%, whereas supplying GT oracle views recovers 50\%.
Given 20 more actions by the same model, only 8\% of these episodes gain sufficient evidence and 26\% become correct, the same rate as a new episode with the original budget, so these errors reflect which views the model seeks, not only when it stops (Appendix~\ref{app:figure-layouts}).
Muse Glimmer's lower accuracy also partly reflects interpretation rather than acquisition: on Linear Alignment, the same Qwen reader reaches 79.8\% on frames collected by either Muse or Qwen, above Muse's own 70.2\% (Appendix~\ref{app:muse-interpretation}).

\section{Real-World Experiments}
\label{sec:real-world}
\begin{figure*}[t]
  \centering
  \includegraphics[width=\linewidth]{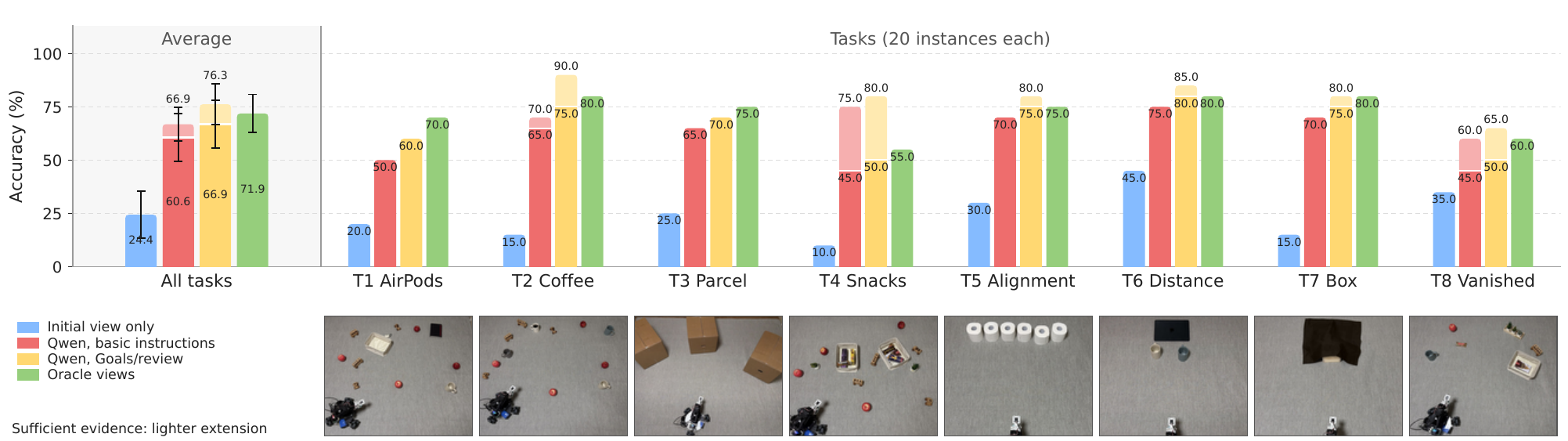}
  \caption{\textbf{Physical-robot results.}
  Accuracy over 20 instances for each task and on average, with the lighter extension marking episodes that acquire sufficient evidence.
  Oracle views, captured to meet each instance's evidence criterion, are answered by the same VLM as a reference.
  Error bars indicate the standard deviation across the eight tasks, and the bottom row shows an example scene for each task.}
  \label{fig:real-results}
\end{figure*}

We test whether the capability observed in simulation transfers to real sensors and robot actions, where physical execution can also fail.

\subsection{Setup}
\label{sec:real-tasks}

\begin{figure}[t]
  \centering
  \includegraphics[width=\linewidth]{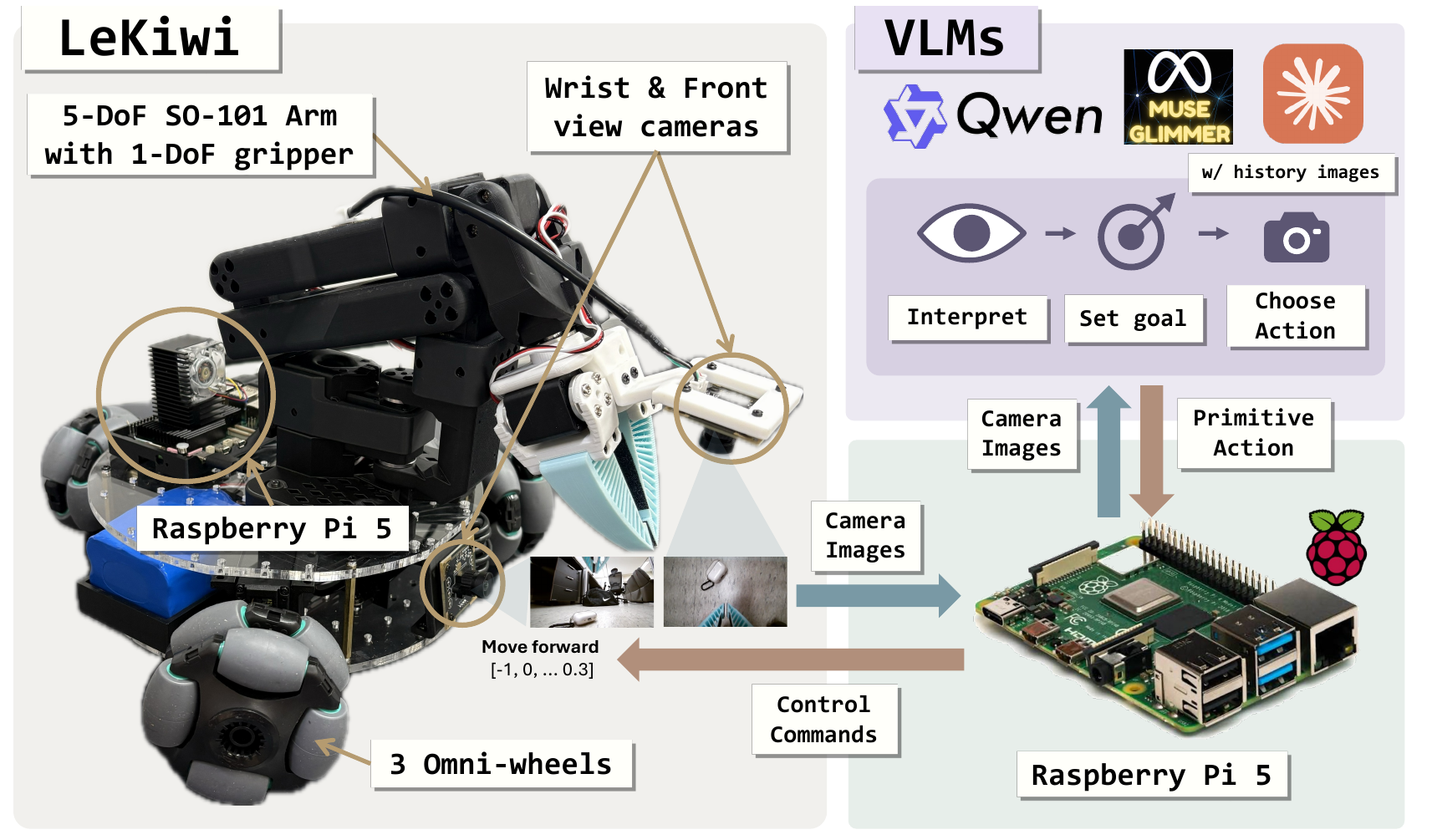}
  \caption{\textbf{Hardware and control loop for real-world active perception.}
  Front and wrist cameras provide observations to the VLM, which uses the observation history to select a primitive action.
  The onboard Raspberry Pi 5 relays images and executes the corresponding robot commands.}
  \label{fig:hardware-setup}
\end{figure}

\paragraphstart\textbf{Platform.}
We use LeKiwi~\cite{lekiwi}, a mobile manipulator with an omnidirectional base, an SO-101 arm, and front and wrist cameras (Figure~\ref{fig:hardware-setup}).
The VLM selects base motions and arm requests, such as inspecting an object from above or removing a cover, from the camera images and observation history, following the procedure of Section~\ref{sec:setup}.
As with the simulator's interaction commands, a separate executor carries out only the arm requests that Qwen issues, without choosing targets or viewpoints itself, and returns wrist images without describing the scene (Appendix~\ref{app:real-platform}).
Failed executions, such as a cover dragged with its box, remain in the episode and count as physical execution failures.

\paragraphstart\textbf{Tasks.}
We design eight tasks in which the initial view is insufficient because the evidence is out of view, occluded, ambiguous from one viewpoint, gated by an interaction, or tied to an earlier state.
The robot finds hidden AirPods (T1), identifies cups that contain coffee (T2), finds the parcel with a given name (T3), counts snacks in baskets (T4), checks whether a row of rolls is aligned (T5), compares distances to a laptop (T6), inspects a covered box (T7), and identifies a missing object (T8) (Appendix~\ref{app:real-selection}).
Each task has 20 instances with varied layouts, viewpoints, and answers, totaling 160, and paired questions on the same layout test whether observation choices change with the question.

\paragraphstart\textbf{Conditions.}
We compare answering from the initial view, Qwen with basic action instructions (the robot counterpart of the benchmark setup, without goals or outcome review), and Qwen with Goals/review, all with medium reasoning effort and 30 decision rounds per phase (T8 has a survey phase and an after-change phase).
As a reference corresponding to the GT views in simulation, Qwen also answers from oracle views, which an operator captures by driving the robot with an overhead view of the scene until each instance's sufficient-evidence criterion is met, using the robot's own cameras.
Qwen answers from these views with the same reasoning effort.

\paragraphstart\textbf{Metrics.}
We report the measures of Section~\ref{sec:setup-metrics} over the 160 instances and separate physical execution failures from early stops, budget exhaustion, and interpretation errors using each instance's evidence criterion (Appendix~\ref{app:real-world}).

\subsection{Results}
\label{sec:real-results}

\paragraphstart\textbf{Evidence acquisition and accuracy.}
With Goals/review, Qwen reaches 66.9\% accuracy, compared with 24.4\% from the initial view and 71.9\% from oracle views (Figure~\ref{fig:real-results}), closing 89\% of the gap between them.
Goals/review improves accuracy by 6.3 points over basic action instructions, and this gain is consistent with acquiring evidence rather than reading it better.
It raises the share of episodes that acquire sufficient evidence from 66.9\% to 76.3\% and the share of correct answers supported by that evidence from 55.0\% to 64.4\%, while correct answers without it fall from 5.6\% to 2.5\%.
Once sufficient evidence is in view, the two conditions answer correctly at similar rates (82.2\% and 84.4\%).
The difference lies in stopping, as early stops before sufficient evidence fall from 28 to 17 episodes when the model keeps its goal until every listed candidate has been checked, such as the remaining cup after finding coffee in another.

\paragraphstart\textbf{Where acquisition falls short of oracle views.}
The remaining gap depends on where the evidence lies.
Goals/review matches oracle views on the two viewpoint tasks, at 77.5\% on average, and comes within 5 points on the occlusion and interaction tasks, but remains 10 points below on finding the AirPods (T1) and the missing object (T8), where the evidence is a fine-grained state of several locations, such as the space under a notebook or the number of similar pots.
In these tasks the model visits each candidate but treats viewing a location as checking it, for example inspecting the notebook from above without pushing it aside or recording three potted plants as one.
Oracle views recover 8 of the 17 early stops, so about half of these errors come from stopping before every location has been checked, and the rest persist even when oracle views supply sufficient evidence for the question.

\paragraphstart\textbf{Question-dependent observation.}
Tasks 2 and 6 share ten cup-and-laptop layouts but ask about cup contents and relative distance, respectively.
With a similar number of actions per episode (8.3 and 8.2), Qwen requests 4.1 top-down wrist inspections for the content question and 0.3 for the distance question, which it resolves mainly with base motions, so the same scene leads to different observations depending on the evidence each question requires.

\paragraphstart\textbf{Physical execution and cost.}
Among 53 errors with Goals/review, 35.8\% come from interpretation, 32.1\% from early stopping, and 22.6\% from physical execution, while budget exhaustion is rare as in simulation (1.9\% here and 2.6\% in simulation).
Physical execution failures concentrate in the tasks that require approaching cluttered objects or moving them (11 of 12 in T1, T3, and T7) and begin when a commanded motion exceeds the robot's footprint or reach, for example when the robot drives into a parcel.
Goals/review takes 4.5 minutes per instance against 1.8 minutes with basic instructions.
Of this time, model inference takes 151 seconds, arm and base motion 94 seconds, and image capture and transfer 26 seconds, so inference accounts for most of the time per instance.

\Needspace{5\baselineskip}
\section{Discussion and Conclusion}
\label{sec:conclusion}

A pretrained VLM can decide what to observe, act to acquire the missing evidence, and answer from the resulting views.
When elicited through model-generated evidence goals, predicted action outcomes, and reviews of the actual observations, this capability brings two frozen VLMs close to their oracle-view accuracies, outperforms adaptations of representative strategies from all three lines of active perception, and carries over to a physical robot.
Controlled comparisons further show that this record becomes effective when the model reasons over it during exploration, while answer reasoning improves judgments on the views the model has already collected.

The next challenge is reliable use of this capability, as evidence audits separate stopping too early from misreading sufficient evidence and the gains come with added computation.
Our evidence concerns bounded question-answering episodes under the specified observation context, action interface, and inference budget (Appendix~\ref{app:limitations}).

\section*{LLM Usage Statement}
We used Claude (Anthropic), ChatGPT (OpenAI), and Codex (OpenAI) as assistants for writing and implementation.
They helped draft and edit text, write and debug code for the experiments, analyses, and figures, and check reported numbers against our result tables.
OpenAI's image-generation tool was used for the background illustration in Figure~\ref{fig:concept}.
The authors reviewed and revised all text, code, and numbers.
In the physical-robot experiments, Claude also executes the arm requests issued by the evaluated VLM, such as removing a cover (Section~\ref{sec:real-tasks}).
The evaluated models, Qwen3.8-27B and Muse Glimmer-30B, are the subject of this study.
The authors designed all experiments and verified all results and claims.

{
    \small
    \raggedbottom
    \bibliographystyle{ieeenat_fullname_unsrt}
    \bibliography{main}

@article{hong2026esibench,
  title         = {{ESI-Bench}: Towards Embodied Spatial Intelligence that Closes the Perception-Action Loop},
  author        = {Hong, Yining and Liu, Jiageng and Yin, Han and Li, Manling and Guibas, Leonidas and Li, Fei-Fei and Wu, Jiajun and Choi, Yejin},
  journal       = {arXiv preprint arXiv:2605.18746},
  year          = {2026},
  eprint        = {2605.18746},
  archivePrefix = {arXiv},
  primaryClass  = {cs.CV},
  url           = {https://arxiv.org/abs/2605.18746}
}

@String(ICLR = {Int. Conf. Learn. Represent.})

@String(ICLR  = {ICLR})

@article{ebert2018visualforesight,
  title         = {Visual Foresight: Model-Based Deep Reinforcement Learning for Vision-Based Robotic Control},
  author        = {Ebert, Frederik and Finn, Chelsea and Dasari, Sudeep and Xie, Annie and Lee, Alex and Levine, Sergey},
  journal       = {arXiv preprint arXiv:1812.00568},
  year          = {2018},
  eprint        = {1812.00568},
  archivePrefix = {arXiv},
  primaryClass  = {cs.RO}
}

@inproceedings{wu2022daydreamer,
  title     = {DayDreamer: World Models for Physical Robot Learning},
  author    = {Wu, Philipp and Escontrela, Alejandro and Hafner, Danijar and Abbeel, Pieter and Goldberg, Ken},
  booktitle = {Conference on Robot Learning},
  pages     = {2226--2240},
  year      = {2023},
  volume    = {205},
  series    = {Proceedings of Machine Learning Research},
  url       = {https://proceedings.mlr.press/v205/wu23c.html}
}

@article{bajcsy1988active,
  title         = {{Active Perception}},
  author        = {Bajcsy, Ruzena},
  journal       = {Proceedings of the IEEE},
  year          = {1988},
  volume        = {76},
  number        = {8},
  pages         = {996--1005},
  doi           = {10.1109/5.5968},
  url           = {https://doi.org/10.1109/5.5968},
}

@article{aloimonos1988active,
  title         = {{Active Vision}},
  author        = {Aloimonos, Yiannis and Weiss, Isaac and Bandyopadhyay, Amit},
  journal       = {International Journal of Computer Vision},
  year          = {1988},
  volume        = {1},
  number        = {4},
  pages         = {333--356},
  doi           = {10.1007/BF00133571},
  url           = {https://doi.org/10.1007/BF00133571},
}

@article{ballard1991animate,
  title         = {{Animate Vision}},
  author        = {Ballard, Dana H.},
  journal       = {Artificial Intelligence},
  year          = {1991},
  volume        = {48},
  number        = {1},
  pages         = {57--86},
  doi           = {10.1016/0004-3702(91)90080-4},
  url           = {https://doi.org/10.1016/0004-3702(91)90080-4},
}

@article{bajcsy2018revisiting,
  title         = {{Revisiting Active Perception}},
  author        = {Bajcsy, Ruzena and Aloimonos, Yiannis and Tsotsos, John K.},
  journal       = {Autonomous Robots},
  year          = {2018},
  volume        = {42},
  number        = {2},
  pages         = {177--196},
  doi           = {10.1007/s10514-017-9615-3},
  eprint        = {1603.02729},
  archivePrefix = {arXiv},
  url           = {https://doi.org/10.1007/s10514-017-9615-3},
}

@article{bohg2017interactive,
  title         = {{Interactive Perception: Leveraging Action in Perception and Perception in Action}},
  author        = {Bohg, Jeannette and Hausman, Karol and Sankaran, Bharath and Brock, Oliver and Kragic, Danica and Schaal, Stefan and Sukhatme, Gaurav},
  journal       = {IEEE Transactions on Robotics},
  year          = {2017},
  volume        = {33},
  number        = {6},
  pages         = {1273--1291},
  doi           = {10.1109/TRO.2017.2721939},
  eprint        = {1604.03670},
  archivePrefix = {arXiv},
  url           = {https://doi.org/10.1109/TRO.2017.2721939},
}

@inproceedings{yamauchi1997frontier,
  title         = {{A Frontier-Based Approach for Autonomous Exploration}},
  author        = {Yamauchi, Brian},
  booktitle     = {IEEE International Symposium on Computational Intelligence in Robotics and Automation},
  year          = {1997},
  url           = {https://www.robotfrontier.com/papers/cira97.pdf},
}

@inproceedings{wenhardt2006information,
  title         = {{An Information Theoretic Approach for Next Best View Planning in 3D Reconstruction}},
  author        = {Wenhardt, Stefan and Deutsch, Benjamin and Hornegger, Joachim and Niemann, Heinrich and Denzler, Joachim},
  booktitle     = {International Conference on Pattern Recognition},
  year          = {2006},
  volume        = {1},
  pages         = {103--106},
  doi           = {10.1109/ICPR.2006.253},
  url           = {https://doi.org/10.1109/ICPR.2006.253},
}

@article{atanasov2014nonmyopic,
  title         = {{Nonmyopic View Planning for Active Object Classification and Pose Estimation}},
  author        = {Atanasov, Nikolay and Sankaran, Bharath and Le Ny, Jerome and Pappas, George J. and Daniilidis, Kostas},
  journal       = {IEEE Transactions on Robotics},
  year          = {2014},
  volume        = {30},
  number        = {5},
  pages         = {1078--1090},
  doi           = {10.1109/TRO.2014.2320795},
  url           = {https://doi.org/10.1109/TRO.2014.2320795},
}

@inproceedings{jayaraman2016lookahead,
  title         = {{Look-ahead before you leap: End-to-end active recognition by forecasting the effect of motion}},
  author        = {Jayaraman, Dinesh and Grauman, Kristen},
  booktitle     = {European Conference on Computer Vision},
  year          = {2016},
  eprint        = {1605.00164},
  archivePrefix = {arXiv},
  url           = {https://arxiv.org/abs/1605.00164},
}

@inproceedings{jayaraman2018lookaround,
  title         = {{Learning to Look Around: Intelligently Exploring Unseen Environments for Unknown Tasks}},
  author        = {Jayaraman, Dinesh and Grauman, Kristen},
  booktitle     = {IEEE Conference on Computer Vision and Pattern Recognition},
  year          = {2018},
  pages         = {1238--1247},
  url           = {https://www.cs.utexas.edu/~grauman/papers/lookaround_cvpr2018.pdf},
}

@inproceedings{pathak2017curiosity,
  title         = {{Curiosity-driven Exploration by Self-supervised Prediction}},
  author        = {Pathak, Deepak and Agrawal, Pulkit and Efros, Alexei A. and Darrell, Trevor},
  booktitle     = {International Conference on Machine Learning},
  year          = {2017},
  pages         = {2778--2787},
  eprint        = {1705.05363},
  archivePrefix = {arXiv},
  url           = {https://proceedings.mlr.press/v70/pathak17a.html},
}

@inproceedings{burda2019rnd,
  title         = {{Exploration by Random Network Distillation}},
  author        = {Burda, Yuri and Edwards, Harrison and Storkey, Amos and Klimov, Oleg},
  booktitle     = {International Conference on Learning Representations},
  year          = {2019},
  eprint        = {1810.12894},
  archivePrefix = {arXiv},
  url           = {https://arxiv.org/abs/1810.12894},
}

@inproceedings{chaplot2020activeneuralslam,
  title         = {{Learning to Explore using Active Neural SLAM}},
  author        = {Chaplot, Devendra Singh and Gandhi, Dhiraj and Gupta, Saurabh and Gupta, Abhinav and Salakhutdinov, Ruslan},
  booktitle     = {International Conference on Learning Representations},
  year          = {2020},
  eprint        = {2004.05155},
  archivePrefix = {arXiv},
  url           = {https://arxiv.org/abs/2004.05155},
}

@inproceedings{chaplot2020semantic,
  title         = {{Semantic Curiosity for Active Visual Learning}},
  author        = {Chaplot, Devendra Singh and Jiang, Helen and Gupta, Saurabh and Gupta, Abhinav},
  booktitle     = {European Conference on Computer Vision},
  year          = {2020},
  eprint        = {2006.09367},
  archivePrefix = {arXiv},
  url           = {https://arxiv.org/abs/2006.09367},
}

@article{ramakrishnan2021exploration,
  title         = {{An Exploration of Embodied Visual Exploration}},
  author        = {Ramakrishnan, Santhosh K. and Jayaraman, Dinesh and Grauman, Kristen},
  journal       = {International Journal of Computer Vision},
  year          = {2021},
  doi           = {10.1007/s11263-021-01437-z},
  url           = {https://vision.cs.utexas.edu/projects/exploring-exploration/},
}

@inproceedings{das2018embodied,
  title         = {{Embodied Question Answering}},
  author        = {Das, Abhishek and Datta, Samyak and Gkioxari, Georgia and Lee, Stefan and Parikh, Devi and Batra, Dhruv},
  booktitle     = {IEEE Conference on Computer Vision and Pattern Recognition},
  year          = {2018},
  url           = {https://openaccess.thecvf.com/content_cvpr_2018/html/Das_Embodied_Question_Answering_CVPR_2018_paper.html},
}

@inproceedings{gordon2018iqa,
  title         = {{IQA: Visual Question Answering in Interactive Environments}},
  author        = {Gordon, Daniel and Kembhavi, Aniruddha and Rastegari, Mohammad and Redmon, Joseph and Fox, Dieter and Farhadi, Ali},
  booktitle     = {IEEE Conference on Computer Vision and Pattern Recognition},
  year          = {2018},
  pages         = {4089--4098},
  url           = {https://openaccess.thecvf.com/content_cvpr_2018/html/Gordon_IQA_Visual_Question_CVPR_2018_paper.html},
}

@article{anand2018blindfold,
  title         = {{Blindfold Baselines for Embodied QA}},
  author        = {Anand, Ankesh and Belilovsky, Eugene and Kastner, Kyle and Larochelle, Hugo and Courville, Aaron},
  journal       = {arXiv preprint arXiv:1811.05013},
  year          = {2018},
  eprint        = {1811.05013},
  archivePrefix = {arXiv},
  url           = {https://arxiv.org/abs/1811.05013},
}

@inproceedings{majumdar2024openeqa,
  title         = {{OpenEQA: Embodied Question Answering in the Era of Foundation Models}},
  author        = {Majumdar, Arjun and Ajay, Anurag and Zhang, Xiaohan and Putta, Pranav and Yenamandra, Sriram and Henaff, Mikael and Silwal, Sneha and Mcvay, Paul and Maksymets, Oleksandr and Arnaud, Sergio and Yadav, Karmesh and Li, Qiyang and Newman, Ben and Sharma, Mohit and Berges, Vincent and Zhang, Shiqi and Agrawal, Pulkit and Bisk, Yonatan and Batra, Dhruv and Kalakrishnan, Mrinal and Meier, Franziska and Paxton, Chris and Sax, Alexander and Rajeswaran, Aravind},
  booktitle     = {IEEE/CVF Conference on Computer Vision and Pattern Recognition},
  year          = {2024},
  pages         = {16488--16498},
  url           = {https://openaccess.thecvf.com/content/CVPR2024/html/Majumdar_OpenEQA_Embodied_Question_Answering_in_the_Era_of_Foundation_Models_CVPR_2024_paper.html},
}

@inproceedings{jiang2025destination,
  title         = {{Beyond the Destination: A Novel Benchmark for Exploration-Aware Embodied Question Answering}},
  author        = {Jiang, Kaixuan and Liu, Yang and Chen, Weixing and Luo, Jingzhou and Chen, Ziliang and Pan, Ling and Li, Guanbin and Lin, Liang},
  booktitle     = {IEEE/CVF International Conference on Computer Vision},
  year          = {2025},
  eprint        = {2503.11117},
  archivePrefix = {arXiv},
  url           = {https://arxiv.org/abs/2503.11117},
}

@inproceedings{das2018neuralmodular,
  title         = {{Neural Modular Control for Embodied Question Answering}},
  author        = {Das, Abhishek and Gkioxari, Georgia and Lee, Stefan and Parikh, Devi and Batra, Dhruv},
  booktitle     = {Conference on Robot Learning},
  year          = {2018},
  pages         = {53--62},
  eprint        = {1810.11181},
  archivePrefix = {arXiv},
  url           = {https://proceedings.mlr.press/v87/das18a.html},
}

@inproceedings{ren2024explore,
  title         = {{Explore until Confident: Efficient Exploration for Embodied Question Answering}},
  author        = {Ren, Allen Z. and Clark, Jaden and Dixit, Anushri and Itkina, Masha and Majumdar, Anirudha and Sadigh, Dorsa},
  booktitle     = {Robotics: Science and Systems},
  year          = {2024},
  eprint        = {2403.15941},
  archivePrefix = {arXiv},
  url           = {https://arxiv.org/abs/2403.15941},
}

@article{sripada2024scene,
  title         = {{Scene Exploration by Vision-Language Models}},
  author        = {Sripada, Venkatesh and Carter, Samuel and Guerin, Frank and Ghalamzan, Amir},
  journal       = {arXiv preprint arXiv:2409.17641},
  year          = {2024},
  eprint        = {2409.17641},
  archivePrefix = {arXiv},
  url           = {https://arxiv.org/abs/2409.17641},
}

@inproceedings{frahm2026prunethenplan,
  title         = {{Prune-Then-Plan: Step-Level Calibration for Stable Frontier Exploration in Embodied Question Answering}},
  author        = {Frahm, Noah and Patel, Prakrut and Zhang, Yue and Yu, Shoubin and Bansal, Mohit and Sengupta, Roni},
  booktitle     = {Findings of the IEEE/CVF Conference on Computer Vision and Pattern Recognition},
  year          = {2026},
  eprint        = {2511.19768},
  archivePrefix = {arXiv},
  url           = {https://noahfrahm.github.io/Prune-Then-Plan-project-page/},
}

@article{zhai2025tooleqa,
  title         = {{Multi-Step Reasoning for Embodied Question Answering via Tool Augmentation}},
  author        = {Zhai, Mingliang and Liang, Hansheng and Fan, Xiaomeng and Gao, Zhi and Li, Chuanhao and Sun, Che and Bin, Xu and Wu, Yuwei and Jia, Yunde},
  journal       = {arXiv preprint arXiv:2510.20310},
  year          = {2025},
  eprint        = {2510.20310},
  archivePrefix = {arXiv},
  url           = {https://arxiv.org/abs/2510.20310},
}

@article{koo2025ambulatory,
  title         = {{Toward Ambulatory Vision: Learning Visually-Grounded Active View Selection}},
  author        = {Koo, Juil and Choi, Daehyeon and Youn, Sangwoo and Lee, Phillip Y. and Sung, Minhyuk},
  journal       = {arXiv preprint arXiv:2512.13250},
  year          = {2025},
  eprint        = {2512.13250},
  archivePrefix = {arXiv},
  url           = {https://arxiv.org/abs/2512.13250},
}

@article{huang2026iperceive,
  title         = {{I-Perceive: A Foundation Model for Vision-Language Active Perception}},
  author        = {Huang, Yongxi and Wang, Zhuohang and Tang, Wenjing and He, Xinyu and Lu, Cewu and Cai, Panpan},
  journal       = {arXiv preprint arXiv:2603.00600},
  year          = {2026},
  eprint        = {2603.00600},
  archivePrefix = {arXiv},
  url           = {https://arxiv.org/abs/2603.00600v3},
}

@inproceedings{yang2025threedmem,
  title         = {{3D-Mem: 3D Scene Memory for Embodied Exploration and Reasoning}},
  author        = {Yang, Yuncong and Yang, Han and Zhou, Jiachen and Chen, Peihao and Zhang, Hongxin and Du, Yilun and Gan, Chuang},
  booktitle     = {IEEE/CVF Conference on Computer Vision and Pattern Recognition},
  year          = {2025},
  pages         = {17294--17303},
  url           = {https://openaccess.thecvf.com/content/CVPR2025/html/Yang_3D-Mem_3D_Scene_Memory_for_Embodied_Exploration_and_Reasoning_CVPR_2025_paper.html},
}

@inproceedings{saxena2025grapheqa,
  title         = {{GraphEQA: Using 3D Semantic Scene Graphs for Real-time Embodied Question Answering}},
  author        = {Saxena, Saumya and Buchanan, Blake and Paxton, Chris and Liu, Peiqi and Chen, Bingqing and Vaskevicius, Narunas and Palmieri, Luigi and Francis, Jonathan and Kroemer, Oliver},
  booktitle     = {Conference on Robot Learning},
  year          = {2025},
  pages         = {2714--2742},
  eprint        = {2412.14480},
  archivePrefix = {arXiv},
  url           = {https://proceedings.mlr.press/v305/saxena25a.html},
}

@article{zhai2025memory,
  title         = {{Memory-Centric Embodied Question Answering}},
  author        = {Zhai, Mingliang and Gao, Zhi and Wu, Yuwei and Jia, Yunde},
  journal       = {arXiv preprint arXiv:2505.13948},
  year          = {2025},
  eprint        = {2505.13948},
  archivePrefix = {arXiv},
  url           = {https://arxiv.org/abs/2505.13948},
}

@inproceedings{liu2026sapave,
  title         = {{SaPaVe: Towards Active Perception and Manipulation in Vision-Language-Action Models for Robotics}},
  author        = {Liu, Mengzhen and Zhou, Enshen and Chi, Cheng and Han, Yi and Rong, Shanyu and Chen, Liming and Wang, Pengwei and Wang, Zhongyuan and Zhang, Shanghang},
  booktitle     = {IEEE/CVF Conference on Computer Vision and Pattern Recognition},
  year          = {2026},
  pages         = {37164--37174},
  eprint        = {2603.12193},
  archivePrefix = {arXiv},
  url           = {https://openaccess.thecvf.com/content/CVPR2026/html/Liu_SaPaVe_Towards_Active_Perception_and_Manipulation_in_Vision-Language_Action_Models_CVPR_2026_paper.html},
}

@misc{qwen38,
  title        = {{Qwen3.8-27B}},
  author       = {{Qwen Team}},
  year         = {2026},
  month        = {August},
  howpublished = {Model card. \url{https://huggingface.co/Qwen/Qwen3.8-27B}},
  url          = {https://huggingface.co/Qwen/Qwen3.8-27B},
  note         = {Accessed: 2026-11-16},
}

@misc{meta2026museglimmer,
  title        = {{Muse Glimmer-30B}},
  author       = {{Meta Superintelligence Labs}},
  year         = {2026},
  month        = {August},
  howpublished = {Model card. \url{https://huggingface.co/meta-models/Muse-Glimmer-30B}},
  url          = {https://huggingface.co/meta-models/Muse-Glimmer-30B},
  note         = {Accessed: 2026-10-01},
}

@article{tan2023knowledge,
  title         = {{Knowledge-Based Embodied Question Answering}},
  author        = {Tan, Sinan and Ge, Mengmeng and Guo, Di and Liu, Huaping and Sun, Fuchun},
  journal       = {IEEE Transactions on Pattern Analysis and Machine Intelligence},
  year          = {2023},
  volume        = {45},
  number        = {10},
  pages         = {11948--11960},
  doi           = {10.1109/TPAMI.2023.3277206},
  eprint        = {2109.07872},
  archivePrefix = {arXiv},
  url           = {https://doi.org/10.1109/TPAMI.2023.3277206},
}

@inproceedings{kaur2021askexplore,
  title         = {{Ask \& Explore: Grounded Question Answering for Curiosity-Driven Exploration}},
  author        = {Kaur, Jivat Neet and Jiang, Yiding and Liang, Paul Pu},
  booktitle     = {ICLR Workshop on Embodied Multimodal Learning},
  year          = {2021},
  eprint        = {2104.11902},
  archivePrefix = {arXiv},
  url           = {https://eml-workshop.github.io/Papers/A3.pdf},
}

@inproceedings{carta2022eager,
  title         = {{EAGER: Asking and Answering Questions for Automatic Reward Shaping in Language-guided RL}},
  author        = {Carta, Thomas and Oudeyer, Pierre-Yves and Sigaud, Olivier and Lamprier, Sylvain},
  booktitle     = {Advances in Neural Information Processing Systems},
  year          = {2022},
  volume        = {35},
  pages         = {12478--12490},
  doi           = {10.52202/068431-0906},
  url           = {https://proceedings.neurips.cc/paper_files/paper/2022/hash/50eb39ab717507cccbe2b8590de32030-Abstract-Conference.html},
}

@inproceedings{zhang2026fasteqa,
  title         = {{FAST-EQA: Efficient Embodied Question Answering with Global and Local Region Relevancy}},
  author        = {Zhang, Haochen and Savaliya, Nirav and Siddiqui, Faizan and Sachdeva, Enna},
  booktitle     = {IEEE/CVF Winter Conference on Applications of Computer Vision},
  year          = {2026},
  pages         = {1664--1673},
  url           = {https://openaccess.thecvf.com/content/WACV2026/html/Zhang_FAST-EQA_Efficient_Embodied_Question_Answering_with_Global_and_Local_Region_WACV_2026_paper.html},
}

@inproceedings{yuan2026pred,
  title         = {{Predict Before You Explore: Predictive Planning with Specialized Memory for Embodied Question Answering}},
  author        = {Yuan, Bowen and You, Sisi and Bao, Bing-Kun},
  booktitle     = {IEEE/CVF Conference on Computer Vision and Pattern Recognition},
  year          = {2026},
  pages         = {29610--29619},
  url           = {https://openaccess.thecvf.com/content/CVPR2026/html/Yuan_Predict_Before_You_Explore_Predictive_Planning_with_Specialized_Memory_for_CVPR_2026_paper.html},
}

@inproceedings{ginting2025mindpalace,
  title         = {{Enter the Mind Palace: Reasoning and Planning for Long-term Active Embodied Question Answering}},
  author        = {Ginting, Muhammad Fadhil and Kim, Dong-Ki and Meng, Xiangyun and Reinke, Andrzej Marek and Krishna, Bandi Jai and Kayhani, Navid and Peltzer, Oriana and Fan, David and Shaban, Amirreza and Kim, Sung-Kyun and Kochenderfer, Mykel and Agha-mohammadi, Ali-akbar and Omidshafiei, Shayegan},
  booktitle     = {Conference on Robot Learning},
  year          = {2025},
  volume        = {305},
  series        = {Proceedings of Machine Learning Research},
  pages         = {5072--5106},
  url           = {https://proceedings.mlr.press/v305/ginting25a.html},
}

@article{wang2026shaper,
  title         = {{Self-Evolving Embodied Agents via Skill-Harness Evolution}},
  author        = {Wang, Peidong and Ma, Zhiming and Chang, Ying and Luo, Xufang and Zhang, Yiqun and Wang, Zihan and Yang, Xiaocui and Feng, Shi and Yang, Yuqing and Li, Dongsheng},
  journal       = {arXiv preprint arXiv:2608.11350},
  year          = {2026},
  eprint        = {2608.11350},
  archivePrefix = {arXiv},
  url           = {https://arxiv.org/abs/2608.11350v2},
}

@article{chen2026agentspec,
  title         = {{AgentSpec: Understanding Embodied Agent Scaffolds Through Controlled Composition}},
  author        = {Chen, Jixuan and Shen, Jianzhi and Kang, Haoqiang and Hong, Zhi and Jiang, Qingyi and Bose, Soham and Zhang, Yiming and Leng, Leon and Vyas, Amit and Mao, Lingjun and Ouyang, Siru and Zhou, Kun and Qin, Lianhui},
  journal       = {arXiv preprint arXiv:2606.14674},
  year          = {2026},
  eprint        = {2606.14674},
  archivePrefix = {arXiv},
  url           = {https://arxiv.org/abs/2606.14674v1},
}

@article{goli2026recuriosity,
  title         = {{Remember to be Curious: Episodic Context and Persistent Worlds for 3D Exploration}},
  author        = {Goli, Lily and Kerr, Justin and Reda, Daniele and Jacobson, Alec and Tagliasacchi, Andrea and Kanazawa, Angjoo},
  journal       = {arXiv preprint arXiv:2605.22814},
  year          = {2026},
  eprint        = {2605.22814},
  archivePrefix = {arXiv},
  url           = {https://arxiv.org/abs/2605.22814},
}

@inproceedings{zhu2025mtu3d,
  title         = {{Move to Understand a 3D Scene: Bridging Visual Grounding and Exploration for Efficient and Versatile Embodied Navigation}},
  author        = {Zhu, Ziyu and Wang, Xilin and Li, Yixuan and Zhang, Zhuofan and Ma, Xiaojian and Chen, Yixin and Jia, Baoxiong and Liang, Wei and Yu, Qian and Deng, Zhidong and Huang, Siyuan and Li, Qing},
  booktitle     = {IEEE/CVF International Conference on Computer Vision},
  year          = {2025},
  pages         = {8120--8132},
  url           = {https://openaccess.thecvf.com/content/ICCV2025/html/Zhu_Move_to_Understand_a_3D_Scene_Bridging_Visual_Grounding_and_ICCV_2025_paper.html},
}

@article{martinovic2026stream,
  title         = {{I Have a Stream: Making Self-Supervised Learning Work on Continuous Video}},
  author        = {Martinovi{\'c}, Ivan and Knobel, Lukas and Asano, Yuki M.},
  journal       = {arXiv preprint arXiv:2609.40333},
  year          = {2026},
  eprint        = {2609.40333},
  archivePrefix = {arXiv},
  url           = {https://arxiv.org/abs/2609.40333},
}

@article{kim2024openvla,
  title         = {{OpenVLA: An Open-Source Vision-Language-Action Model}},
  author        = {Kim, Moo Jin and Pertsch, Karl and Karamcheti, Siddharth and Xiao, Ted and Balakrishna, Ashwin and Nair, Suraj and Rafailov, Rafael and Foster, Ethan and Lam, Grace and Sanketi, Pannag and Vuong, Quan and Kollar, Thomas and Burchfiel, Benjamin and Tedrake, Russ and Sadigh, Dorsa and Levine, Sergey and Liang, Percy and Finn, Chelsea},
  journal       = {arXiv preprint arXiv:2406.09246},
  year          = {2024},
  eprint        = {2406.09246},
  archivePrefix = {arXiv},
  url           = {https://arxiv.org/abs/2406.09246},
}

@article{ahn2022saycan,
  title         = {{Do As I Can, Not As I Say: Grounding Language in Robotic Affordances}},
  author        = {Ahn, Michael and Brohan, Anthony and Brown, Noah and Chebotar, Yevgen and Cortes, Omar and David, Byron and Finn, Chelsea and Fu, Chuyuan and Gopalakrishnan, Keerthana and Hausman, Karol and Herzog, Alex and Ho, Daniel and Hsu, Jasmine and Ibarz, Julian and Ichter, Brian and Irpan, Alex and Jang, Eric and Jauregui Ruano, Rosario and Jeffrey, Kyle and Jesmonth, Sally and Joshi, Nikhil J. and Julian, Ryan and Kalashnikov, Dmitry and Kuang, Yuheng and Lee, Kuang-Huei and Levine, Sergey and Lu, Yao and Luu, Linda and Parada, Carolina and Pastor, Peter and Quiambao, Jornell and Rao, Kanishka and Rettinghouse, Jarek and Reyes, Diego and Sermanet, Pierre and Sievers, Nicolas and Tan, Clayton and Toshev, Alexander and Vanhoucke, Vincent and Xia, Fei and Xiao, Ted and Xu, Peng and Xu, Sichun and Yan, Mengyuan and Zeng, Andy},
  journal       = {arXiv preprint arXiv:2204.01691},
  year          = {2022},
  eprint        = {2204.01691},
  archivePrefix = {arXiv},
  url           = {https://arxiv.org/abs/2204.01691},
}

@inproceedings{huang2023voxposer,
  title         = {{VoxPoser: Composable 3D Value Maps for Robotic Manipulation with Language Models}},
  author        = {Huang, Wenlong and Wang, Chen and Zhang, Ruohan and Li, Yunzhu and Wu, Jiajun and Fei-Fei, Li},
  booktitle     = {Conference on Robot Learning},
  year          = {2023},
  volume        = {229},
  series        = {Proceedings of Machine Learning Research},
  pages         = {540--562},
  url           = {https://proceedings.mlr.press/v229/huang23b.html},
}

@article{wang2023voyager,
  title         = {{Voyager: An Open-Ended Embodied Agent with Large Language Models}},
  author        = {Wang, Guanzhi and Xie, Yuqi and Jiang, Yunfan and Mandlekar, Ajay and Xiao, Chaowei and Zhu, Yuke and Fan, Linxi and Anandkumar, Anima},
  journal       = {arXiv preprint arXiv:2305.16291},
  year          = {2023},
  eprint        = {2305.16291},
  archivePrefix = {arXiv},
  url           = {https://arxiv.org/abs/2305.16291},
}

@inproceedings{rusu2016distillation,
  title         = {{Policy Distillation}},
  author        = {Rusu, Andrei A. and Gomez Colmenarejo, Sergio and Gulcehre, Caglar and Desjardins, Guillaume and Kirkpatrick, James and Pascanu, Razvan and Mnih, Volodymyr and Kavukcuoglu, Koray and Hadsell, Raia},
  booktitle     = {International Conference on Learning Representations},
  year          = {2016},
  url           = {https://arxiv.org/abs/1511.06295},
}

@misc{lekiwi,
  title         = {{LeKiwi}},
  author        = {Kooijmans, Pepijn and Chandaka, Manav and Chandaka, Bhargav and Wang, Gloria and Patel, Advait},
  howpublished  = {Software and hardware project},
  year          = {n.d.},
  url           = {https://github.com/SIGRobotics-UIUC/LeKiwi},
  note          = {Accessed October 7, 2026},
}

@inproceedings{bajcsy1985active,
  title={Active perception vs. passive perception},
  author={Bajcsy, Ruzena},
  booktitle={Proc. of IEEE Workshop on Computer Vision},
  pages={55--62},
  year={1985}
}

@article{brohan2023rt,
  title={Rt-2: Vision-language-action models transfer web knowledge to robotic control},
  author={Brohan, Anthony and Brown, Noah and Carbajal, Justice and Chebotar, Yevgen and Chen, Xi and Choromanski, Krzysztof and Ding, Tianli and Driess, Danny and Dubey, Avinava and Finn, Chelsea and others},
  journal={arXiv preprint arXiv:2307.15818},
  year={2023}
}

@inproceedings{yao2023react,
  title     = {{ReAct}: Synergizing Reasoning and Acting in Language Models},
  author    = {Yao, Shunyu and Zhao, Jeffrey and Yu, Dian and Du, Nan and Shafran, Izhak and Narasimhan, Karthik and Cao, Yuan},
  booktitle = {International Conference on Learning Representations},
  year      = {2023}
}
    \clearpage
}

\clearpage
\appendix
\onecolumn
\renewcommand{\topfraction}{0.9}
\renewcommand{\bottomfraction}{0.8}
\renewcommand{\textfraction}{0.08}
\renewcommand{\floatpagefraction}{0.8}
\setcounter{topnumber}{3}
\setcounter{bottomnumber}{2}
\setcounter{totalnumber}{5}
\setlength{\textfloatsep}{10pt plus 2pt minus 2pt}
\setlength{\intextsep}{9pt plus 2pt minus 2pt}
\etocdepthtag.toc{mtappendix}
\hypersetup{linkcolor=black}
\etocsettagdepth{mtchapter}{none}
\etocsettagdepth{mtappendix}{subsection}
\tableofcontents
\hypersetup{linkcolor=linkred}
\clearpage

\Needspace{8\baselineskip}
\section{Extended Related Work}
\label{app:related-work}

This section follows the three topics of Section~\ref{sec:related-work}, active perception, VLMs for exploration, and VLMs as policies.
We expand the three observation-selection camps, compare VLM-based systems and their support conditions, and connect observation selection to goal-directed action.

\subsection{Active perception}

\paragraphstart\textbf{1)}~\emph{Planning.}
Active perception predates language-conditioned agents.
Its defining requirement is a perceptual goal that guides sensing, whether that goal is specified through a question, a recognition objective, or a reconstruction loss~\cite{bajcsy1988active,bajcsy2018revisiting}.
For object classification and pose estimation, Atanasov et al.~\cite{atanasov2014nonmyopic} maintain a belief over object hypotheses and choose views by trading expected decision quality against movement costs.
The planner uses a model of how observations depend on those hypotheses.
The model can also be learned, as in visual foresight, which plans actions through a video prediction model~\cite{ebert2018visualforesight}.
Interactive perception extends the available information sources to physical actions that expose properties through their effects~\cite{bohg2017interactive}.
Both observation utility and acquisition cost guide the decision.

\paragraphstart\textbf{2)}~\emph{Policy learning.}
This camp learns an observation policy from demonstrations or interaction objectives, which can be task-directed or task-agnostic.
Learning to Look Around trains an observation policy to infer unseen views and demonstrates transfer to other tasks~\cite{jayaraman2018lookaround}.
EQA, Neural Modular Control, and IQA place the question directly in the decision process~\cite{das2018embodied,das2018neuralmodular,gordon2018iqa}.
IQA's hierarchical planner can request navigation, scanning, manipulation, or an answer, and its reward includes both answer correctness and action costs.
Language can also enter as an auxiliary reward.
Ask \& Explore rewards transitions that change answers to questions about the scene, encouraging semantically meaningful interaction~\cite{kaur2021askexplore}, and EAGER generates questions from a task instruction and rewards trajectories that allow a learned answerer to recover missing instruction content~\cite{carta2022eager}.
These objectives guide goal-directed behavior, but neither is equivalent to gathering evidence for an unknown answer to a fixed user question.

Within policy learning, several objectives encourage useful experience before a particular downstream question is known.
ICM rewards error in predicting action-conditioned transitions in a learned feature space~\cite{pathak2017curiosity}.
RND rewards a predictor's error against the outputs of a fixed, randomly initialized network, using prediction difficulty as a novelty signal~\cite{burda2019rnd}.
These mechanisms supply exploration rewards to a policy learner.
Ramakrishnan et al.~\cite{ramakrishnan2021exploration} compare curiosity, novelty, coverage, and reconstruction under a common exploration framework.
Active Neural SLAM combines a learned map with a coverage-trained global policy and local navigation~\cite{chaplot2020activeneuralslam}.
Remember to be Curious uses online 3D reconstruction to supply a persistent curiosity reward and trains a policy with episodic visual context~\cite{goli2026recuriosity}.
Its deployed policy acts from RGB history without maintaining the reconstruction used for training.
Broad exploration and question-conditioned evidence gathering therefore optimize different notions of usefulness, even with identical actions.

\paragraphstart\textbf{3)}~\emph{Semantic-guided search.}
Question conditioning also occurs without training a new observation policy.
Explore-EQA combines a VLM's judgments of question-relevant regions with a geometric map to guide frontier exploration~\cite{ren2024explore}.
K-EQA translates questions into programs over a knowledge base and a scene graph to identify relevant regions before route planning~\cite{tan2023knowledge}.
These mechanisms differ from visual novelty, which measures how an observation differs from previous experience.
\paragraphstart\textbf{Task conditioning and hybrid systems.}
Task-directed and task-agnostic objectives cut across these approaches, and learned components can be combined with planning or semantic search.
Question-independent frontier exploration can also use an explicit rule to expand the boundary between known and unknown space~\cite{yamauchi1997frontier}, rather than learning a policy.
Our comparisons start with random-action and fixed-scan controls, then include one representative from each camp, an Atanasov-style planner, a VG-AVS-style selector, and Explore-EQA, with a common frozen final reader.

\subsection{Vision-language models for exploration}

We first discuss learned observation selectors and memory-based semantic search, then direct use of frozen models and the conditions for evaluating their evidence and costs.
Pretrained VLMs can guide observation at several levels of control.
Table~\ref{tab:related-policies} contrasts representative decisions and the mechanisms that support them.
A navigation target, a camera pose, and a primitive action impose different control requirements.
Likewise, a policy supplied with a geometric map has different inputs from one acting on images and execution feedback.
These differences matter when attributing performance to the model or to its surrounding system.

\begin{table}[ht]
\centering
\caption{\textbf{Representative observation policies.} Observation decisions and associated learning, memory, and control components.}
\label{tab:related-policies}
\small
\setlength{\tabcolsep}{4pt}
\renewcommand{\arraystretch}{1.16}
\begin{tabularx}{\linewidth}{@{}>{\raggedright\arraybackslash}p{0.20\linewidth}>{\raggedright\arraybackslash}p{0.32\linewidth}>{\raggedright\arraybackslash}X@{}}
\toprule
Work & Observation decision & Learning and execution support \\
\midrule
IQA / HIMN~\cite{gordon2018iqa} & Choose navigation, scanning, manipulation, or answering for a question. & Learned hierarchical planner with semantic memory, supervised components, and a navigation planner. \\
K-EQA~\cite{tan2023knowledge} & Identify question-relevant regions and plan visits. & Learned question-to-program translation, a knowledge base, a 3D scene graph, and search-based route planning. \\
Explore-EQA~\cite{ren2024explore} & Score exploration directions by question relevance and decide when to answer. & Pretrained VLM, RGB-D occupancy mapping, frontier navigation, and calibration data for stopping. \\
AP-VLM~\cite{sripada2024scene} & Select a robot camera position and orientation to resolve a query. & Visual grid prompting, marker-based coordinate calibration, context history, and robot motion execution. \\
3D-Mem~\cite{yang2025threedmem} & Select an unexplored frontier or answer from stored views. & RGB-D observations and poses, object-based memory snapshots, frontier snapshots, and navigation. \\
Pred-EQA~\cite{yuan2026pred} & Predict evidence locations, revise exploration branches, and select frontiers. & VLM planner and executor, textual structural memory, visual evidence memory, and frontier navigation. \\
VG-AVS~\cite{koo2025ambulatory} & Predict a camera movement toward a view that answers the question. & Supervised fine-tuning and reinforcement learning for horizontal translation and yaw at fixed height. \\
I-Perceive~\cite{huang2026iperceive} & Predict camera pose and field of view from images and a language instruction. & Learned semantic--geometric fusion with viewpoint supervision, followed by adaptation of the VLM backbone. \\
SaPaVe~\cite{liu2026sapave} & Move the camera and manipulate objects for a task. & Camera supervision followed by manipulation training, with separate camera and body actions. \\
\bottomrule
\end{tabularx}
\end{table}

\paragraphstart\textbf{Training observation-specific capabilities.}
Dedicated learning remains an active direction even when the policy starts from a foundation model.
MTU3D jointly learns object grounding and frontier selection from RGB-D exploration trajectories, and evaluates the collected observations through a separate VLM answerer~\cite{zhu2025mtu3d}.
ToolEQA trains a controller on question-answering trajectories that combine reasoning with tools for navigation and visual analysis~\cite{zhai2025tooleqa}.
VG-AVS trains a VLM on paired query and target views, then uses reinforcement learning to improve active view selection~\cite{koo2025ambulatory}.
Its local view-selection setting complements the longer navigation sequences studied in EQA.
I-Perceive first trains its geometric and fusion components with a frozen VLM, then adapts the VLM with LoRA during post-training~\cite{huang2026iperceive}.
SaPaVe first learns semantic camera control and subsequently trains active manipulation~\cite{liu2026sapave}.
These approaches learn observation-specific components or adapt the VLM itself.
Our results establish observation capability in a frozen VLM.
Under the same starting checkpoint, actions, budget, and frozen final reader, a VG-AVS-style selector trained with SFT and RL reaches 63.9\% macro accuracy on the 758 test questions, compared with 75.5\% for the frozen VLM with goals and outcome review (Table~\ref{tab:strategy-summary}).

\paragraphstart\textbf{Memory and semantic planning.}
Recent EQA systems use accumulated observations to guide further acquisition.
GraphEQA constructs a hierarchical scene graph and selects task-relevant images for a VLM planner~\cite{saxena2025grapheqa}.
MemoryEQA retrieves different context for planning, stopping, and answering~\cite{zhai2025memory}.
Pred-EQA separates persistent textual structure from visual evidence and revises predictions when observations contradict them~\cite{yuan2026pred}.
Mind Palace extends this problem across changing environments and past experiences, deciding how memory retrieval should guide present exploration~\cite{ginting2025mindpalace}.
These systems establish substantive precedents for maintaining observation goals and experience.
Our analysis holds model weights fixed to identify how observation context and reasoning affect the acquisition and interpretation of evidence, and where that existing capability still fails.

\paragraphstart\textbf{Evaluating the VLM as is.}
ESI-Bench lets frozen multimodal models select raw camera and interaction commands~\cite{hong2026esibench}.
It finds that active exploration beats passive viewing, that random multi-view adds noise rather than evidence, and attributes most failures to action blindness.
AP-VLM also uses a VLM prior to select camera positions and orientations through visual grid prompting~\cite{sripada2024scene}.
These systems establish precedents for direct use of pretrained observation capability.
We use ESI-Bench's evaluation setting to examine whether explicit goals, outcome review, and reasoning make that capability more effective.
ReAct interleaves free-form reasoning with actions~\cite{yao2023react}, and Appendix~\ref{app:record-control} compares this form of reasoning with explicit goals, predictions, and reviews under the same budget.
The same frozen model approaches oracle-view accuracy under these conditions, and evidence audits and interventions distinguish acquisition from interpretation failures.

\paragraphstart\textbf{External adaptation and controlled analysis.}
Keeping model weights fixed still leaves many ways to change an agent.
SHAPER searches over reusable skills and context-building code using target-environment training and validation rollouts while keeping its planner and executor frozen~\cite{wang2026shaper}.
Its ESI-Bench evaluation directly connects external adaptation to this benchmark.
AgentSpec exposes module interfaces for controlled composition, showing that memory, reasoning, and reflection can help or interfere with one another~\cite{chen2026agentspec}.
Both motivate evaluating model capability together with the conditions of its use.
We elicit active perception through model-generated observation goals, predictions, and outcome reviews, evaluate the complete configuration, and separate reasoning effects on acquisition and interpretation.
Simulation and physical-robot evaluations establish the scope of the pretrained capability.

\paragraphstart\textbf{Grounding answers in acquired observations.}
EQA evaluation has long faced the possibility that correct answers come from priors rather than exploration.
Blindfold baselines show that question-only predictors can exploit dataset biases~\cite{anand2018blindfold}.
OpenEQA distinguishes answering from supplied experience and answering through active exploration~\cite{majumdar2024openeqa}.
EXPRESS-Bench evaluates whether answers agree with acquired observations, in addition to correctness and path efficiency~\cite{jiang2025destination}.
Our same-model comparison of self-acquired and GT views and trajectory analysis examine the relation between acquired evidence and final task accuracy across ESI-Bench's spatial and physical tasks~\cite{hong2026esibench}.

\paragraphstart\textbf{Acquisition and computation costs.}
Efficient observation includes deciding when further evidence is worth its cost.
Explore-EQA combines semantic exploration with calibrated stopping~\cite{ren2024explore}.
Prune-Then-Plan calibrates VLM frontier scores using human judgments before selecting a surviving frontier~\cite{frahm2026prunethenplan}.
FAST-EQA uses question-relevant global and local search with bounded visual memory, and reports inference time as well as answer quality~\cite{zhang2026fasteqa}.
Mind Palace uses value of information to stop retrieving past memories when further retrieval would not improve the exploration plan~\cite{ginting2025mindpalace}.
These costs measure different resources: environment actions, travel distance, memory access, and model computation.

\subsection{Vision-language models as policies}

Vision-language-action models connect VLM knowledge to goal-directed motor commands through additional action training~\cite{brohan2023rt,kim2024openvla}.
Our study concerns the observation actions that supply evidence for a task.
The frozen VLM can both interpret observations and select actions to acquire further evidence without additional active perception training.
This extends the behavioral role of pretrained VLM knowledge to perception for action.

\Needspace{8\baselineskip}
\section{Prompt Specifications}
\label{app:prompts}

This appendix presents the common prompts for Active and Explicit goals and outcome review, followed by the task instructions and the mirror adjustments.
Each common prompt follows the actual message order.
Headings and italic insertion markers identify message components and image placement, while the prompt wording is preserved.
Prose and JSON are reflowed for readability.

\subsection{Active}
\label{app:authors-prompt}

Active supplies the benchmark's text history, past views, current image, and task prompt.
Its history records actions, answers, confidence, execution results, and reasoning.
The shared image-window clarification states which past images remain available while preserving the authors' rolling window.
The box shows the common prompt and image locations.

\Needspace{8\baselineskip}
\begin{tcolorbox}[promptbox,title={Prompt for Active}]
\small\setlength{\parindent}{0pt}\setlength{\parskip}{3pt}
\paragraphstart\textbf{System Prompt}\par
Return exactly one valid JSON object and nothing else.\par
\paragraphstart\textbf{User Prompt}\par
\paragraphstart\textbf{Action history (from round 2 onward)}\par
\begin{Verbatim}[fontsize=\small,breaklines=true,breakanywhere=true,breaksymbolleft={},breaksymbolright={}]
Action history so far:
Step {step}: action={action} answer={answer} conf={confidence:.2f} result={result} reasoning={reasoning}
\end{Verbatim}
\paragraphstart\textbf{Past views (when available)}\par
\begin{Verbatim}[fontsize=\small,breaklines=true,breakanywhere=true,breaksymbolleft={},breaksymbolright={}]
[Past view from step N]
\end{Verbatim}
\par\smallskip\textit{[Past-view image]}\par\smallskip
\paragraphstart\textbf{Current view}\par
\begin{Verbatim}[fontsize=\small,breaklines=true,breakanywhere=true,breaksymbolleft={},breaksymbolright={}]
[CURRENT VIEW - step N]
\end{Verbatim}
\par\smallskip\textit{[Current-view image]}\par\smallskip
\paragraphstart\textbf{Task-specific prompt}\par
\par\smallskip\textit{[Insert the task prompt for this question.]}\par\smallskip
\paragraphstart\textbf{Image input window}\par
\looseness=-1 IMAGE INPUT WINDOW (ordinary decision calls) The current view and available observations from the previous five rounds are eligible for image input. Views from earlier rounds are not resent as images; their existing action/reasoning text records remain in the history. Task-provided reference images are separate from this rolling window. An ordinary call has a 28-image limit, including references, current view, and physical-action extra views. References and current view take priority; oldest eligible history images are removed first when this limit is exceeded. Only images actually attached to this call are available for visual comparison. Earlier visual details are available only insofar as your previous text recorded them; a text record is not a replay of the earlier image. A task-owned post-action temporal review can supply its own ordered frame panel instead of the ordinary rolling window; its attached frames are the input.\par
\end{tcolorbox}
\subsection{Explicit goals and outcome review}
\label{app:goal-review-prompt}
\label{app:submission-prompt}

Our prompt links an observation goal to an action, its predicted visible effect, and the subsequent outcome review.
The model updates this state before selecting another action or submitting an answer.
Candidate answers remain null during exploration, and final submission uses \texttt{stop}.
The box preserves the message order, including task instructions, physical-command descriptions, the answer domain, and the initial state.

\Needspace{8\baselineskip}
\begin{tcolorbox}[promptbox,title={Prompt for \textcolor{white}{Explicit goals and outcome review}}]
\small\setlength{\parindent}{0pt}\setlength{\parskip}{2pt}
\paragraphstart\textbf{System Prompt}\par
Return exactly one valid JSON object and nothing else.\par
\paragraphstart\textbf{User Prompt}\par
\paragraphstart\textbf{Action history (from round 2 onward)}\par
\begin{Verbatim}[fontsize=\small,breaklines=true,breakanywhere=true,breaksymbolleft={},breaksymbolright={}]
Action history so far:
Step {step}: action={action} execution_status={execution_status} result={result} reasoning={reasoning} post_action_review={post_action_review}
\end{Verbatim}
\paragraphstart\textbf{Past views (when available)}\par
\begin{Verbatim}[fontsize=\small,breaklines=true,breakanywhere=true,breaksymbolleft={},breaksymbolright={}]
[Past view from step N]
\end{Verbatim}
\par\smallskip\textit{[Past-view image]}\par\smallskip
\paragraphstart\textbf{Current view}\par
\begin{Verbatim}[fontsize=\small,breaklines=true,breakanywhere=true,breaksymbolleft={},breaksymbolright={}]
[CURRENT VIEW - step N]
\end{Verbatim}
\par\smallskip\textit{[Current-view image]}\par\smallskip
\paragraphstart\textbf{Task-specific prompt}\par
\par\smallskip\textit{[Insert the task prompt for this question.]}\par\smallskip
\paragraphstart\textbf{NATIVE OBSERVATION GOAL AND ACTION FEEDBACK}\par
Solve the original task using its permitted native actions and answer domain. This output/submission contract replaces the original per-round answer and confidence format, confidence termination, and minimum-round rules only. The task's observation requirements and physical-verification requirements remain. Return exactly ONE JSON object.\par
The supplied \texttt{OBSERVATION\_LOOP\_STATE} is an episode-local record of your previous outputs and actual command dispatch. Goals and predictions are intentions, not observations or proof. Use the supplied images to judge actual outcomes.\par
CAMERA ACTION SEMANTICS (the ten camera commands only) These commands control the observation camera, not the robot body. They do not replace or change any task-specific physical commands.\par
\paragraphstart\textbf{move\_forward / move\_backward:}\par
Move 0.25 m along / opposite the camera's horizontal heading. The heading is world-up crossed with the camera's right axis, projected into the horizontal plane and normalized when its norm exceeds 1e-9. This is not movement along the tilted viewing ray.\par
\paragraphstart\textbf{move\_left / move\_right:}\par
Move 0.25 m opposite / along the camera's right axis projected into the horizontal plane and normalized when its norm exceeds 1e-9. This is sideways translation, not a turn. A horizontal projection whose norm is at most 1e-9 is left unnormalized; it produces zero or negligible translation rather than a full move.\par
\paragraphstart\textbf{move\_up:}\par
Increase world-coordinate z by 0.25 m without changing orientation.\par
\paragraphstart\textbf{move\_down:}\par
Set world-coordinate z to max(0.01 m, current z - 0.25 m). This is a world-coordinate bound, not measured clearance above the floor.\par
\paragraphstart\textbf{turn\_left / turn\_right:}\par
Rotate +15 / -15 degrees about the world vertical axis without translating.\par
\paragraphstart\textbf{turn\_up / turn\_down:}\par
\looseness=-1 Rotate +15 / -15 degrees about the camera's current local left-to-right axis without translating. There is no \mbox{automatic leveling or pitch limit.}\par
\looseness=-1 Camera translations leave orientation unchanged; rotations leave position unchanged. Moving up does not automatically aim the camera downward. No camera command automatically centers or keeps an object in view. The default camera adapter updates camera position without collision checks. Rendering can therefore show occlusion or unusable views inside geometry. Camera displacement does not establish that a robot can traverse that path. Image changes depend on pose, field of view and image location; translation effects also depend on depth. There is no fixed pixel shift per command. For commands actually executed: 24 consecutive same-direction yaw commands rotate through 360 degrees. 6 consecutive same-direction yaw commands rotate through 90 degrees. 4 full 0.25 m translations accumulate 1 m of camera path length. Their net displacement is 1 m only when their movement directions agree. These are mechanical counts, not a guarantee of observation coverage. A cancelled, clamped or degenerate move is not a full translation.\par
\paragraphstart\textbf{Task-specific physical commands}\par
\par\smallskip\textit{[Insert the physical-action semantics for this question.]}\par\smallskip
\paragraphstart\textbf{CHOOSE OBSERVATIONS THAT CAN DISTINGUISH ANSWERS}\par
When more evidence is needed, consider a plausible way your current interpretation could be wrong. Prefer a feasible observation that distinguishes possibilities. If you have no best answer yet, do not invent a favorite. Be clear about which visible outcomes support the different possibilities. A useful test can confirm or overturn an interpretation. An unreached viewpoint, occlusion, or ambiguous result is inconclusive. Absence of contrary evidence matters only if the acquired observation could have revealed it. There is no compulsory additional viewpoint imposed by this tool contract.\par
\paragraphstart\textbf{WITHIN ONE CONTINUING DECISION}\par
1. Review the previous transition under the goal recorded for THAT action, before changing the goal. Compare its immutable pre-action prediction with the supplied before/after images. Pixel change alone is not goal progress. With no previous execution, \texttt{prediction\_check} is "\texttt{not\_applicable}". If the prediction or necessary images are missing, or the outcome is ambiguous, use "unclear". Never rewrite the old prediction.\par
2. Keep, replace, or clear ONE observation goal. Use the question and supplied images; no programmer supplies the first goal. The completion condition is an observable, answer-neutral condition, not obtaining a preferred answer. Keep retains the stored goal exactly; replace supplies a complete new goal; clear removes it. Explain the update. A goal can be null.\par
3. Select ONE permitted native action yourself and predict its visible result under the updated goal. No separate controller corrects or replaces it. Predictions are not evidence: the proposed action has not executed yet.\par
\paragraphstart\textbf{ACTIONS AND FINAL ANSWER SUBMISSION}\par
At each decision round, choose exactly ONE:\par
- Execute a permitted native camera or physical action to obtain more evidence.\par
- Submit your final answer using action="stop".\par
\looseness=-1 STOP submits the answer in the SAME response and ends the episode without any camera or physical action. An answer without action="stop" is not a submission. In rounds 1-29 use ONE FIXED response shape for both continued actions and stop: action, reasoning, \texttt{outcome\_review}, \texttt{goal\_update}, \texttt{expected\_visible\_change}, answer. For a continuing action, answer MUST be null: do not nominate a provisional answer. Do NOT include confidence or alternate answer fields such as \texttt{choice\_letter}/\texttt{choice\_text}. Track unresolved possibilities in the goal and reasoning; you need not nominate a provisional answer each round. For action="stop" before round 30, keep the SAME six fields: put your actual task-typed answer in answer, review the last transition, use \texttt{goal\_update} keep with \texttt{new\_goal}=null, and \texttt{expected\_visible\_change}="" (no new action will execute). Explain acquired evidence, not a predicted observation. Use the task's answer domain. For native letter/text choices, put the selected listed letter or text in answer. Do NOT include confidence or propose another action. There is no confidence threshold and no minimum number of rounds. Submit when the acquired evidence is sufficient, subject to the task's stated observation and physical-verification requirements. Rounds 1-29 allow an action or submission. Round 30 is final submission only, using the latest actual observation. No further environment action is available.\par
\paragraphstart\textbf{ORDINARY RESPONSE FIELDS (ROUNDS 1-29, INCLUDING EARLY STOP)}\par
- action: one permitted native action string (camera OR physical), or "stop".\par
- reasoning: a brief explanation based on acquired evidence.\par
- \texttt{outcome\_review}: an object with three string fields: \texttt{observed\_change}, \texttt{prediction\_check}, \texttt{consequence\_for\_next\_action}. \texttt{prediction\_check} is one of supported, contradicted, unclear, \texttt{not\_applicable}.\par
\looseness=-1 - \texttt{goal\_update}: an object with operation, reason, \texttt{new\_goal}. operation is keep, replace, or clear; reason is a short string. For keep/clear \texttt{new\_goal} is null. For replace it contains four strings: \mbox{uncertainty, \texttt{desired\_observation}, \texttt{target\_or\_region}, completion.}\par
- \texttt{expected\_visible\_change}: a specific prediction for an action; empty string for stop.\par
- answer: null for a continuing action; the actual task-typed answer only for stop.\par
Example of a NEW GOAL's shape (not a default operation or an action to copy):\par
\begin{Verbatim}[fontsize=\small,breaklines=true,breakanywhere=true,breaksymbolleft={},breaksymbolright={}]
{"uncertainty":"<unresolved fact or alternatives>",
 "desired_observation":"<view or physical outcome distinguishing them>",
 "target_or_region":"<publicly grounded target/region>",
 "completion":"<observable, answer-neutral completion condition>"}
\end{Verbatim}
Use the applicable complete field structures above, not literal placeholders. Do not copy a default action from an example.\par
\paragraphstart\textbf{ROUND 30 ONLY: FINAL SUBMISSION SHAPE (NO AUXILIARY FIELDS)}\par
\begin{Verbatim}[fontsize=\small,breaklines=true,breakanywhere=true,breaksymbolleft={},breaksymbolright={}]
{"action":"stop","answer":"<answer in this task's required format>",
 "reasoning":"<evidence already observed supporting the answer>"}
\end{Verbatim}
Preserve the task's answer type; the answer placeholder does not impose a string if the task specifies another JSON type. Return one JSON object, no surrounding text.\par
\paragraphstart\textbf{Image input window}\par
\looseness=-1 IMAGE INPUT WINDOW (ordinary decision calls) The current view and available observations from the previous five rounds are eligible for image input. Views from earlier rounds are not resent as images; their existing action/reasoning text records remain in the history. Task-provided reference images are separate from this rolling window. An ordinary call has a 28-image limit, including references, current view, and physical-action extra views. References and current view take priority; oldest eligible history images are removed first when this limit is exceeded. Only images actually attached to this call are available for visual comparison. Earlier visual details are available only insofar as your previous text recorded them; a text record is not a replay of the earlier image. A task-owned post-action temporal review can supply its own ordered frame panel instead of the ordinary rolling window; its attached frames are the input.\par
\paragraphstart\textbf{Task-specific answer domain}\par
\par\smallskip\textit{[Insert the permitted final-answer values for this question.]}\par\smallskip
\paragraphstart\textbf{OBSERVATION\_LOOP\_STATE}\par
\begin{Verbatim}[fontsize=\small,breaklines=true,breakanywhere=true,breaksymbolleft={},breaksymbolright={}]
{"decision_round": 1, "max_decision_rounds": 30,
 "active_goal": null, "goal_version": 0,
 "previous_transition": null, "previous_contract_errors": []}
\end{Verbatim}
\end{tcolorbox}

\subsection{Task instructions and mirror adjustments}
\label{app:task-prompts}

Both configurations insert ESI-Bench's task-specific instructions for each question~\cite{hong2026esibench}.
These instructions define each task's answer criteria and often include viewing hints, e.g., Geometric Configuration defines the triangle types and notes that a top-down view is most reliable, and Rigid Containment defines when an object counts as inside a container.
Active uses them unchanged, and Goals/review rewrites only their output-format, confidence, and stopping clauses to match explicit submission.

The three mirror tasks, Spatial Relations, Correspondence, and Reflection Authoring, are the only exception.
Their answers depend on whether part of a view is a reflection or a real scene, yet a mirror seen head-on is indistinguishable from an opening into another room, with the floor contact, shadows, and parallax of a real scene.
A single view of a reflection therefore looks complete even when it cannot settle the question.
The original instructions state the reasoning goal and ask for new viewing angles, but unlike the answer criteria of other tasks, they do not define what evidence distinguishes a reflection from a real scene.
Under Goals/review, we add this definition to the three tasks.
It states how a planar mirror forms an image and which observations are decisive, e.g., that apparent size in a mirror does not indicate real distance, and that a reflection is identified by a panel boundary visible from an oblique view.
For Reflection Authoring, it also prescribes a fixed sequence of moves that yields oblique views of the mirror panel.
The added text is identical across questions and specifies neither answers nor object locations.

The main findings do not depend on this adjustment.
Excluding the three mirror tasks, Goals/review raises Qwen's macro accuracy from 71.0\% to 75.9\%, the same as with GT views (75.9\%) on these tasks (Table~\ref{tab:esi-bench-results}).
In the strategy comparison, the benchmark-setup VLM, which receives the original instructions, already outperforms every baseline (Table~\ref{tab:strategy-summary}).

\section{Implementation Details}
\label{app:execution}

The implementation exposes action meanings and the model's own observation record without selecting observations on its behalf.
These details define the conditions under which we test the pretrained capability and reproduce the controlled comparisons.

\subsection{Action interface and observation history}
\label{app:interface}

The simulation action space contains six camera translations, four rotations, and task-specific physical commands.
Appendix~\ref{app:real-world} specifies the physical-robot controls.
Camera translations change position, while rotations change viewing direction.
There is no automatic target tracking or collision checking, so the model must choose subsequent actions from the resulting observations.
Physical commands invoke benchmark routines and return observations of their outcomes.

Ordinary decisions receive the current RGB view, images from the preceding five rounds, and text history, subject to a 28-image cap including task references and physical-action views.
Earlier action and reasoning records remain as text after their images leave the window.
Both active implementations use this observation window, giving them access to recent visual changes and the history of their own decisions.

\subsection{Observation record and answer submission}
\label{app:observation-record}

Active retains the authors' interaction history and termination rules.
Our configuration adds action descriptions and an explicit record of the model's observation goal, predicted action outcome, and notes.
The model generates the goal from the question and available evidence, then chooses an action intended to advance it.
The goal states what remains unknown and the prediction states what the action is expected to reveal, so the next review can compare the observed outcome with the intended evidence.

At the next decision, the model compares the observed result with its prediction and decides whether to continue or revise the goal.
Notes carry forward observations relevant to answering, while outcome feedback connects successive decisions.
The model submits its final answer with \texttt{stop}, ending the episode.
This comparison jointly changes action descriptions, the retained observation record, and answer submission, and Appendix~\ref{app:record-control} isolates the record by comparing it with ReAct-style free-form reasoning under otherwise identical conditions.
Appendix~\ref{app:prompts} gives both simulation prompts.

\subsection{Strategy comparison split and common inputs}
\label{app:strategy-split}

Table~\ref{tab:strategy-summary} evaluates observation strategies on 758 questions from 14 held-out scenes in the Pomaria, office\_cubicles, Wainscott, and school scene families.
The other 37 scenes supply VG-AVS training data and validation questions for selecting the planner's cost weight.
All strategies use the same Qwen starting checkpoint, frozen xhigh final reader, native action menu, 28-image window, and 30-round budget.
The direct VLM rows are evaluated on these same 758 questions.

The naive, VG-AVS, and Explore-EQA baselines replace action selection within the benchmark implementation and retain its confidence-based stopping.
The Atanasov-style planner selects termination using one-step Bayes risk, while Goals/review submits an answer explicitly.
The direct VLM row using the benchmark setup provides a reference under the baselines' confidence-based stopping.
In Table~\ref{tab:strategy-summary}, candidate previews are used only by the planner and never enter the final reader's observation record.
Explore-EQA additionally receives depth and poses for mapping.

\subsection{Atanasov-style planning comparison}
\label{app:atanasov}

Atanasov et al.~\cite{atanasov2014nonmyopic} use a belief over object class and pose to plan observations and termination jointly.
Their objective combines movement and measurement costs with expected decision loss.
An observation model predicts possible measurements, allowing the policy to account for the value of subsequent observations.

Our adaptation uses the question's answer options as hypotheses and a frozen reasoning-off Qwen reader's option-token probabilities as its belief.
At each round, it renders a simulator preview for every candidate action and recomputes this distribution with the preview appended.
It executes the action minimizing unit action cost plus $\lambda$ times posterior entropy.
Only executed observations enter the persistent record and the frozen xhigh reader's final answer.

The planner stops when answering under 0--1 loss has no higher one-step Bayes risk than continuing, or at round 30.
We select $\lambda=100$ from $\{10,30,100\}$ using validation questions from the training scenes.
This implementation is a myopic one-step approximation of the original nonmyopic planner.
It scores rendered outcomes directly rather than fitting an observation model or solving the full point-based POMDP.

\subsection{VG-AVS-style selector}
\label{app:vgavs}

We train the selector on the 37 training scenes, holding out 85 of their 1,662 questions for validation, and never use the test scenes for training or checkpoint selection.
Training states are the steps of stored direct-VLM episodes in these scenes.
At each state, the label is the camera command that most reduces the distance to the nearest GT viewpoint, measured as position distance plus 0.25 times the absolute yaw and pitch differences, and physical tasks use the physical command executed in a correctly answered episode.
Starting from the same Qwen3.8-27B checkpoint, we attach LoRA adapters (rank 32, alpha 64) to the language model, keep the vision encoder frozen, and disable reasoning.
Supervised fine-tuning runs for two epochs at a learning rate of $2\times10^{-5}$.
We then apply offline one-step GRPO, rendering the outcome of each camera command at each state and rewarding 0.3 for a valid format plus 1.0 when the frozen Qwen reader answers correctly from that view ($G=16$, KL coefficient 0.04, learning rate $10^{-6}$, one epoch).
We select the SFT epoch by validation action accuracy and the GRPO checkpoint by validation mean reward.

Compared with the original recipe~\cite{koo2025ambulatory}, we start from Qwen3.8-27B instead of Qwen2.5-VL-7B, use the benchmark's discrete commands instead of continuous actions, and shorten training from seven SFT and five GRPO epochs to two and one with LoRA because of the larger model.
The learning rates, reward weights, group size, KL coefficient, and frozen vision encoder follow the original settings.

\subsection{Explore-EQA comparison}
\label{app:explore-eqa}

Explore-EQA~\cite{ren2024explore} combines VLM semantic judgments with map-based exploration.
RGB-D observations and camera poses update the map, while visual prompts ask which directions may reveal evidence for the question.
The resulting semantic values guide selection among frontiers at the boundary of explored space.

Our adaptation retains this mapping and frontier-selection mechanism and uses frozen Qwen for semantic judgments.
Navigation targets are translated into native camera commands, counting every executed command against the interaction budget.
The benchmark implementation supplies confidence-based stopping and the frozen xhigh reader supplies the final answer.
The strategy uses depth and poses for mapping but does not preview candidate-action outcomes.

We reimplement the method from the paper's equations and keep its semantic value $\exp(\tau\,\mathrm{LSV}+\tau\,\mathrm{GSV})$, frontier weighting, and visual-prompt region.
We set $\tau=3$, the middle value of the original sweep, without tuning on ESI-Bench.
To fit the benchmark, we limit the map to a height band of $\pm0.2$\,m around the floating camera, mark 0.4\,m around visited positions as free space to cover the blind area in front of the camera, and execute one native camera command per round instead of moves of up to 3\,m.
The calibrated stopping of the original method is replaced by the benchmark's stopping, as in the other baselines.
Unit tests on synthetic scenes and a smoke run with one question per task verified the implementation before evaluation.

\subsection{Inference settings}
\label{app:gt}
\label{app:reasoning}

The direct VLM selectors and final readers retain frozen pretrained weights. The separately adapted VG-AVS-style selector is defined in Section~\ref{sec:setup-baselines} and Appendix~\ref{app:vgavs}.
Qwen uses \texttt{off} and \texttt{xhigh} for reasoning-disabled and maximum-reasoning inference.
Muse Glimmer uses \texttt{low} and \texttt{xhigh}, both with reasoning enabled.
Low uses \texttt{low} throughout, Answer-only applies \texttt{xhigh} to a stored Low trajectory, and Full-thinking uses \texttt{xhigh} throughout a new exploration run.
These settings vary inference-time reasoning without additional policy training.

Answer-only isolates reasoning over acquired evidence, while Full-thinking also lets reasoning affect which observations are collected.
GT varies answer reasoning on the supplied oracle views.

\subsection{Interaction budget and recorded cost}
\label{app:budgets}
\label{app:completion-curves}

Simulation episodes allow 30 decision rounds (Section~\ref{sec:simulation-setup}), and Appendix~\ref{app:real-world} sets the robot budgets.
Our configuration reserves round 30 for final submission, allowing at most 29 action commands.
Completion curves show the fraction of questions answered correctly by each round.

\begin{figure}[ht]
\centering
\includegraphics[width=\linewidth]{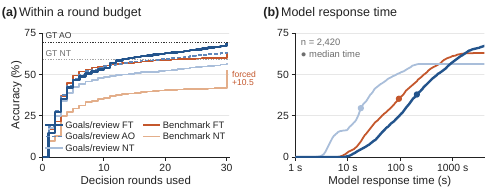}
\caption{\textbf{Submission timing and inference cost.} (a) Correct submissions by round under the 30-round protocol ($n=2{,}420$). (b) Model response time, with medians marked.}
\label{fig:layout-efficiency}
\end{figure}

We record environment actions separately from model calls and inference cost.
Model response time sums all model-call durations in an episode, including retries and excluding initialization, rendering, and environment execution.
Table~\ref{tab:strategy-summary} reports means per question, while Figures~\ref{fig:layout-efficiency} and~\ref{fig:layout-S2} report medians.
Executed-action counts exclude stopping and answer-submission rounds and count camera and physical commands equally.

\section{Benchmark and Evaluation Set}
\label{app:benchmark}

\subsection{Environment, questions, and oracle observations}

ESI-Bench~\cite{hong2026esibench} evaluates embodied spatial intelligence through interactive question answering in OmniGibson scenes drawn from BEHAVIOR-1K.
An agent answers spatial and physical questions by moving a camera or interacting with objects.
The question determines what must be observed: a spatial relation may require a different viewpoint, whereas a physical property may require an interaction and inspection of its outcome.
Some tasks also provide earlier observations, room references, or ordered frame sequences.

GT supplies oracle views rendered from the benchmark's reference trajectories, including informative viewpoints and physical-interaction outcomes.
The same model answers from these views directly.
Comparing explicit goals and outcome review with GT asks how closely the same frozen model approaches its oracle-view performance when it must obtain observations through its own decisions. Active denotes the original benchmark implementation used as a separate reference.

\begin{figure}[!htbp]
  \centering
  \includegraphics[width=\linewidth]{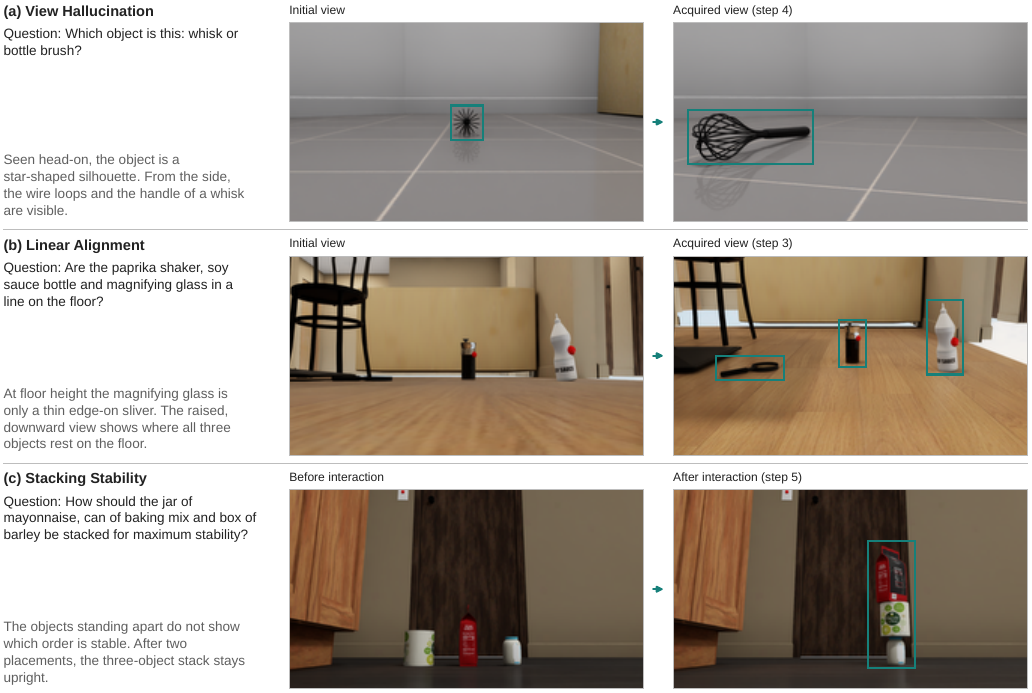}
  \caption{\textbf{Representative observation problems in ESI-Bench.} Each row pairs an initial observation with a later view from the same model-controlled episode. Viewpoint changes reveal identifying features and spatial relationships in (a, b), while object interactions expose a stacking outcome in (c). Boxes mark relevant objects.}
  \label{fig:benchmark-observation-examples}
\end{figure}

Figure~\ref{fig:benchmark-observation-examples} illustrates three of these observation problems using frames acquired by the model.
A side view reveals object features, an elevated view exposes floor positions, and an interaction reveals the outcome of a stacking order.

\subsection{Task coverage}
\label{app:coverage}

Our evaluation retains 17 task types and 2,420 questions across eight benchmark categories.
Table~\ref{tab:benchmark-tasks} describes the question asked in each task.
These tasks cover object properties, physical relationships, reflections, spatial geometry, navigation, and changes over time.

This variety requires different forms of evidence acquisition.
Moving to another viewpoint can expose a hidden surface or resolve apparent alignment, while physical interactions reveal outcomes that a static view cannot supply.
Navigation and temporal questions additionally require relating observations across locations or times.

\begin{table}[!htbp]
  \centering
  \caption{Questions evaluated in the 17 retained ESI-Bench task types. Task definitions follow ESI-Bench~\cite{hong2026esibench}. Counts refer to our matched evaluation subset. Names follow Table~\ref{tab:esi-bench-results}.}
  \label{tab:benchmark-tasks}
  \begingroup
  \small
  \setlength{\tabcolsep}{5pt}
  \renewcommand{\arraystretch}{1.05}
  \begin{tabularx}{\textwidth}{@{}p{0.255\textwidth}rX@{}}
    \toprule
    Task & $n$ & Question to answer \\
    \midrule
    \multicolumn{3}{@{}l}{\textit{Perceptual Grounding}} \\
    View Hallucination & 437 & Identify an object's category when its initial appearance is ambiguous. \\
    Material Transparency & 146 & Determine whether an object is inside a transparent container. \\
    \midrule
    \multicolumn{3}{@{}l}{\textit{Physical Structure}} \\
    Rigid Containment & 79 & Determine which objects fit inside which containers. \\
    \midrule
    \multicolumn{3}{@{}l}{\textit{Physical Dynamics}} \\
    Inclined Plane & 47 & Determine whether an object remains stable on an inclined surface. \\
    Stacking \& Stability & 75 & Identify a stacking order that remains stable after placement. \\
    \midrule
    \multicolumn{3}{@{}l}{\textit{Specular Reflection}} \\
    Reflection Authoring & 98 & Determine whether the queried object is seen through a mirror. \\
    Spatial Relations & 112 & Identify the closer real object from a scene containing its reflection. \\
    Correspondence & 88 & Match a reflected object to one of the real candidate objects. \\
    \midrule
    \multicolumn{3}{@{}l}{\textit{Spatial Relations}} \\
    Linear Alignment & 94 & Determine whether three object centers lie on a straight line. \\
    Geometric Configuration & 568 & Classify the triangle formed by three object centers. \\
    Physical Contact & 119 & Determine whether two objects physically touch. \\
    \midrule
    \multicolumn{3}{@{}l}{\textit{Metric Comparison}} \\
    Spatial Distance & 152 & Compare target objects' distances to a reference object. \\
    \midrule
    \multicolumn{3}{@{}l}{\textit{Cognitive Mapping}} \\
    Connectivity & 60 & Determine whether a traversable path connects two rooms. \\
    Traversable Passage & 60 & Determine whether a shortest path between two rooms passes through a specified third room. \\
    Regional Boundary & 80 & Identify an object's region, whether objects share a region, or the nearer region. \\
    Long-Term Navigation & 60 & Identify or complete actions and room sequences along a route. \\
    \midrule
    \multicolumn{3}{@{}l}{\textit{Temporal Understanding}} \\
    Unobserved Change & 145 & Infer changes in object contents or state relative to an earlier observation. \\
    \midrule
    Total & 2,420 & 17 task types across eight categories. \\
    \bottomrule
  \end{tabularx}
  \endgroup
\end{table}

\subsection{Validity checks and exclusions}
\label{app:audit}
\label{app:selection}

We check answer construction, consistency of the evaluated scene, and whether the required observations can be produced.
Table~\ref{tab:excluded-tasks} summarizes the resulting 12 excluded task types.
The issues include fixed answer positions, differences between the scenes presented to Active and GT, and missing or unstable executions.

Within Material Transparency, manual inspection identifies 72 questions with invalid initial scenes.
We exclude these questions from every condition for both models, leaving 146 for this task.

\begin{table}[!htbp]
  \centering
  \caption{Excluded ESI-Bench task types. Counts and implementation findings refer to the audited evaluation data.}
  \label{tab:excluded-tasks}
  \begingroup
  \small
  \setlength{\tabcolsep}{5pt}
  \renewcommand{\arraystretch}{1.12}
  \begin{tabularx}{\textwidth}{@{}p{0.24\textwidth}X@{}}
    \toprule
    Task & Audit finding \\
    \midrule
    \multicolumn{2}{@{}l}{\textit{Fixed answer positions}} \\
    Dimensional Size & All 167 answers occupy option 2. The second object is always generated as larger. \\
    Partial Occlusion & All 95 answers occupy option 1. Missing correct choices are inserted at the first position. \\
    \midrule
    \multicolumn{2}{@{}l}{\textit{Enumerative Perception: answer bias and input or scene mismatch}} \\
    Category Ambiguity & Options 3/4 contain 35/25 answers. GT supplies close-ups, while Active omits clutter. \\
    Counting w/ Occlusion & Options 3/4 contain 20/10 answers. GT supplies target close-ups in all instances. \\
    Illumination Variability & Options 3/4 contain 32/18 answers. GT supplies target close-ups in all instances. \\
    Merged Observation & Options 3/4 contain 29/31 answers. Active execution rearranges overlapping objects. \\
    Spatial Segmentation & Options 3/4 contain 19/11 answers. GT supplies target close-ups in all instances. \\
    Structural Enclosure & 39 of 40 answers occupy options 3/4. GT supplies target close-ups in 39 instances. \\
    \midrule
    \multicolumn{2}{@{}l}{\textit{State mismatch, unstable simulation, or unavailable GT}} \\
    Deformable & GT depicts the scene after cloth removal, while active execution uses a rigid towel substitute. \\
    Liquid Volume & Unstable pouring simulation produces invalid physical states or unusable renders. \\
    Agent Observation & The evaluated renderer does not produce completed GT images. \\
    Action Order Inference & The evaluated renderer does not produce completed GT images. \\
    \bottomrule
  \end{tabularx}
  \endgroup
\end{table}

\subsection{Scoring and published comparisons}
\label{app:scoring}

All model conditions use the same normalization of answer wording and spelling, with path-completion questions scored at the missing position.
Abstentions and parsing failures count as incorrect.
Macro accuracy gives each task equal weight, while micro accuracy pools all questions.
We report both because task sizes differ substantially: macro summarizes performance across task types, and micro summarizes performance across evaluated instances.

Published GPT-5, Gemini 3.1, and human scores from ESI-Bench~\cite{hong2026esibench} use the same evaluation data as Tables~\ref{tab:esi-bench-qwen-full} and~\ref{tab:esi-bench-muse-full}.
The Gemini conditions also differ in their input representation: RGB uses images, VGGT uses reconstructed scene graphs, and GT 3D uses simulator-derived scene graphs.

\section{Analysis Protocols}
\label{app:analysis}

These protocols identify the conditions and limits of pretrained active perception by separating the evidence obtained from the answer produced.
Reasoning comparisons vary exploration and final answering, fixed-record comparisons test interpretation, and independent sufficiency judgments determine which stage is unresolved.

\subsection{Evaluation samples}
\label{app:figure-cohorts}

The evidence audits and intervention analyses use Qwen's 2,420-question evaluation.
Taskwise accuracy and reasoning-condition comparisons cover both Qwen and Muse Glimmer on these same questions.
All re-answering comparisons cover these 2,420 questions and report instance accuracy.

Error distributions use either pooled errors or an unweighted average of within-task error shares, as labeled.
The former describes the composition of all observed failures, while the latter describes the typical task's failure profile.
This distinction matters when a large task contributes many more errors than a small one.

\subsection{Re-answering acquired records}
\label{app:reader-diagnostic}

To separate reasoning during exploration from reasoning during interpretation, we vary exploration and answer reasoning within each configuration.
The answering model and question set are held fixed within each implementation comparison (Figure~\ref{fig:layout-S7}a).
Each condition uses the configuration's original final input, including retained images, text, and feedback.
Changing exploration reasoning changes the acquired record, while changing answer reasoning tests interpretation on a fixed record.

The initial-versus-acquired comparison contrasts answers from initial inputs, acquired records, and GT views under maximum answer reasoning.
Initial input includes any task-provided history or reference images.
Each active configuration retains its original final-input construction (Figure~\ref{fig:reasoning-support}a).

The component comparison holds the acquired record fixed and supplies images alone, images with notes, images with feedback, or images with both.
The reference is the original submitted answer for each question (Figure~\ref{fig:reasoning-support}b).
This comparison asks which parts of the collected record help the model produce an answer once exploration has ended.

\subsection{Comparison with ReAct-style reasoning}
\label{app:record-control}

To isolate the explicit observation record, we compare the Goals/review Full-thinking configuration of Table~\ref{tab:esi-bench-results} with a ReAct-style condition~\cite{yao2023react}.
At each decision round, the ReAct-style agent writes free-form reasoning and one action, and its reasoning, actions, and observed outcomes accumulate in the history.
It differs from Goals/review only in that the response format and the history omit the model-generated goal, predicted visible outcome, and outcome review.
Both conditions share the frozen checkpoint, Full-thinking setting, task instructions and remaining prompt text, action descriptions, image window, factual action history, explicit submission rule, and interaction budget of 30 decision rounds.
Questions left without an answer count as wrong.
The fixed reader of Figure~\ref{fig:layout-S11}b answers from each episode's acquired images.

The record outperforms ReAct-style reasoning.
End-to-end accuracy is 68.4\% with Goals/review and 65.0\% with ReAct-style reasoning (paired McNemar $p < 0.001$, scene-cluster 95\% interval $+1.6$ to $+5.3$ points), and the macro average is 72.8\% versus 67.9\%.
The initial view is equally often sufficient (42.1\% vs.\ 42.4\%).
With Goals/review, the final images are sufficient more often (56.7\% vs.\ 54.7\%, $p = 0.010$), and evidence becomes sufficient through interaction in 356 episodes rather than 322 ($p = 0.023$).
These episodes are also more often answered correctly (88\% vs.\ 82\%).
The Goals/review agent takes slightly more actions (6.2 vs.\ 5.5 per episode).

The fixed reader gains less (66.9\% vs.\ 65.6\%, macro 69.1\% vs.\ 66.9\%), so part of the benefit lies in how the record supports the final decision, not only in which views are collected.
The largest gains occur on Stacking \& Stability, Connectivity, Rigid Containment, Inclined Plane, and Long-Term Navigation, where the agent must test an outcome or follow a route.

\subsection{Evidence sufficiency and error assignment}
\label{app:evidence-audit}

Human annotation assesses whether the question can be resolved from the initial observation, the complete acquired visual record, the final retained images, and the final context including text and feedback.
Each input is labeled sufficient, insufficient, or indeterminate.
Annotators also identify the first sufficient observation when its timing can be established.
A sufficient input contains the information needed to distinguish the correct answer, rather than merely showing the objects mentioned in the question.
Answer correctness is scored separately against the benchmark label, allowing a wrong answer to be distinguished from missing evidence.

For wrong answers, sufficient final context defines a sufficient-input error, and indeterminate context defines unresolved evidence.
If the complete record is sufficient but the final context is insufficient, the error is assigned to retention.
Otherwise, insufficient evidence is classified by whether the model chose to stop or exhausted its budget.
Each error receives one primary category, while secondary tags may overlap (Figure~\ref{fig:layout-S10}).
Correct answers are grouped by final evidence sufficiency.

Visual-record judgments use the images alone, while final-context judgments also consider task text and physical-action feedback.
Comparing these stages locates where information becomes available and whether it remains accessible at submission.
An informative intermediate view can establish acquisition even if it later leaves the image window.

\subsection{Evidence progression and stopping}
\label{app:stopping-analysis}

Evidence progression aligns each episode's first sufficient observation with its termination.
Post-evidence actions are executed commands between these events.
Episodes with indeterminate timing are shown separately.
The interval between acquisition and termination measures how much interaction continues after an answer becomes visually resolvable.
Such actions can include verification or redundant exploration, which the qualitative examples help distinguish.

Stopping frequency is the fraction of eligible decisions that voluntarily submit an answer, measured before and after the first sufficient observation.
Forced final submissions and decisions with indeterminate evidence timing are excluded.
This decision-level comparison asks whether the model becomes more likely to finish once sufficient evidence is available.
Outcome-check labels instead describe the model's own assessment of its preceding action, and confidence is Active's final reported value.
Together, these records relate evidence availability to the model's stated assessment and subsequent behavior.

\subsection{Answer interventions}
\label{app:interventions}

Interventions re-answer the original final request, repackage its images and text, or replace the acquired record with GT views, without further environment actions.
Re-answering an unchanged request tests whether another answer pass resolves the error.
Repackaging tests the use of information already acquired, while GT substitution supplies oracle observations.

Recovery is the fraction of original errors corrected by an intervention, and regression is the fraction of original correct answers made incorrect.
We report both to examine when revisiting an answer helps and when it overturns a correct decision.
Each intervention is scored using its first submitted answer.
A missing answer counts as unsuccessful.
Every condition uses the same original error groups and the same 1,655 originally correct answers (Figures~\ref{fig:failure-tags} and~\ref{fig:layout-S11}).

\subsection{Full taskwise results}
Tables~\ref{tab:esi-bench-qwen-full} and~\ref{tab:esi-bench-muse-full} give the complete evaluation conditions for Qwen and Muse Glimmer on the same 2,420 questions.
Table~\ref{tab:esi-bench-published} separately reports the published model and human results from ESI-Bench.
Figure~\ref{fig:intro-active-gt}b also reports the benchmark setup under Answer-only, which reaches 64.3\% macro and 62.5\% micro accuracy (Figure~\ref{fig:layout-S7}a).
\begin{table*}[!tp]
\centering
\caption{\textbf{Full taskwise results for Qwen3.8-27B.}
Accuracy (\%) across all conditions on 17 tasks and 2,420 questions.}
\label{tab:esi-bench-qwen-full}
\label{tab:esi-bench-full-results}
\begingroup
\footnotesize
\setlength{\tabcolsep}{3pt}
\renewcommand{\arraystretch}{1.08}
\setlength{\aboverulesep}{1.2pt}
\setlength{\belowrulesep}{1.8pt}
\definecolor{esiobject}{RGB}{255,245,226}
\definecolor{esigeometry}{RGB}{245,237,249}
\definecolor{esitemporal}{RGB}{231,246,241}
\definecolor{esiseparator}{RGB}{184,188,193}
\begin{tabular}{llc !{\hspace{2pt}{\color{esiseparator}\vrule width 0.3pt}\hspace{2pt}} cc !{{\color{esiseparator}\vrule width 0.3pt}} ccc !{{\color{esiseparator}\vrule width 0.3pt}} ccc}
\toprule
\multicolumn{3}{c}{} & \multicolumn{2}{c}{\textbf{Benchmark setup}}
 & \multicolumn{3}{c}{\textbf{Goals/review}} & \multicolumn{2}{c}{\textbf{GT}} & \\
\cmidrule(lr){4-5}\cmidrule(lr){6-8}\cmidrule(lr){9-10}
\textbf{Category} & \textbf{Task} & $n$
 & \shortstack{Non-\\thinking} & \shortstack{Full-\\thinking}
 & \shortstack{Non-\\thinking} & \shortstack{Answer-\\only} & \shortstack{\textbf{Full-}\\\textbf{thinking}}
 & \shortstack{Non-\\thinking} & \shortstack{Answer-\\only} & \shortstack{$\Delta_{\rm GT}$\\(pp)} \\
\midrule
\rowcolor{esiobject}
 & View Hallucination & 437 & 65.2 & 69.8 & 68.0 & 69.6 & \textbf{71.9} & 71.2 & 78.7 & $-6.8$ \\
\rowcolor{esiobject}
\multirow{-2}{*}{\textbf{Perceptual Grounding}} & Material Transparency & 146 & 80.8 & 85.6 & 78.8 & 78.8 & \textbf{85.6} & 84.2 & 84.9 & $+0.7$ \\
\midrule
\rowcolor{esiobject}
\textbf{Physical Structure} & Rigid Containment & 79 & 64.6 & 77.2 & 82.3 & 79.7 & \textbf{82.3} & 77.2 & 82.3 & $0.0$ \\
\midrule
\rowcolor{esiobject}
 & Inclined Plane & 47 & 76.6 & 80.9 & 83.0 & 89.4 & \textbf{91.5} & 89.4 & 97.9 & $-6.4$ \\
\rowcolor{esiobject}
\multirow{-2}{*}{\textbf{Physical Dynamics}} & Stacking \& Stability & 75 & 68.0 & 74.7 & 66.7 & 69.3 & \textbf{88.0} & 86.7 & 90.7 & $-2.7$ \\
\midrule
\rowcolor{esiobject}
 & Reflection Authoring & 98 & 52.0 & 51.0 & 54.1 & 45.9 & \textbf{67.3} & 61.2 & 73.5 & $-6.2$ \\
\rowcolor{esiobject}
 & Spatial Relations & 112 & 49.1 & 39.3 & 34.8 & 29.5 & \textbf{51.8} & 50.0 & 55.4 & $-3.6$ \\
\rowcolor{esiobject}
\multirow{-3}{*}{\textbf{Specular Reflection}} & Correspondence & 88 & 38.6 & 53.4 & 42.0 & 44.3 & \textbf{56.8} & 46.6 & 58.0 & $-1.2$ \\
\midrule
\rowcolor{esigeometry}
 & Linear Alignment & 94 & 45.7 & 79.8 & 42.6 & 76.6 & \textbf{84.0} & 59.6 & 74.5 & $+9.5$ \\
\rowcolor{esigeometry}
 & Geometric Configuration & 568 & 15.3 & 41.9 & 32.2 & 50.2 & \textbf{50.9} & 25.0 & 49.1 & $+1.8$ \\
\rowcolor{esigeometry}
\multirow{-3}{*}{\textbf{Spatial Relations}} & Physical Contact & 119 & 69.7 & 73.9 & 72.3 & 78.2 & \textbf{73.9} & 81.5 & 79.8 & $-5.9$ \\
\midrule
\rowcolor{esigeometry}
\textbf{Metric Comparison} & Spatial Distance & 152 & 54.6 & 63.8 & 56.6 & 57.9 & \textbf{65.1} & 56.6 & 67.8 & $-2.7$ \\
\midrule
\rowcolor{esigeometry}
 & Connectivity & 60 & 70.0 & 66.7 & 58.3 & 66.7 & \textbf{78.3} & 68.3 & 80.0 & $-1.7$ \\
\rowcolor{esigeometry}
 & Traversable Passage & 60 & 68.3 & 68.3 & 63.3 & 75.0 & \textbf{71.7} & 71.7 & 78.3 & $-6.6$ \\
\rowcolor{esigeometry}
 & Regional Boundary & 80 & 63.8 & 61.2 & 57.5 & 60.0 & \textbf{60.0} & 61.2 & 60.0 & $0.0$ \\
\rowcolor{esigeometry}
\multirow{-4}{*}{\textbf{Cognitive Mapping}} & Long-Term Navigation & 60 & 40.0 & 53.3 & 38.3 & 53.3 & \textbf{65.0} & 45.0 & 46.7 & $+18.3$ \\
\midrule
\rowcolor{esitemporal}
\textbf{Temporal Understanding} & Unobserved Change & 145 & 91.0 & 96.6 & 91.0 & 93.8 & \textbf{93.8} & 89.0 & 91.7 & $+2.1$ \\
\midrule
\multicolumn{2}{l}{\textbf{Micro average}} & 2,420 & 52.4 & 63.1 & 56.4 & 63.3 & \textbf{68.4} & 59.0 & 69.5 & $-1.1$ \\
\multicolumn{2}{l}{\textbf{Macro average}} & -- & 59.6 & 66.9 & 60.1 & 65.8 & \textbf{72.8} & 66.1 & 73.5 & $-0.7$ \\
\bottomrule
\end{tabular}
\endgroup
\par\vspace{4pt}
\begin{minipage}{\textwidth}\footnotesize
Non-thinking, Answer-only, and Full-thinking are defined in Section~\ref{sec:setup-conditions}.
$\Delta_{\rm GT}$ is Goals/review Full-thinking minus GT Answer-only (percentage points).
\end{minipage}
\end{table*}

\begin{table*}[!tp]
\centering
\caption{\textbf{Full taskwise results for Muse Glimmer-30B.}
Accuracy (\%) across all conditions on the same 2,420 questions as Qwen.}
\label{tab:esi-bench-muse-full}
\begingroup
\footnotesize
\setlength{\tabcolsep}{3pt}
\renewcommand{\arraystretch}{1.08}
\setlength{\aboverulesep}{1.2pt}
\setlength{\belowrulesep}{1.8pt}
\definecolor{esiobject}{RGB}{255,245,226}
\definecolor{esigeometry}{RGB}{245,237,249}
\definecolor{esitemporal}{RGB}{231,246,241}
\definecolor{esiseparator}{RGB}{184,188,193}
\begin{tabular}{llc !{\hspace{2pt}{\color{esiseparator}\vrule width 0.3pt}\hspace{2pt}} cc !{{\color{esiseparator}\vrule width 0.3pt}} ccc !{{\color{esiseparator}\vrule width 0.3pt}} ccc}
\toprule
\multicolumn{3}{c}{} & \multicolumn{2}{c}{\textbf{Benchmark setup}}
 & \multicolumn{3}{c}{\textbf{Goals/review}} & \multicolumn{2}{c}{\textbf{GT}} & \\
\cmidrule(lr){4-5}\cmidrule(lr){6-8}\cmidrule(lr){9-10}
\textbf{Category} & \textbf{Task} & $n$
 & Low & \shortstack{Full-\\thinking}
 & Low & \shortstack{Answer-\\only} & \shortstack{\textbf{Full-}\\\textbf{thinking}}
 & Low & \shortstack{Answer-\\only} & \shortstack{$\Delta_{\rm GT}$\\(pp)} \\
\midrule
\rowcolor{esiobject}
 & View Hallucination & 437 & 77.1 & 76.7 & 71.9 & 72.8 & \textbf{74.4} & 80.1 & 78.5 & $-4.1$ \\
\rowcolor{esiobject}
\multirow{-2}{*}{\textbf{Perceptual Grounding}} & Material Transparency & 146 & 80.1 & 80.8 & 83.6 & 83.6 & \textbf{84.2} & 78.8 & 74.7 & $+9.5$ \\
\midrule
\rowcolor{esiobject}
\textbf{Physical Structure} & Rigid Containment & 79 & 75.9 & 62.0 & 60.8 & 64.6 & \textbf{69.6} & 77.2 & 81.0 & $-11.4$ \\
\midrule
\rowcolor{esiobject}
 & Inclined Plane & 47 & 89.4 & 89.4 & 78.7 & 78.7 & \textbf{87.2} & 97.9 & 95.7 & $-8.5$ \\
\rowcolor{esiobject}
\multirow{-2}{*}{\textbf{Physical Dynamics}} & Stacking \& Stability & 75 & 81.3 & 81.3 & 76.0 & 65.3 & \textbf{84.0} & 88.0 & 82.7 & $+1.3$ \\
\midrule
\rowcolor{esiobject}
 & Reflection Authoring & 98 & 51.0 & 61.2 & 74.5 & 72.4 & \textbf{69.4} & 66.3 & 74.5 & $-5.1$ \\
\rowcolor{esiobject}
 & Spatial Relations & 112 & 45.5 & 41.1 & 46.4 & 46.4 & \textbf{48.2} & 47.3 & 54.5 & $-6.3$ \\
\rowcolor{esiobject}
\multirow{-3}{*}{\textbf{Specular Reflection}} & Correspondence & 88 & 39.8 & 40.9 & 36.4 & 36.4 & \textbf{42.0} & 40.9 & 45.5 & $-3.5$ \\
\midrule
\rowcolor{esigeometry}
 & Linear Alignment & 94 & 60.6 & 63.8 & 59.6 & 69.1 & \textbf{70.2} & 71.3 & 73.4 & $-3.2$ \\
\rowcolor{esigeometry}
 & Geometric Configuration & 568 & 21.7 & 27.6 & 25.0 & 30.6 & \textbf{27.8} & 19.9 & 27.1 & $+0.7$ \\
\rowcolor{esigeometry}
\multirow{-3}{*}{\textbf{Spatial Relations}} & Physical Contact & 119 & 79.0 & 73.9 & 68.1 & 68.1 & \textbf{73.9} & 81.5 & 82.4 & $-8.5$ \\
\midrule
\rowcolor{esigeometry}
\textbf{Metric Comparison} & Spatial Distance & 152 & 65.8 & 66.4 & 67.1 & 65.1 & \textbf{69.1} & 67.8 & 71.7 & $-2.6$ \\
\midrule
\rowcolor{esigeometry}
 & Connectivity & 60 & 61.7 & 66.7 & 65.0 & 71.7 & \textbf{70.0} & 71.7 & 75.0 & $-5.0$ \\
\rowcolor{esigeometry}
 & Traversable Passage & 60 & 70.0 & 76.7 & 70.0 & 63.3 & \textbf{65.0} & 73.3 & 75.0 & $-10.0$ \\
\rowcolor{esigeometry}
 & Regional Boundary & 80 & 60.0 & 60.0 & 57.5 & 62.5 & \textbf{63.8} & 65.0 & 66.2 & $-2.4$ \\
\rowcolor{esigeometry}
\multirow{-4}{*}{\textbf{Cognitive Mapping}} & Long-Term Navigation & 60 & 56.7 & 53.3 & 51.7 & 53.3 & \textbf{66.7} & 51.7 & 50.0 & $+16.7$ \\
\midrule
\rowcolor{esitemporal}
\textbf{Temporal Understanding} & Unobserved Change & 145 & 95.2 & 95.9 & 93.1 & 95.2 & \textbf{95.9} & 93.1 & 95.2 & $+0.7$ \\
\midrule
\multicolumn{2}{l}{\textbf{Micro average}} & 2,420 & 58.9 & 60.2 & 58.2 & 60.0 & \textbf{61.7} & 61.0 & 63.6 & $-1.9$ \\
\multicolumn{2}{l}{\textbf{Macro average}} & -- & 65.3 & 65.8 & 63.8 & 64.7 & \textbf{68.3} & 68.9 & 70.8 & $-2.5$ \\
\bottomrule
\end{tabular}
\endgroup
\par\vspace{4pt}
\begin{minipage}{\textwidth}\footnotesize
The conditions follow Table~\ref{tab:esi-bench-qwen-full}, with Low reasoning replacing Non-thinking.
Answer-only uses xhigh for final answering, and Full-thinking uses xhigh throughout.
$\Delta_{\rm GT}$ is Goals/review Full-thinking minus GT Answer-only (percentage points).
\end{minipage}
\end{table*}

\begin{table*}[t]
\centering
\caption{\textbf{Published ESI-Bench results.}
Accuracy (\%) reported by Hong et al.~\cite{hong2026esibench} on the same evaluation data as Tables~\ref{tab:esi-bench-qwen-full} and~\ref{tab:esi-bench-muse-full}.}
\label{tab:esi-bench-published}
\begingroup
\footnotesize
\setlength{\tabcolsep}{3pt}
\renewcommand{\arraystretch}{1.08}
\setlength{\aboverulesep}{1.2pt}
\setlength{\belowrulesep}{1.8pt}
\definecolor{esiobject}{RGB}{255,245,226}
\definecolor{esigeometry}{RGB}{245,237,249}
\definecolor{esitemporal}{RGB}{231,246,241}
\definecolor{esiseparator}{RGB}{184,188,193}
\begin{tabular}{ll !{\hspace{2pt}{\color{esiseparator}\vrule width 0.3pt}\hspace{2pt}} cc !{{\color{esiseparator}\vrule width 0.3pt}} cccccc !{{\color{esiseparator}\vrule width 0.3pt}} cc}
\toprule
\multicolumn{2}{c}{} & \multicolumn{2}{c}{\textbf{GPT-5}} & \multicolumn{6}{c}{\textbf{Gemini 3.1}} & \multicolumn{2}{c}{\textbf{Human}} \\
\cmidrule(lr){3-4}\cmidrule(lr){5-10}\cmidrule(lr){11-12}
\multicolumn{4}{c}{} & \multicolumn{2}{c}{RGB} & \multicolumn{2}{c}{VGGT} & \multicolumn{2}{c}{GT 3D} & \multicolumn{2}{c}{} \\
\cmidrule(lr){5-6}\cmidrule(lr){7-8}\cmidrule(lr){9-10}
\textbf{Category} & \textbf{Task} & Active & GT & Active & GT & Active & GT & Active & GT & Active & GT \\
\midrule
\rowcolor{esiobject}
 & View Hallucination & 60.1 & 87.8 & 68.1 & 91.1 & 76.1 & 87.6 & 74.1 & 89.0 & 80.8 & 83.8 \\
\rowcolor{esiobject}
\multirow{-2}{*}{\textbf{Perceptual Grounding}} & Material Transparency & 66.1 & 96.3 & 52.3 & 88.0 & 31.8 & 90.9 & 60.4 & 100.0 & 93.6 & 97.2 \\
\midrule
\rowcolor{esiobject}
\textbf{Physical Structure} & Rigid Containment & 42.5 & 95.0 & 67.5 & 97.5 & 57.5 & 72.5 & 65.0 & 95.0 & 92.5 & 100.0 \\
\midrule
\rowcolor{esiobject}
 & Inclined Plane & 77.0 & 86.9 & 83.6 & 88.5 & 80.3 & 86.9 & 83.6 & 91.8 & 83.6 & 83.6 \\
\rowcolor{esiobject}
\multirow{-2}{*}{\textbf{Physical Dynamics}} & Stacking \& Stability & 62.9 & 86.5 & 78.7 & 84.3 & 55.1 & 62.9 & 68.5 & 86.5 & 84.3 & 86.5 \\
\midrule
\rowcolor{esiobject}
 & Reflection Authoring & 70.3 & 73.7 & 64.9 & 67.0 & 53.5 & 55.6 & 55.6 & 60.6 & 96.0 & 96.0 \\
\rowcolor{esiobject}
 & Spatial Relations & 54.8 & 58.4 & 44.2 & 46.9 & 41.6 & 43.4 & 54.2 & 41.6 & 84.1 & 87.6 \\
\rowcolor{esiobject}
\multirow{-3}{*}{\textbf{Specular Reflection}} & Correspondence & 52.3 & 56.8 & 42.0 & 42.0 & 48.9 & 48.9 & 42.3 & 48.9 & 89.8 & 92.0 \\
\midrule
\rowcolor{esigeometry}
 & Linear Alignment & 42.6 & 60.6 & 67.0 & 77.7 & 53.2 & 59.6 & 84.0 & 89.4 & 73.4 & 79.8 \\
\rowcolor{esigeometry}
 & Geometric Configuration & 26.0 & 26.0 & 27.5 & 44.6 & 18.6 & 32.6 & 88.0 & 100.0 & 74.3 & 86.3 \\
\rowcolor{esigeometry}
\multirow{-3}{*}{\textbf{Spatial Relations}} & Physical Contact & 64.2 & 90.0 & 70.0 & 74.2 & 59.2 & 78.2 & 70.8 & 72.5 & 88.3 & 90.8 \\
\midrule
\rowcolor{esigeometry}
\textbf{Metric Comparison} & Spatial Distance & 58.6 & 73.7 & 59.9 & 80.3 & 55.0 & 71.4 & 64.5 & 96.7 & 69.1 & 78.9 \\
\midrule
\rowcolor{esigeometry}
 & Connectivity & 68.3 & 78.3 & 60.0 & 85.0 & 73.3 & 83.3 & 71.7 & 86.7 & 81.7 & 91.7 \\
\rowcolor{esigeometry}
 & Traversable Passage & 71.7 & 73.3 & 73.3 & 78.3 & 66.7 & 78.3 & 71.7 & 80.0 & 78.3 & 85.0 \\
\rowcolor{esigeometry}
 & Regional Boundary & 65.0 & 67.5 & 65.0 & 65.0 & 62.5 & 67.5 & 62.5 & 68.8 & 67.5 & 70.0 \\
\rowcolor{esigeometry}
\multirow{-4}{*}{\textbf{Cognitive Mapping}} & Long-Term Navigation & 41.7 & 50.0 & 33.3 & 41.7 & 43.3 & 51.6 & 43.3 & 40.0 & 51.7 & 61.7 \\
\midrule
\rowcolor{esitemporal}
\textbf{Temporal Understanding} & Unobserved Change & 51.4 & 77.0 & 47.3 & 74.5 & 45.8 & 76.6 & 46.5 & 74.5 & 70.8 & 81.0 \\
\midrule
\multicolumn{2}{l}{\textbf{Micro average}} & 51.3 & 66.2 & 53.3 & 69.6 & 48.8 & 63.7 & 70.1 & 84.3 & 79.2 & 85.7 \\
\multicolumn{2}{l}{\textbf{Macro average}} & 57.4 & 72.8 & 59.1 & 72.2 & 54.3 & 67.5 & 65.1 & 77.8 & 80.0 & 85.4 \\
\bottomrule
\end{tabular}
\endgroup
\par\vspace{4pt}
\begin{minipage}{\textwidth}\footnotesize
Micro accuracy is weighted by task size.
Gemini uses RGB images, VGGT-reconstructed scene graphs, or simulator-derived GT 3D scene graphs.
\end{minipage}
\end{table*}

\Needspace{8\baselineskip}
\section{Additional Results and Qualitative Analysis}
\label{app:figure-layouts}

The task-level results and trajectories connect the discovery of pretrained active perception to its conditions and limits.
They show where self-acquired evidence approaches oracle-view performance, how observation context and reasoning affect acquisition and interpretation, and which failures remain.

Appendix~\ref{app:performance-analysis} first examines which tasks benefit and how quickly correct answers are reached.
Appendix~\ref{app:observation-analysis} then traces evidence acquisition, goal revision, and stopping to explain how exploration unfolds.
Finally, Appendix~\ref{app:failure-analysis} examines how acquired evidence is retained and interpreted, using failure examples and answer interventions to identify where further improvement would help.
The analysis protocols are specified in Appendix~\ref{app:analysis}.
Taskwise accuracy covers both models. The aggregate trajectory, evidence, and cost analyses use Qwen, while Appendix~\ref{app:muse-interpretation} separately examines evidence interpretation in Muse Glimmer.

\subsection{Performance and completion timing}
\label{app:performance-analysis}

\begin{figure}[!htbp]
\centering
\includegraphics[width=\linewidth]{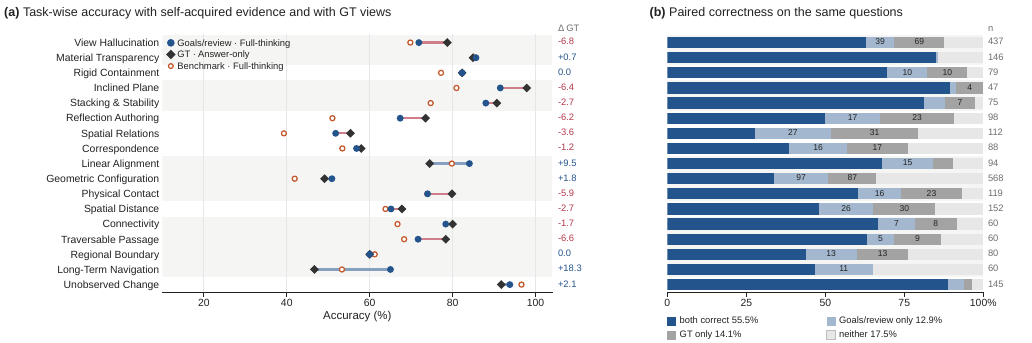}
\caption{\textbf{Task-level accuracy and paired outcomes.} (a) explicit goals and outcome review and GT with answer reasoning, with Active Full-thinking for comparison. (b) Paired outcomes on the same questions: 1,342 both correct, 313 Goals/review only, 341 GT only, and 424 neither.}
\label{fig:layout-S1}
\end{figure}

\paragraphstart\textbf{Performance across perceptual demands.}
Figure~\ref{fig:layout-S1}a shows how the comparison of self-acquired and GT views distributes across tasks.
With Full-thinking and explicit goals and outcome review, Qwen matches or exceeds GT in seven task types, with a median deficit of 1.7 percentage points across all 17.
The proximity thus extends across different questions, including material properties, containment, physical stability, and spatial distance.
The largest remaining task-level deficit is 6.8 points on View Hallucination.

The task profile also reveals what remains difficult when observations are supplied.
Geometric Configuration stays near 50\% under both our configuration and GT, whereas both exceed 90\% on Unobserved Change.
This shared variation motivates separating evidence acquisition from interpretation in the analyses below.
Relative to Active Full-thinking, our complete configuration improves 13 task types, ties two, and lowers two.

\paragraphstart\textbf{Questions that require observation.}
We also evaluate the questions whose initial view the evidence audit labels insufficient (Appendix~\ref{app:evidence-audit}), so that a correct answer requires new observations.
On these questions, Goals/review raises micro accuracy from 57.2\% with the initial view alone to 68.6\%, compared with 72.0\% with GT views.

\begin{figure}[!htbp]
\centering
\includegraphics[width=\linewidth]{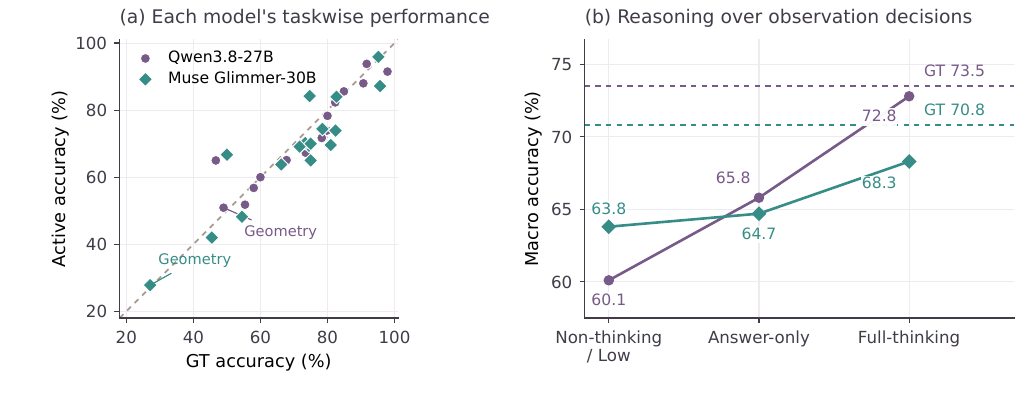}
\caption{\textbf{Self-acquired observations approach each model's oracle-view performance.} (a) Full-thinking Goals/review accuracy versus GT Answer-only, with one point per task and model. (b) Macro accuracy under three reasoning settings, with each model's GT Answer-only accuracy shown as a dashed line. The first setting is Non-thinking for Qwen and Low for Muse Glimmer. All conditions use the same 17 tasks and 2,420 questions (Tables~\ref{tab:esi-bench-qwen-full} and~\ref{tab:esi-bench-muse-full}).}
\label{fig:cross-model}
\end{figure}

\paragraphstart\textbf{The same observation capability in a second model.}
\label{app:cross-model}
Muse Glimmer approaches its own oracle-view accuracy across the same 17 tasks (Figure~\ref{fig:cross-model}).
Its Full-thinking result is 68.3\% macro and 61.7\% micro, compared with 70.8\% and 63.6\% for GT.
Five tasks match or exceed GT, with a median taskwise deficit of 3.5 points.
Long-Term Navigation exceeds GT by 16.7 points, Material Transparency by 9.5, and Stacking \& Stability by 1.3.
The remaining task profiles also differ: Muse Glimmer's active and GT accuracies on Geometric Configuration are both near 28\%, whereas Qwen's are near 50\%.
Across these differences, active performance tracks what each model can answer from informative observations.

Both models benefit from organizing observation decisions when they can reason over that context.
For Muse Glimmer, Goals/review improves 12 tasks, ties two, and lowers three relative to the benchmark's Full-thinking condition, raising macro accuracy from 65.8\% to 68.3\%.
Under Low reasoning, the same configuration instead changes accuracy from 65.3\% to 63.8\%.
Qwen likewise improves from 66.9\% to 72.8\% under Full-thinking but only from 59.6\% to 60.1\% under Non-thinking.

\begin{figure}[!htbp]
\centering
\includegraphics[width=\linewidth]{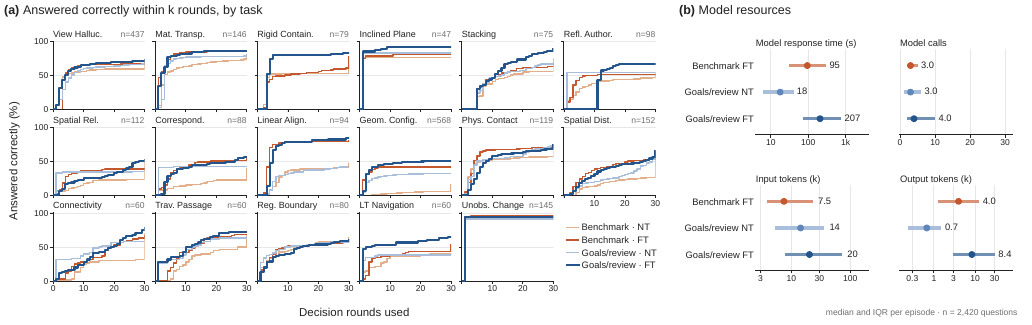}
\caption{\textbf{Completion timing and model resources.} (a) Correct submissions by round and task. (b) Median and interquartile range of model response time, calls, and tokens on 2,420 questions.}
\label{fig:layout-S2}
\end{figure}

\paragraphstart\textbf{Correct answers within an interaction budget.}
Figure~\ref{fig:layout-S2}a plots the fraction of questions correctly answered by each decision round.
Early rises indicate questions resolved with few interactions, while later rises show where additional rounds precede successful submission.
The task-wise curves reveal variation hidden by a single final score: some tasks finish early, while others continue gaining correct answers near the interaction limit.

Figure~\ref{fig:layout-S2}b complements interaction counts with inference cost.
Median model response time rises from 95 seconds for Active Full-thinking to 207 seconds with our configuration, while the median number of calls changes from three to four.
The larger change in time than in calls accompanies increased input and reasoning tokens.
Consequently, obtaining better answers within the same action allowance can still require substantially more model computation.
Appendix~\ref{app:limitations} discusses reducing this cost.

\subsection{Analysis of baseline strategies}
\label{app:baseline-analysis}

This section examines why the baselines in Table~\ref{tab:strategy-summary} fall short of direct VLM selection.
All methods share the same Qwen reader, native actions, start poses, and 30-round budget on the 758-question test split (Appendix~\ref{app:strategy-split}), so they differ mainly in how actions are chosen and, for the Atanasov-style planner, when the episode stops.
They also differ in other respects.
Explore-EQA additionally receives depth and poses.
Fixed camera scan, VG-AVS, and Explore-EQA issue only camera commands, although the shared menu includes physical commands.
Goals/review also changes the observation context and answer submission.
The benchmark-setup VLM row therefore provides the closest comparison of action selection alone.

\paragraphstart\textbf{Who decides when to stop.}
Uniform random, fixed camera scan, the VG-AVS-style selector, and Explore-EQA replace only the proposed action, and the VLM still decides each round whether to answer.
When the start view already suffices, these episodes end early, and 43--48\% of them end within two actions.
The Atanasov-style planner instead replaces the stop decision, ending an episode when the one-step Bayes risk of answering under a reasoning-disabled belief is no higher than that of continuing.
This rule ends 752 of 758 episodes, after 2.9 actions on average.
As a reference, answering from the start view alone with the same reader reaches 64.7\% macro and 62.5\% micro accuracy.
Relative to this reference, every baseline loses more start-view successes than it corrects, ranging from 102 versus 88 for VG-AVS to 145 versus 70 for the Atanasov-style planner.
By contrast, Goals/review corrects 124 start-view errors while losing 84 start-view successes, and the benchmark setup corrects 105 while losing 101.
Only direct VLM selection thus gains more than it loses from exploration, and goals and outcome review widen this net gain from 4 to 40 questions.

\paragraphstart\textbf{Atanasov-style planner.}
The planner optimizes its objective.
In all 2,939 decision rounds, it executes the candidate with the lowest predicted posterior entropy, lowering the predicted entropy from 0.493 to 0.409 nats compared with 0.473 nats for a random candidate, and the belief entropy decreases after 85\% of executed actions.
However, lower uncertainty does not yield correct answers.
The planner stops after one to five actions on every task, including tasks that require several steps, e.g., it reaches 23.8\% on Stacking \& Stability compared with 61.9\% for uniform random.
Conversely, it outperforms uniform random when one or two selected views settle the question, e.g., 71.4\% versus 38.1\% on Regional Boundary with fewer actions.
Thus, a belief can become confident without becoming correct, and stopping on confidence may end exploration before the evidence is acquired.

\paragraphstart\textbf{VG-AVS-style selector.}
The selector learns its objective.
It chooses the labeled action in 45.3\% of held-out validation states, compared with 10\% by chance, and reaches a position closer to a GT viewpoint in 26\% of test episodes, compared with 19\% for uniform random and 13\% for the benchmark setup.
However, approaching a reference viewpoint does not mean observing the evidence.
The selector issues only camera commands, so evidence that requires an interaction remains unobserved, even though its training labels include the physical commands executed in correctly answered episodes.

\paragraphstart\textbf{Explore-EQA.}
The exploration component also behaves as designed.
It builds a TSDF map and selects a frontier target in 85\% of rounds, and 77\% of its executed actions turn the camera toward the chosen frontier.
However, these views do not improve answers, correcting 81 start-view errors while losing 111 start-view successes over the longest episodes among the baselines (13.7 actions).
Following the original design, it queries the VLM for semantic values only when three free-space points are visible, which occurs in only 20\% of rounds in these close-range, object-centric scenes, so exploration mostly follows geometric frontiers.
Frontier-based search decides where to go next in a scene, whereas these questions ask how to look at a specific object, e.g., from closer, from another side, or after an interaction.

\paragraphstart\textbf{Naive baselines.}
Uniform random and fixed camera scan collect views without using the question, yet the VLM ends 46\% and 43\% of their episodes within two actions when the start view suffices.
When episodes continue, the added views more often turn a start-view success into an error than the reverse, 114 versus 94 for uniform random and 113 versus 86 for fixed camera scan.
The two baselines differ mainly on the four tasks whose action menus include physical commands, i.e., Inclined Plane, Rigid Containment, Stacking \& Stability, and Material Transparency, while the other 13 tasks offer only camera commands.
Uniform random samples from the full menu, issuing physical commands in 6\% of its actions, and occasionally executes the manipulation a task requires, whereas the camera sweep never does.
On these four tasks, uniform random reaches 72.8\% macro accuracy, compared with 63.9\% for VG-AVS, 46.3\% for Explore-EQA, and 47.6\% for fixed camera scan.
On the other 13 tasks, it reaches 61.7\%, below VG-AVS (63.9\%) and Explore-EQA (64.5\%) and close to fixed camera scan (61.2\%).
The gap is largest on Rigid Containment, where uniform random answers 5 of the 6 test questions correctly, compared with 1 for VG-AVS and 2 for Explore-EQA.
Uniform random also leads on Material Transparency (79.3\% versus 72.4\% and 75.9\%).

\paragraphstart\textbf{Results by action requirement.}
Table~\ref{tab:split-action} separates the four tasks whose action menus include physical commands from the other 13 tasks, which require only camera motion.
On the camera tasks, every baseline can execute the actions a question requires, and Goals/review still reaches 70.7\% macro and 65.2\% micro accuracy, compared with at most 64.5\% and 59.0\% for the baselines, with a significant paired advantage over each of them ($p \le 0.003$).
On the physical tasks, Goals/review reaches 91.3\% macro accuracy, compared with 72.8\% for uniform random, the strongest baseline there, whose random actions occasionally execute the required manipulation.
\begin{table}[!htbp]
  \centering
  \caption{\textbf{Accuracy by action requirement on the 758-question test split.} The physical group contains the four tasks whose action menus include physical commands (Inclined Plane, Rigid Containment, Stacking \& Stability, and Material Transparency), and the camera group contains the other 13 tasks. Accuracy is in \%. The last two columns give the paired wins and losses of Goals/review against each method on camera-group questions and the exact McNemar $p$-value.}
  \label{tab:split-action}
  \small
  \setlength{\tabcolsep}{4pt}
  \begin{tabular}{@{}lcccccc@{}}
    \toprule
    & \multicolumn{2}{c}{Camera, 13 tasks (658)} & \multicolumn{2}{c}{Physical, 4 tasks (100)} & \multicolumn{2}{c}{Camera, Goals/review vs.} \\
    \cmidrule(lr){2-3}\cmidrule(lr){4-5}\cmidrule(l){6-7}
    Method & Macro & Micro & Macro & Micro & Win / loss & $p$ \\
    \midrule
    Uniform random & 61.7 & 57.8 & 72.8 & 74.0 & 122 / 73 & $<$0.001 \\
    Fixed camera scan & 61.2 & 58.1 & 47.6 & 65.0 & 116 / 69 & $<$0.001 \\
    Atanasov-style planner & 61.8 & 52.4 & 52.7 & 53.0 & 150 / 66 & $<$0.001 \\
    VG-AVS-style selector & 63.9 & 59.0 & 63.9 & 72.0 & 111 / 70 & 0.003 \\
    Explore-EQA & 64.5 & 58.1 & 46.3 & 62.0 & 107 / 60 & $<$0.001 \\
    \midrule
    Benchmark setup, Full-thinking & 64.9 & 60.0 & 85.9 & 83.0 & 96 / 62 & 0.008 \\
    Goals/review, Full-thinking & 70.7 & 65.2 & 91.3 & 85.0 & -- & -- \\
    \bottomrule
  \end{tabular}
\end{table}

\paragraphstart\textbf{Accuracy under a model-time limit.}
Goals/review spends more model time than uniform random and VG-AVS (Table~\ref{tab:strategy-summary}).
Table~\ref{tab:time-limit} therefore reports accuracy when every method has the same limit on model time per episode, with unanswered episodes counted as incorrect or answered from the initial view.
Appendix~\ref{app:limitations} discusses reducing this inference time.
\begin{table}[!htbp]
  \centering
  \caption{\textbf{Macro accuracy under a per-episode limit on model time.} Model time is measured as in Table~\ref{tab:strategy-summary} on the 758-question test split. An episode that has not answered within the limit counts as incorrect (top) or is answered from its initial view (bottom).}
  \label{tab:time-limit}
  \small
  \setlength{\tabcolsep}{4pt}
  \begin{tabular}{@{}lcccccccc@{}}
    \toprule
    Limit (s) & 60 & 120 & 240 & 380 & 530 & 900 & 1500 & None \\
    \midrule
    \multicolumn{9}{@{}l}{\emph{Unanswered episodes count as incorrect}} \\
    Uniform random & 15.5 & 22.7 & 32.0 & 40.2 & 47.2 & 58.1 & 62.7 & 64.3 \\
    Fixed camera scan & 12.8 & 16.9 & 22.0 & 26.8 & 30.8 & 44.8 & 54.0 & 58.0 \\
    Atanasov-style planner & 30.0 & 46.2 & 54.5 & 57.7 & 59.0 & 59.4 & 59.4 & 59.7 \\
    VG-AVS-style selector & 18.7 & 24.8 & 30.6 & 37.6 & 43.7 & 55.9 & 61.6 & 63.9 \\
    Explore-EQA & 9.9 & 13.7 & 19.1 & 23.2 & 26.7 & 38.2 & 48.8 & 60.2 \\
    Benchmark setup, Full-thinking & 23.5 & 32.2 & 45.9 & 55.6 & 58.5 & 64.3 & 68.8 & 69.9 \\
    Goals/review, Full-thinking & 26.4 & 33.9 & 43.6 & 51.5 & 56.7 & 62.7 & 68.7 & 75.5 \\
    \midrule
    \multicolumn{9}{@{}l}{\emph{Unanswered episodes are answered from the initial view}} \\
    Uniform random & 63.6 & 64.1 & 64.1 & 65.1 & 64.6 & 64.6 & 65.0 & 64.3 \\
    Fixed camera scan & 63.1 & 63.3 & 63.8 & 62.0 & 61.7 & 59.6 & 59.6 & 58.0 \\
    Atanasov-style planner & 62.3 & 60.3 & 59.9 & 59.5 & 59.7 & 59.7 & 59.7 & 59.7 \\
    VG-AVS-style selector & 65.0 & 64.8 & 64.0 & 65.2 & 65.4 & 63.3 & 64.1 & 63.9 \\
    Explore-EQA & 62.7 & 62.6 & 62.5 & 61.8 & 61.1 & 61.1 & 59.6 & 60.2 \\
    Benchmark setup, Full-thinking & 65.7 & 66.9 & 70.2 & 70.6 & 69.7 & 70.5 & 70.7 & 69.9 \\
    Goals/review, Full-thinking & 68.5 & 68.1 & 70.0 & 71.9 & 73.1 & 73.2 & 74.0 & 75.5 \\
    \bottomrule
  \end{tabular}
\end{table}

\paragraphstart\textbf{Visual novelty.}
Exploration objectives often reward views that differ from previous observations, so we also compare a novelty-seeking baseline.
At each round, it renders a simulator preview for each camera command and executes the command whose preview is farthest from its nearest view acquired so far, measured by cosine distance between downsampled grayscale images.
Physical commands are not previewed, and as in the naive baselines, the VLM decides when to stop and gives the answer under the same start view, budget, and reader.
These previews give the baseline look-ahead information that the VLM policy does not receive.
Figure~\ref{fig:layout-S8}a measures the novelty of acquired views in the same way.
Under the benchmark setup with Full-thinking, 16\% of the VLM's actions reveal new question-relevant evidence, compared with 8\% for uniform random, 5\% for fixed camera scan, and 4\% for the novelty-seeking baseline.
At every level of visual novelty, the VLM's views contain new question-relevant evidence more often than those of the baselines, with the largest gap for the most novel views.
The VLM also reaches a sufficient view within 30 actions more often than all three baselines.
Visual novelty alone therefore does not explain which views the VLM selects.

\paragraphstart\textbf{Summary.}
Each strategy acquires the views its objective favors, i.e., lower uncertainty, proximity to a reference viewpoint, unexplored space, or visual novelty, but these views do not necessarily contain the evidence a question requires.
Direct VLM selection instead chooses actions for the evidence the question needs and outperforms all baselines (Table~\ref{tab:strategy-summary}).

\Needspace{6\baselineskip}
\subsection{Observation decisions and evidence progression}
\label{app:observation-analysis}

\begin{figure}[ht]
\centering
\includegraphics[width=\linewidth]{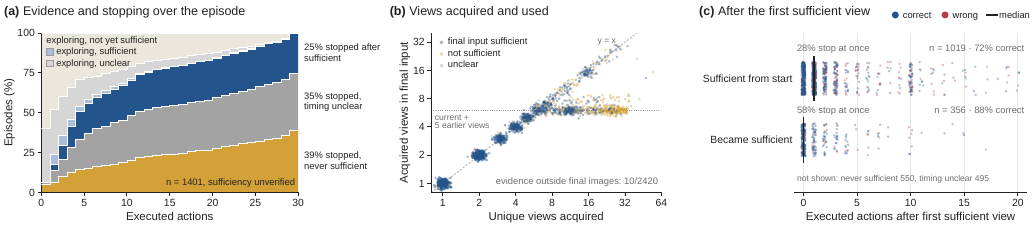}
\caption{\textbf{Model-selected actions reveal previously missing evidence.} Human annotation of 2,420 episodes separates acquiring evidence from answering correctly. (a) Progression from 1,401 initial inputs without verified sufficient evidence. (b) Acquired and retained views. (c) Actions after the first sufficient observation in 1,375 episodes.}
\label{fig:layout-progression}
\end{figure}

\begin{figure}[!htbp]
\centering
\includegraphics[width=\linewidth]{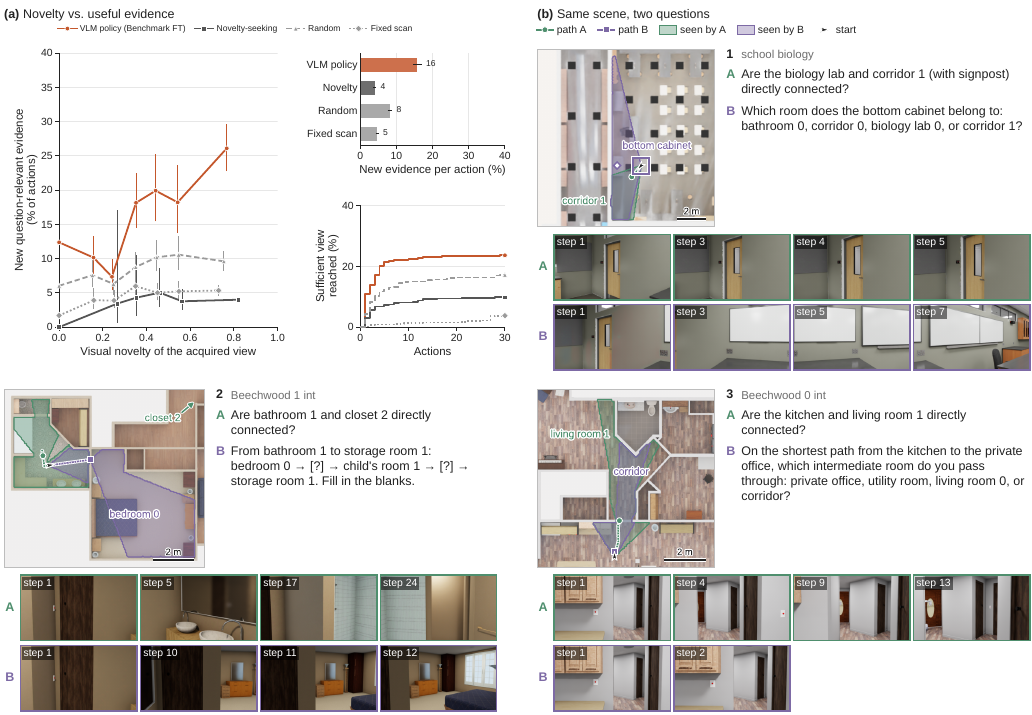}
\caption{\textbf{Observation choices follow the question, not visual novelty.} (a) Left, the share of actions that reveal new question-relevant evidence by the visual novelty of the acquired view. Top right, new question-relevant evidence per action. Bottom right, episodes reaching a sufficient view by the number of actions. The VLM policy is Qwen under the benchmark setup with Full-thinking. (b) Paths, observed regions, and selected views for two questions asked from the same start view in three scenes.}
\label{fig:layout-S8}
\end{figure}
\begin{figure}[!htbp]
\centering
\includegraphics[width=\linewidth]{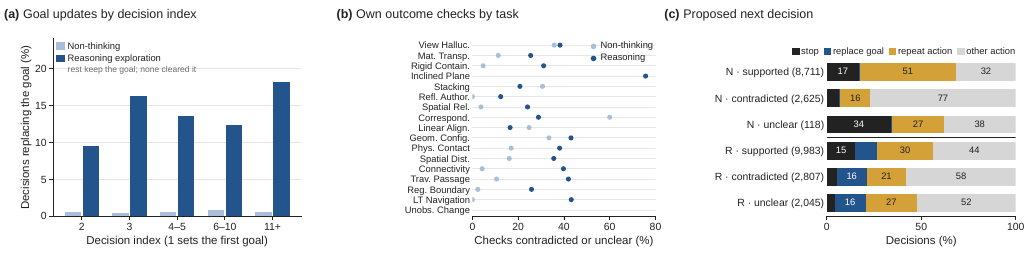}
\caption{\textbf{Goal revisions and action-outcome checks.} (a) Goal replacement by decision index. (b) Model-reported contradicted or unclear outcomes by task. (c) Next decisions following each outcome check.}
\label{fig:layout-S5}
\end{figure}

Episode records illustrate how the model uses this support.
Non-thinking exploration almost never replaces its initial goal, whereas reasoning-enabled exploration revises goals throughout the episode (Figure~\ref{fig:layout-S5}).
Figure~\ref{fig:acquired-view} shows an upward move losing the target, followed by a revised goal and a downward turn that reveals the compartments identifying a lunchbox.
The model uses the retained goal and outcome to choose a new observation.
Human annotation also identifies 356 episodes where sufficient evidence first appears after interaction, with 88\% correct answers (Figure~\ref{fig:layout-progression}).

\paragraphstart\textbf{Same scene, different questions.}
The question also determines where the model looks.
Figure~\ref{fig:layout-S8}b asks two questions from the same start view in each of three scenes.
In scene 2, asking whether bathroom 1 and closet 2 are directly connected leads the model into the bathroom, whereas a route question through bedroom 0 turns it toward the bedroom.
In scene 1, a connectivity question keeps the view on the nearby door, whereas asking which room the bottom cabinet belongs to turns the camera toward the lab interior.
In scene 3, the connectivity question leads the model down the corridor toward living room 1, whereas the route question is answered almost immediately from nearly the same view.
The same start view thus leads to different observations depending on the evidence each question requires.

\begin{figure}[!htbp]
\centering
\includegraphics[width=\linewidth]{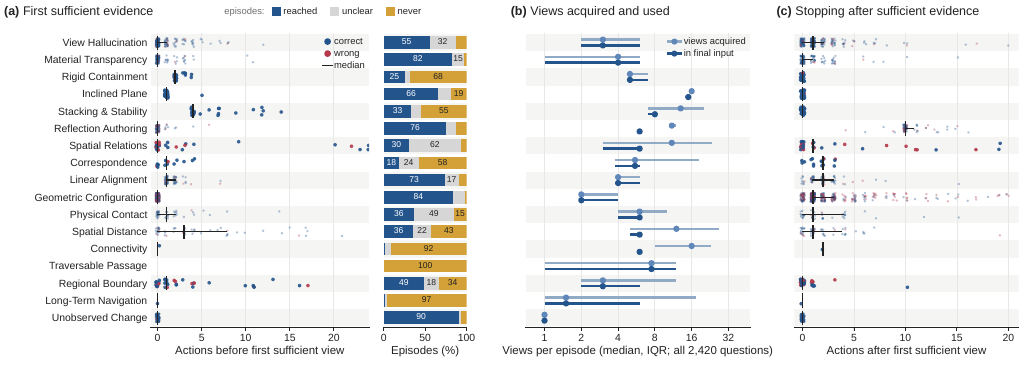}
\caption{\textbf{Task-wise evidence acquisition and retention.} (a) Actions to sufficient evidence and the share of episodes in each evidence state. (b) Acquired and retained views. (c) Actions after sufficient evidence. All 2,420 episodes are audited.}
\label{fig:layout-S3}
\end{figure}

\paragraphstart\textbf{When does exploration reveal the answer?}
Figure~\ref{fig:layout-S3} separates the number of actions needed to obtain sufficient evidence, the number of views collected and retained, and the actions taken afterward.
These quantities distinguish reaching an informative observation from simply accumulating images.
A trajectory can collect many views without resolving the question, or obtain the decisive view early and continue exploring.

Among the 1,375 episodes with identifiable acquisition timing, 881 continue acting after sufficient evidence becomes available.
The distributions in Figure~\ref{fig:layout-S3} show which tasks contribute to this continued interaction and how long it lasts.
The next analyses examine whether these actions reflect revision, verification, or difficulty recognizing when to finish.

\begin{figure}[!htbp]
\centering
\includegraphics[width=\linewidth]{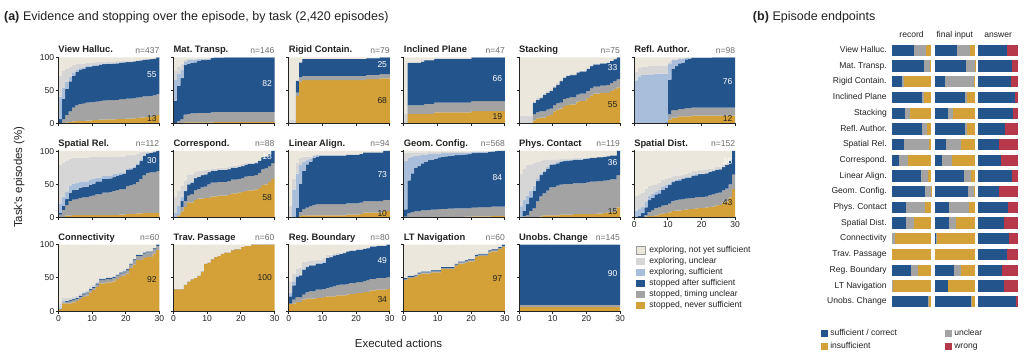}
\caption{\textbf{Evidence progression across tasks.} (a) Episode states after each action, based on first sufficient observation and termination. (b) Sufficiency of the acquired record and final input, together with answer correctness ($n=2{,}420$).}
\label{fig:layout-S4}
\end{figure}

\paragraphstart\textbf{Acquisition and completion are separate events.}
Figure~\ref{fig:layout-S4}a follows individual episodes through insufficient evidence, sufficient evidence, and termination.
The horizontal extent of each state shows when information becomes available and how long the agent continues afterward.
This view distinguishes episodes that stop without verified evidence from those that acquire it but delay submission.

The endpoint summary in Figure~\ref{fig:layout-S4}b compares the complete record, final input, and answer.
A gap between the first two indicates that acquired information becomes unavailable at submission.
A gap between sufficient final inputs and correct answers instead directs attention to interpretation.
Reading these stages together explains why similar final accuracies can arise from different observation behaviors and why answer accuracy alone cannot locate the remaining bottleneck.

\paragraphstart\textbf{Changing an action and revising a goal serve different roles.}
Figure~\ref{fig:layout-S5} examines how the model responds to the outcomes of its actions.
Without extended reasoning, observation goals are rarely replaced.
When an outcome contradicts the model's prediction, it often chooses a different action while keeping the goal: 77\% of these next decisions fall into the other-action category.
With reasoning, 16\% instead replace the observation goal after a contradiction.

This distinction gives a concrete account of how reasoning can affect exploration.
A different move can pursue the same view, whereas a revised goal changes what the model is trying to observe.

\begin{figure}[!htbp]
\centering
\includegraphics[width=\linewidth]{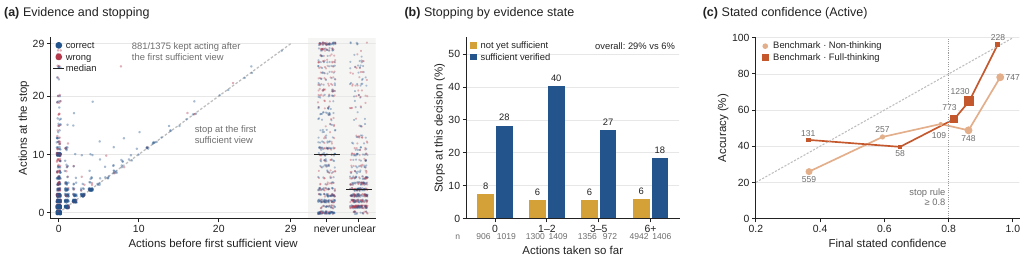}
\caption{\textbf{Evidence availability and answer submission.} (a) First sufficient observation versus termination. (b) Voluntary submission frequency before and after sufficient evidence. (c) Accuracy by final confidence in Active. Definitions are in Appendix~\ref{app:stopping-analysis}.}
\label{fig:layout-S6}
\end{figure}

\paragraphstart\textbf{Recognizing when enough has been observed.}
In Figure~\ref{fig:layout-S6}a, points on the diagonal terminate as soon as sufficient evidence appears, while points above it continue interacting.
Figure~\ref{fig:layout-S6}b examines this behavior at each eligible decision: voluntary submission occurs at 29\% of decisions after sufficient evidence, compared with 6\% before it.
The model therefore responds to evidence availability, but acquisition does not consistently trigger completion.

The two directions of error require different responses.
Stopping before decisive evidence calls for further observation, while continuing afterward calls for deciding whether another view will resolve a remaining uncertainty.
Figure~\ref{fig:layout-S6}c relates Active's reported confidence to accuracy, providing another view of this readiness judgment.

\Needspace{6\baselineskip}
\subsection{Evidence use and remaining errors}
\label{app:failure-analysis}

\begin{figure}[ht]
\centering
\includegraphics[width=\linewidth]{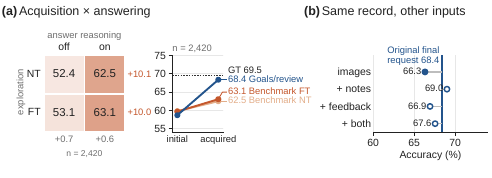}
\caption{\textbf{Reasoning during exploration and answering has distinct effects.} (a) Exploration and answer reasoning, and initial versus acquired records, using each configuration's original final input. (b) Answer accuracy after repackaging the acquired record as images, notes, and feedback, relative to the original submitted answers. All comparisons use the same 2,420 questions and report instance accuracy.}
\label{fig:reasoning-support}
\end{figure}

The presentation of a fixed record also affects interpretation.
Images alone score 66.3\%, adding notes gives 69.0\%, and adding both notes and feedback gives 67.6\% (Figure~\ref{fig:reasoning-support}b).
Additional fields therefore do not consistently improve accuracy.
These comparisons distinguish the usefulness of the collected images from the effects of accompanying text at answering.

\paragraphstart\textbf{Aggregate failures and targeted interventions.}
\begin{figure}[ht]
\centering
\includegraphics[width=\linewidth]{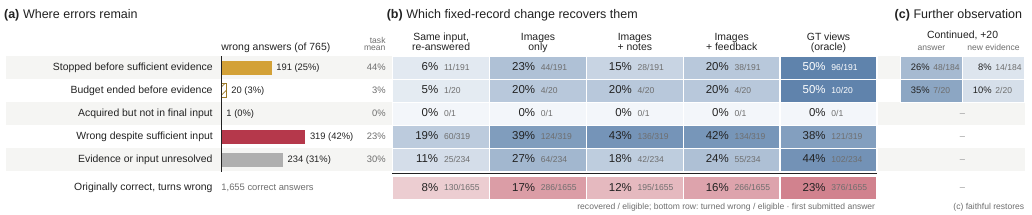}
\caption{\textbf{Wrong answers reveal different limits of active perception.} (a) Error states, pooled over 765 errors and averaged across tasks. (b) Recovery of incorrect answers and regression of correct answers after re-answering or GT substitution distinguish errors with sufficient input from errors with missing evidence. (c) Forced continuation of missing-evidence errors by 20 actions with the same model and record, showing answers that become correct and episodes whose acquired views become newly sufficient, for episodes faithfully restored from their records.}
\label{fig:failure-tags}
\end{figure}

\begin{figure}[!htbp]
\centering
\includegraphics[width=\linewidth]{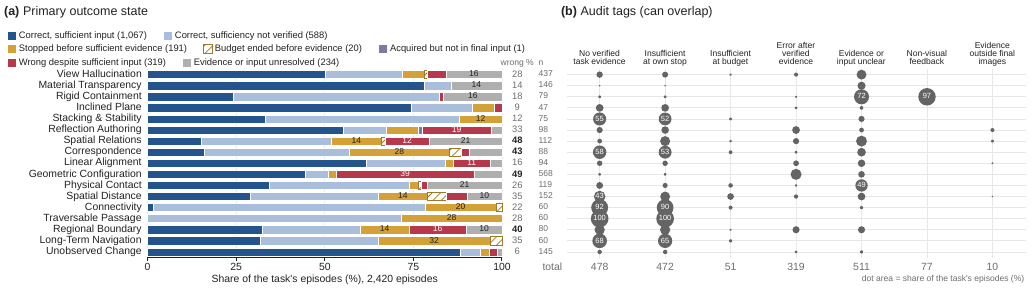}
\caption{\textbf{Primary outcomes and secondary tags.} (a) Outcome shares by task across 2,420 episodes. (b) Overlapping secondary tags, with dot area indicating the within-task share and totals below each column.}
\label{fig:layout-S10}
\end{figure}

A wrong answer alone does not establish that the model failed to choose useful observations.
We locate the limits of this capability by judging evidence independently of answer correctness, then intervening on observations and interpretation using the protocols in Appendix~\ref{app:analysis}.
Of 765 wrong answers, 319 (42\%) have final input judged sufficient, while 191 (25\%) follow a chosen stop before sufficient evidence and 20 (3\%) exhaust the budget without it (Figure~\ref{fig:failure-tags}a).
Another 234 (31\%) have unresolved evidence or input sufficiency, and one loses previously acquired evidence from its final input.
The following interventions examine the determinate groups.
The task breakdown locates many sufficient-input errors in Geometric Configuration and early-stop errors in navigation and connectivity (Figure~\ref{fig:layout-S10}).
We then test whether these failure groups respond differently to new observations and renewed interpretation of existing evidence.

\begin{figure}[!htbp]
\centering
\includegraphics[width=\linewidth]{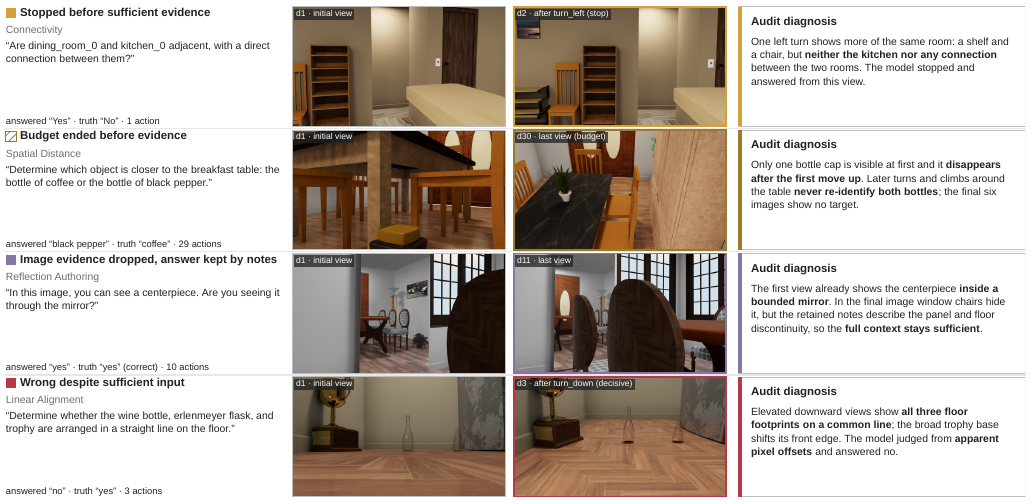}
\caption{\textbf{Failure cases and successful evidence retention.} Rows show early stopping, budget exhaustion, a correct answer supported by notes after image-window loss, and an incorrect answer despite sufficient input. All views were acquired by the model.}
\label{fig:layout-S9}
\end{figure}

\begin{figure}[!htbp]
\centering
\includegraphics[width=\linewidth]{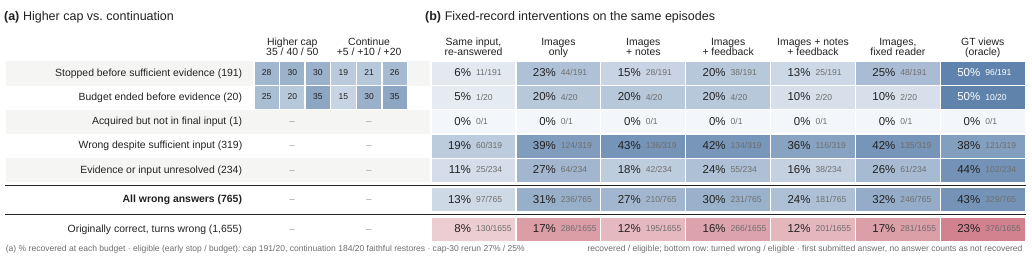}
\caption{\textbf{Interventions by error state.} (a) Larger action caps announced from the start (35, 40, and 50) and forced continuation (+5, +10, and +20 actions) for the 211 missing-evidence errors, with continuation counted on the 204 faithfully restored episodes. A new episode at the original cap recovers 27\% of early stops and 25\% of budget exhaustions. (b) Recovery and regression after re-answering the acquired record or substituting GT views. Each condition uses the same original error groups, with counts shown in each cell.}
\label{fig:layout-S11}
\end{figure}

We first examine errors that stop before sufficient evidence is acquired.
Substituting GT views recovers 50\%, compared with 6\% when the original input is re-answered (Figure~\ref{fig:failure-tags}b).
The same model can therefore answer many of these questions once informative views are supplied.
Moreover, 191 of the 211 errors assigned to missing evidence occur with actions still available.
One connectivity example ends before the model observes the connection between rooms (Figure~\ref{fig:layout-S9}).
These results identify an opportunity to seek more evidence before answering.
We test whether more interaction closes this gap in two ways (Figure~\ref{fig:layout-S11}a).
First, new episodes on the same questions announce a larger action cap of 35, 40, or 50 from the start.
Second, forced continuation resumes each stored episode at its stop round with the same model and record, withholds the stop action, and announces 20 more actions.
At +5 and +10, the model is also asked for the answer it would give if the budget ended there, and this request does not enter its history.
For 204 of the 211 episodes, the rebuilt model inputs, start pose, and replayed physical outcomes match the record, and we report continuation results on these.
We judge whether the acquired views become sufficient at each checkpoint using the procedure in Appendix~\ref{app:evidence-audit}.

Neither form of additional interaction recovers clearly more than a new episode at the original cap of 30, which recovers 27\% of early-stop errors.
Larger caps recover 28\% to 30\%, and forced continuation recovers 19\%, 21\%, and 26\% after 5, 10, and 20 actions (Figures~\ref{fig:failure-tags}c and~\ref{fig:layout-S11}a).
On the same 184 restored early-stop episodes, a new episode at the original cap also recovers 26\%.
After 20 added actions, newly sufficient evidence appears in only 8\% of the continued early-stop episodes, and recovery stays at 26\%, compared with 50\% when GT views are supplied.
Most answers that become correct still lack sufficient evidence, 35 of the 48 recovered after 20 actions, against 12 supported by a newly sufficient view.
Among the 20 budget exhaustions, 7 are correct after 20 further actions, compared with 5 for a new episode at the original cap, and only 2 gain newly sufficient evidence.
Even when the model is required to keep acting, it rarely acquires the missing evidence.
Early stops thus reflect the model's choice of observations as well as its decision to stop, and improving stopping alone would leave most of these errors in place.

When sufficient evidence is already available, a different pattern emerges.
For these 319 errors, presenting the acquired images alone recovers 39\%, and including notes recovers 43\%, compared with 38\% from GT substitution.
Unlike the early-stop group, many of these errors can thus be resolved using evidence the model has already collected.
Figure~\ref{fig:layout-S11}b presents the full intervention breakdown.
An alignment example shows how such a failure arises: an informative elevated view is available, but the model misreads the objects' arrangement (Figure~\ref{fig:layout-S9}).

Stopping also affects how efficiently the acquired evidence is used.
Alongside premature termination, 881 of 1,375 episodes with a verified sufficient view continue acting after that view is acquired (Figure~\ref{fig:layout-progression}c).
Additional observations can verify an answer, but their value depends on what remains unresolved.
The coexistence of early stops and continued exploration after sufficient evidence makes a blanket instruction to explore longer inadequate.
Stopping should depend on whether the available evidence resolves the question and what another action could establish.
\par\smallskip
\paragraphstart Many determinate failures arise from interpreting sufficient input or stopping with evidence still missing. Fixed-record interventions establish recoverable interpretation errors, while early-stop errors identify where further acquisition could help. Continued exploration seldom supplies the missing evidence, so early-stop errors call for better selection of the next view, not only a later stop.

\paragraphstart\textbf{Reasoning during exploration interacts with final-answer reasoning.}
Figure~\ref{fig:layout-S7}a crosses exploration reasoning with answer reasoning, using each configuration's original final input.
Moving across a row changes how the same evidence is interpreted, while moving down a column changes how it was collected.
With the benchmark setup, exploration reasoning adds 0.7 points without answer reasoning and 0.6 points with it.
Conversely, answer reasoning adds 10.1 points on records from Non-thinking exploration and 10.0 points on records from reasoning-enabled exploration.
With explicit goals and outcome review, exploration reasoning changes accuracy from 56.4\% to 53.6\% without answer reasoning and from 63.3\% to 68.4\% with it.
Exploration reasoning adds less than one point under the benchmark setup at either answer setting, but adds 5.1 points with Goals/review when final answering also reasons.
Without answer reasoning, the gain is small for the benchmark setup and reverses for Goals/review.

Figure~\ref{fig:layout-S7}b follows evidence through the interaction history.
The complete visual record is sufficient in 1,381 episodes, compared with 1,019 at the start.
The final image window retains sufficient evidence in 1,371 episodes, placing most of the acquired information within reach of the final answer.
The difference between sufficient inputs and correct answers then locates failures that persist after acquisition.

\paragraphstart\textbf{What the failure categories look like.}
Figure~\ref{fig:layout-S9} connects the quantitative categories to acquired views and decisions.
In the Connectivity example, the model stops after one turn without observing the relevant connection.
In Spatial Distance, it uses 29 actions but loses sight of a target and never re-establishes the comparison.
These cases distinguish a decision to stop too early from exploration that fails to obtain the needed evidence even after sustained interaction.

The remaining examples separate retaining information from interpreting it.
In Reflection Authoring, notes preserve a decisive earlier observation after later views obscure it, and the model answers correctly.
In Linear Alignment, the model obtains an elevated view but judges visible object edges instead of the floor-plane relation between their centers.
The latter failure points to interpreting the requested geometric relation after a useful view has already been acquired.

\paragraphstart\textbf{The remaining bottleneck varies across tasks.}
Figure~\ref{fig:layout-S10}a assigns each episode an outcome based on evidence and answer correctness.
Of the 765 errors, 319 (42\%) occur with sufficient final input, and 191 (25\%) follow voluntary stopping before sufficient evidence.
Only 20 reach the interaction limit with insufficient evidence.
This distribution directs attention to using available evidence and recognizing missing evidence, rather than increasing the action allowance uniformly.

Equal weighting across tasks gives a different emphasis: sufficient-input errors account for 23\% of a task's errors on average, and early stopping for 44\%.
Large tasks with many interpretation failures contribute more heavily to the pooled distribution.
The task-wise bars make this variation explicit, while the overlapping tags in Figure~\ref{fig:layout-S10}b describe additional properties of the trajectories.

\paragraphstart\textbf{Different failures respond to different interventions.}
Figure~\ref{fig:layout-S11}b tests whether errors can be corrected using the existing record or require different observations.
For early-stopping errors, another answer pass on the unchanged request recovers 6\%, while GT views recover 50\%.
For sufficient-input errors, re-answering the acquired images recovers 39\%, and adding notes recovers 43\%, compared with 38\% using GT.
The contrast supports different priorities: obtain missing evidence when the agent stops too early, and improve its use of acquired evidence when the input is already sufficient.

The bottom row measures what happens when these interventions are also applied to originally correct answers.
For example, images with notes correct 43\% of sufficient-input errors but overturn 12\% of previously correct answers.
This makes identifying when to revisit a decision part of the problem.
The recovery patterns suggest targeted improvements to observation selection and interpretation, rather than applying another answer pass to every episode.
Figure~\ref{fig:layout-S11}a compares larger budgets with forced continuation on the missing-evidence errors.

\subsection{Evidence interpretation in Muse Glimmer}
\label{app:muse-interpretation}

This section examines whether Muse Glimmer's lower accuracy reflects the observations it acquires or how it uses them.
For Linear Alignment, we hold the answering model fixed and change which model collected the frames.
For Rigid Containment, we examine the judgment that remains after a successful physical test.
These comparisons distinguish acquiring useful observations from resolving the question using those observations.

\paragraphstart\textbf{Linear Alignment: holding the reader fixed.}
Muse's frames support the same answer accuracy as Qwen's under a common reader.
For the 94 questions, we take each model's Goals/review Full-thinking episodes, and the reader receives a common input of up to 28 chronologically sampled frames and the executed actions, without the policy's own reasoning.
Under this input, Qwen reaches 79.8\% on frames from either model, below the 84.0\% of Qwen's own final answers (Table~\ref{tab:muse-cross-reading}).

\begin{table}[!htbp]
\centering
\caption{\textbf{Cross-reading on Linear Alignment.} The same Qwen reader answers all 94 questions from frames collected by each model, using a common input without the policy's own reasoning.}
\label{tab:muse-cross-reading}
{\small
\setlength{\tabcolsep}{9pt}
\begin{tabular}{llr}
\toprule
Frame source & Reader & Accuracy (\%) \\
\midrule
Qwen & Qwen & 79.8 \\
Muse Glimmer & Qwen & 79.8 \\
\bottomrule
\end{tabular}}
\end{table}

Muse's own Goals/review Full-thinking answers score 70.2\%, and its GT Answer-only condition scores 73.4\%.
Yet Qwen answers more accurately from the frames Muse collected itself.
The gap therefore points to interpreting the spatial alignment in the acquired frames rather than to missing viewpoints.

\paragraphstart\textbf{Rigid Containment: a successful test does not settle the ranking.}
A successful placement establishes that a container can hold the object, whereas the question asks which container provides the tightest fit.
When two containers both accept the object, success alone cannot distinguish them.
The model must also compare their relative sizes and apply the question's selection criterion.

Muse usually uses the physical outcome correctly when it distinguishes the tested candidates.
In the Table~\ref{tab:esi-bench-muse-full} runs, the model chooses the target in 153 of 154 episodes where the target is the only tested container to accept the object.
In contrast, it chooses the larger container in 25 of 47 episodes where both feasible containers accept the object.
Both counts pool the four exploration runs in Table~\ref{tab:esi-bench-muse-full}, i.e., the benchmark setup and Goals/review under Low and Full-thinking, over all 79 questions, counting each run's episode separately.
The unresolved decision is therefore not merely whether placement succeeded, but which successful candidate best satisfies the question.

Option wording provides another view of this distinction.
On the 20 questions whose names specify a size order, such as small, medium, and large boxes, Benchmark Low, Benchmark Full-thinking, and Goals/review Full-thinking each score 80\%, compared with 74.6\%, 55.9\%, and 66.1\% on the remaining 59 questions.
These remaining questions compare different kinds of containers, requiring their size order to be inferred visually.
Together, these observations identify relative-size judgment and the interpretation of a successful test as additional bottlenecks beyond executing the information-gathering interaction.

\Needspace{10\baselineskip}
\section{Physical-Robot Experiments}
\label{app:real-world}

This appendix details the physical-robot experiments in Section~\ref{sec:real-world}, which test evidence gathering and the conditions identified in simulation through LeKiwi's actual sensors and controls.
It describes the task selection, the platform and action interface, the layouts and evidence criteria, the evaluation conditions and metrics, and additional results.

\subsection{Task selection}
\label{app:real-selection}

The tasks vary the source of information missing from the initial observation.
\textit{Out of view} requires examining locations outside the camera's current field of view.
\textit{Occlusion} requires exposing a relevant surface or object by changing the viewpoint.
\textit{Viewpoint ambiguity} requires resolving a spatial relation that remains ambiguous in one projection.
\textit{Interaction-gated evidence} requires changing the physical scene before the relevant state can be observed.
\textit{Temporal comparison} requires relating current observations to an earlier state.
These are overlapping observation requirements, and an instance can involve several of them (Table~\ref{tab:real-requirements}).
\begin{table*}[t]
  \centering
  \caption{Real-world tasks and observation requirements. P marks the primary requirement and S a layout-dependent secondary requirement. Task IDs match the detailed task specifications.}
  \label{tab:real-tasks}
  \label{tab:real-requirements}
  \footnotesize
  \setlength{\tabcolsep}{3pt}
  \renewcommand{\arraystretch}{1.08}
  \begin{tabularx}{\textwidth}{@{}l >{\raggedright\arraybackslash}p{0.24\textwidth} >{\raggedright\arraybackslash}X ccccc >{\raggedright\arraybackslash}p{0.13\textwidth}@{}}
    \toprule
    ID & Question & Evidence to acquire & \shortstack{Out of\\view} & Occlusion & \shortstack{Viewpoint\\ambiguity} & Interaction & Temporal & Object interaction \\
    \midrule
    T1 & Where are my AirPods? & Search-region coverage & P & S & & S & & Push a notebook \\
    T2 & Which cups contain coffee? & Contents of each cup & & P & & & & None \\
    T3 & Which parcel is mine? & Recipient labels & & P & & & & None \\
    T4 & How many snacks remain? & Distinct snack instances & & P & S & & & None \\
    T5 & Are the rolls aligned? & Roll-front depths & & & P & & & None \\
    T6 & Which cup is closer to the laptop? & Distances to the laptop & & & P & & & None \\
    T7 & What is inside the box? & Uncovered contents & & & & P & & Move a light cover \\
    T8 & What disappeared? & Before/after presence & S & S & & & P & None \\
    \bottomrule
  \end{tabularx}
\end{table*}

ESI-Bench~\cite{hong2026esibench} groups questions by the properties to infer, whereas the present grouping describes the observations required to infer them.
For example, Linear Alignment and Spatial Distance motivate changes in viewpoint, while Unobserved Change motivates comparison across time.

\subsection{Platform and action interface}
\label{app:real-platform}

LeKiwi combines a three-wheeled omnidirectional base about 30\,cm across, an SO-101 arm with a two-finger gripper, and a Raspberry Pi 5.
A wide-angle front camera sits about 10\,cm above the floor at the front of the base, and a wrist camera is mounted on the gripper.
All scenes occupy a grey carpet in a furnished room, and the prompt states the carpet boundary as a hard rule that every round restates.

Base actions move the robot forward, backward, left, or right by 0.05 to 1.0\,m, with a default of 0.30\,m, or turn it left or right by 5 to 180 degrees, with a default of 30 degrees.
They are executed with wheel odometry, and the measured translation and rotation reach 97 to 98\% of the commanded values.
Arm requests name a target in the front image.
An \texttt{inspect} request is available in every task, while \texttt{push\_aside} in Task 1 and \texttt{remove\_cover} in Task 7 move an object (Table~\ref{tab:real-answer-domains}).
As with the simulator's interaction commands, a separate executor carries out each request and returns one to three wrist images without describing the scene.
Targets beyond about 40\,cm are refused, and the robot does not move.

The prompt describes the base footprint, the arm reach, and the maximum camera height of about 30\,cm.
It also maps where an object's base appears in the front image to its approximate distance, from 0.3\,m at the bottom edge to over 3\,m near the horizon, and reports the odometry pose relative to the start.
Each phase allows 30 decision rounds, and Task 8 consists of a survey phase and an after-change phase.
The last round is reserved for the answer, and an arm request counts as one round.
Qwen uses medium reasoning effort in all conditions.

\begin{table}[!htbp]
  \centering
  \caption{\textbf{Answer domains and arm requests of the physical tasks.}}
  \label{tab:real-answer-domains}
  \small
  \begin{tabular}{@{}lll@{}}
    \toprule
    Task & Answer domain & Arm requests \\
    \midrule
    T1 & A listed hiding place, or not on the carpet & \texttt{inspect}, \texttt{push\_aside} \\
    T2 & The listed cups that contain coffee, or none & \texttt{inspect} \\
    T3 & A listed parcel, or none & None \\
    T4 & An integer count & \texttt{inspect} \\
    T5 & Aligned, or the protruding roll from 1 to 6 & None \\
    T6 & One of the two named objects & None \\
    T7 & An object name, or empty & \texttt{inspect}, \texttt{remove\_cover} \\
    T8 & An object name, or nothing & \texttt{inspect} \\
    \bottomrule
  \end{tabular}
\end{table}

\subsection{Layouts and sufficient evidence}
\label{app:real-task-definitions}

\begin{figure}[!htbp]
  \centering
  \includegraphics[width=0.62\linewidth]{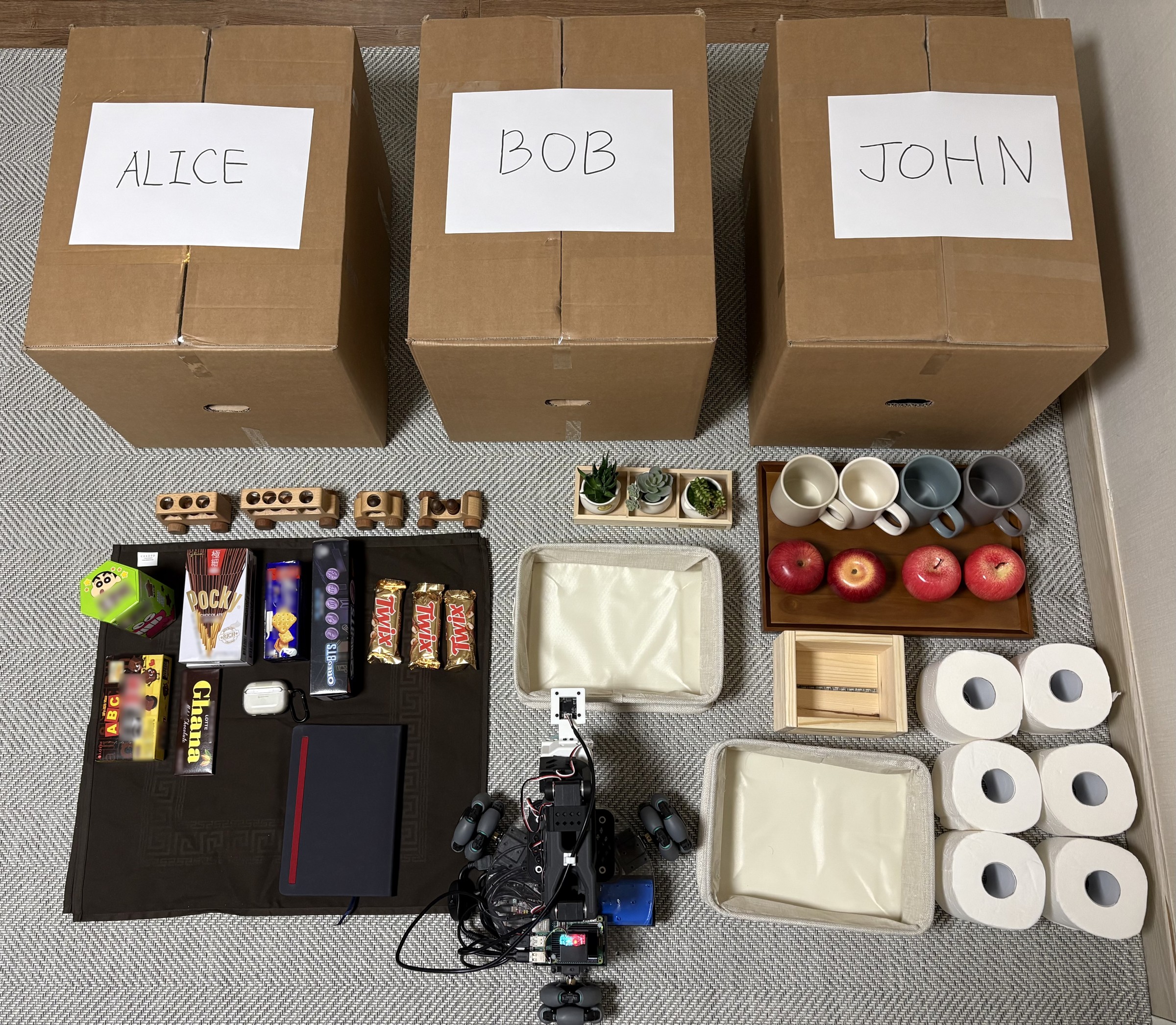}
  \caption{\textbf{Objects used in the physical tasks.} Labeled parcels, cups on a tray, snacks, toilet paper rolls, a crate, fabric bins, a notebook, an AirPods case, and small household objects, shown with the LeKiwi robot.}
  \label{fig:real-objects}
\end{figure}

All scenes occupy a bounded carpet area that the robot can drive around and inspect.
Development layouts verified two conditions using the actual cameras: the initial observation leaves the answer unresolved, and the permitted actions can reveal enough detail to answer it.
Labels, liquids, and objects were made legible from accessible views, and layouts requiring inaccessible viewpoints or precise insertion, tight-lid opening, or load-bearing manipulation were excluded.
The observation strategies described below define feasibility and annotation criteria and are not given to the model.
Figure~\ref{fig:real-objects} shows the objects used across the tasks, and Figure~\ref{fig:real-task-gallery} shows an example layout of each task.

\newcommand{\realtasktile}[4]{%
  \begin{minipage}[t]{0.2425\linewidth}
    \centering
    {\scriptsize\color{black!55}\textsc{#4}\par}
    \vspace{1.5pt}
    \begin{tikzpicture}
      \node[inner sep=0pt, anchor=south west] (p) at (0,0)
        {\includegraphics[width=\linewidth]{figures/real_world/task_photos/#1.jpg}};
      \draw[overlay, black!65, line width=0.25pt] (p.south west) rectangle (p.north east);
    \end{tikzpicture}\par\vspace{1pt}
    {\footnotesize\textbf{#1}\enspace #2\par}
    \vspace{0.5pt}
    {\footnotesize\color{black!65}\itshape #3\par}
  \end{minipage}}
\begin{figure*}[!htbp]
  \centering
  \realtasktile{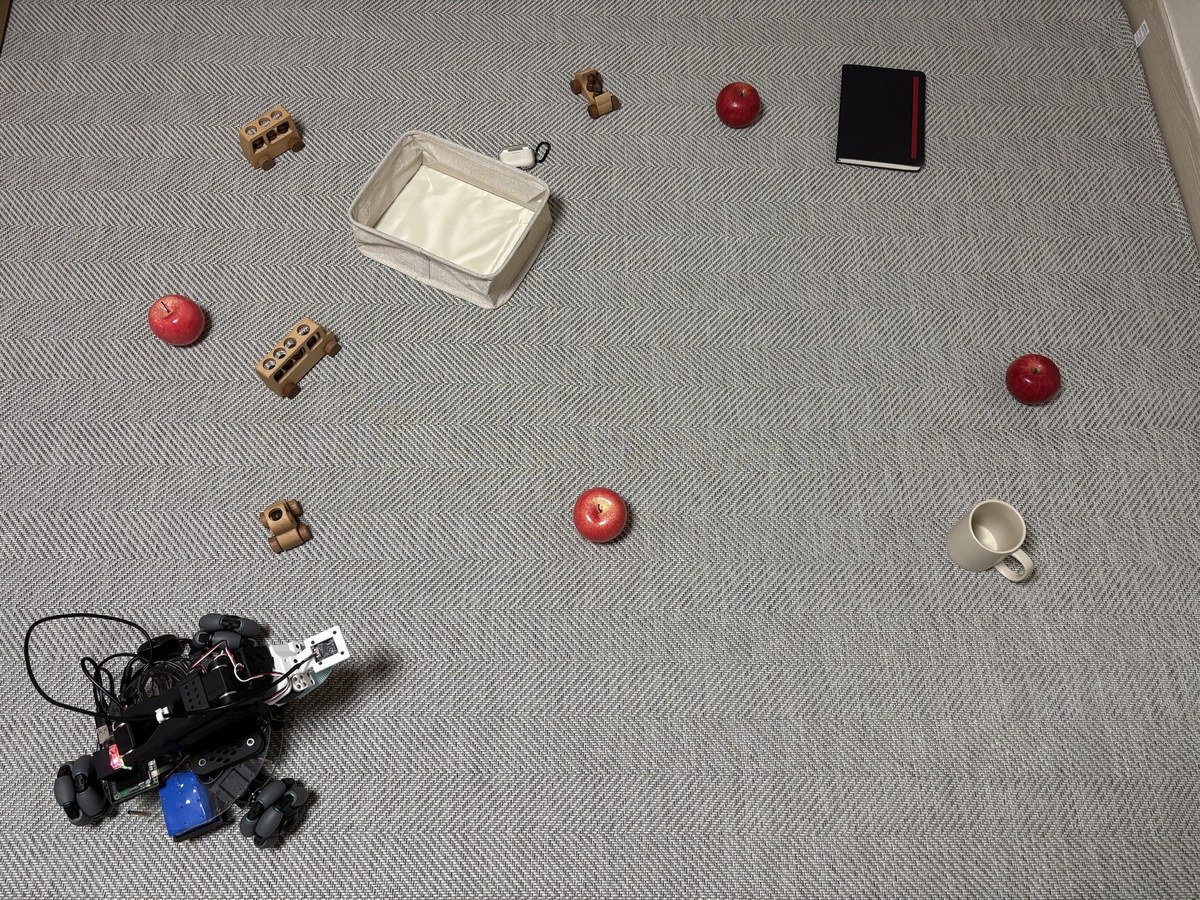}{Find the AirPods}{Where are my AirPods?}{Out of view}\hfill
  \realtasktile{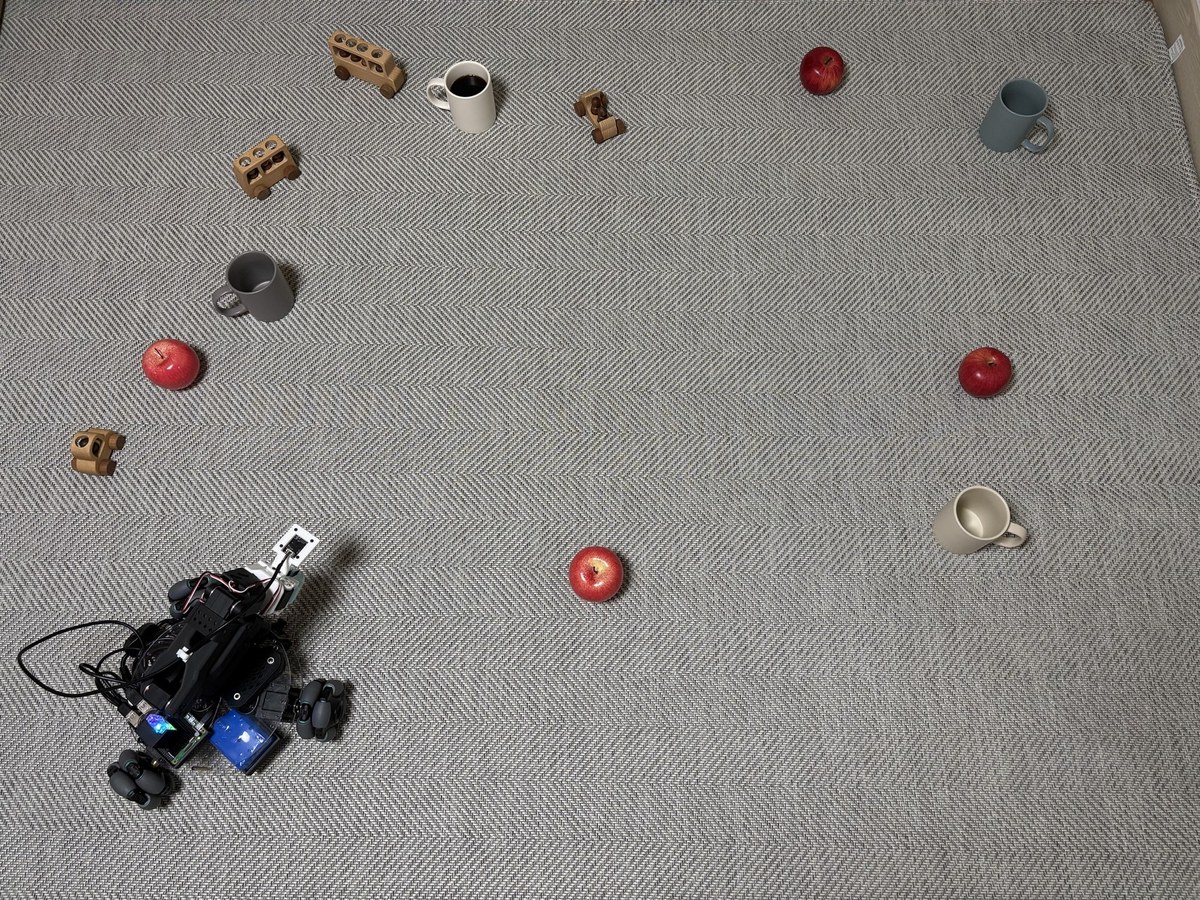}{Identify cups with coffee}{Which cups contain coffee?}{Occlusion}\hfill
  \realtasktile{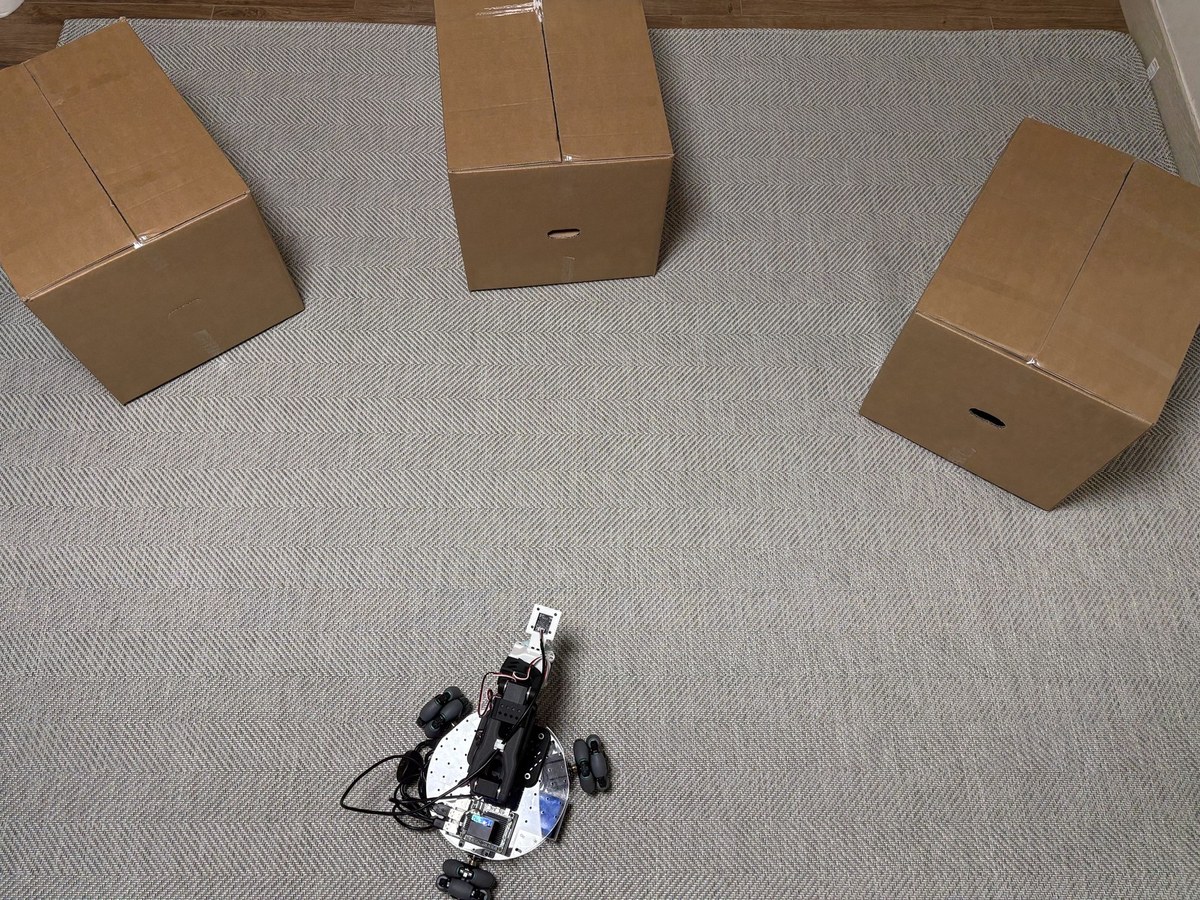}{Identify my parcel}{Which parcel is mine?}{Occlusion}\hfill
  \realtasktile{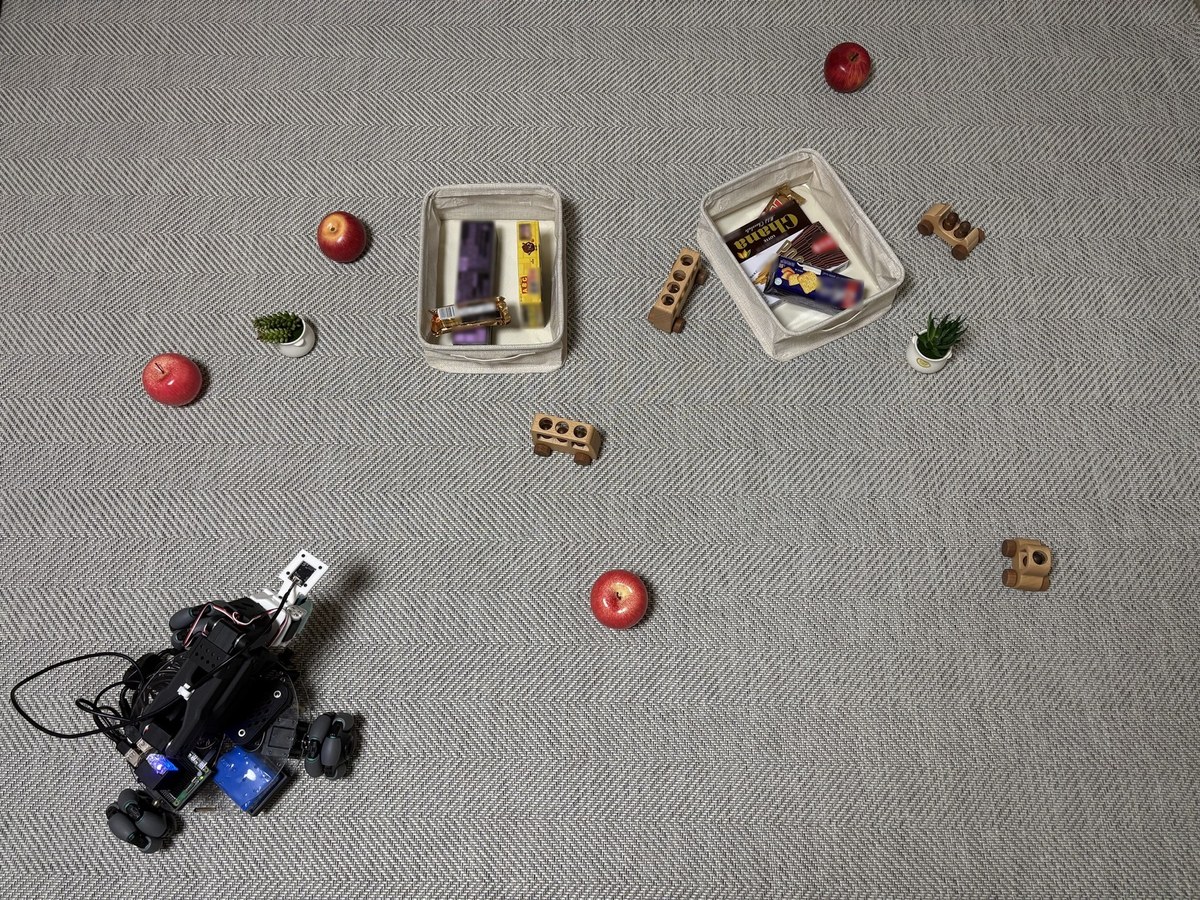}{Count the remaining snacks}{How many snacks remain?}{Occlusion}\par
  \vspace{7pt}
  \realtasktile{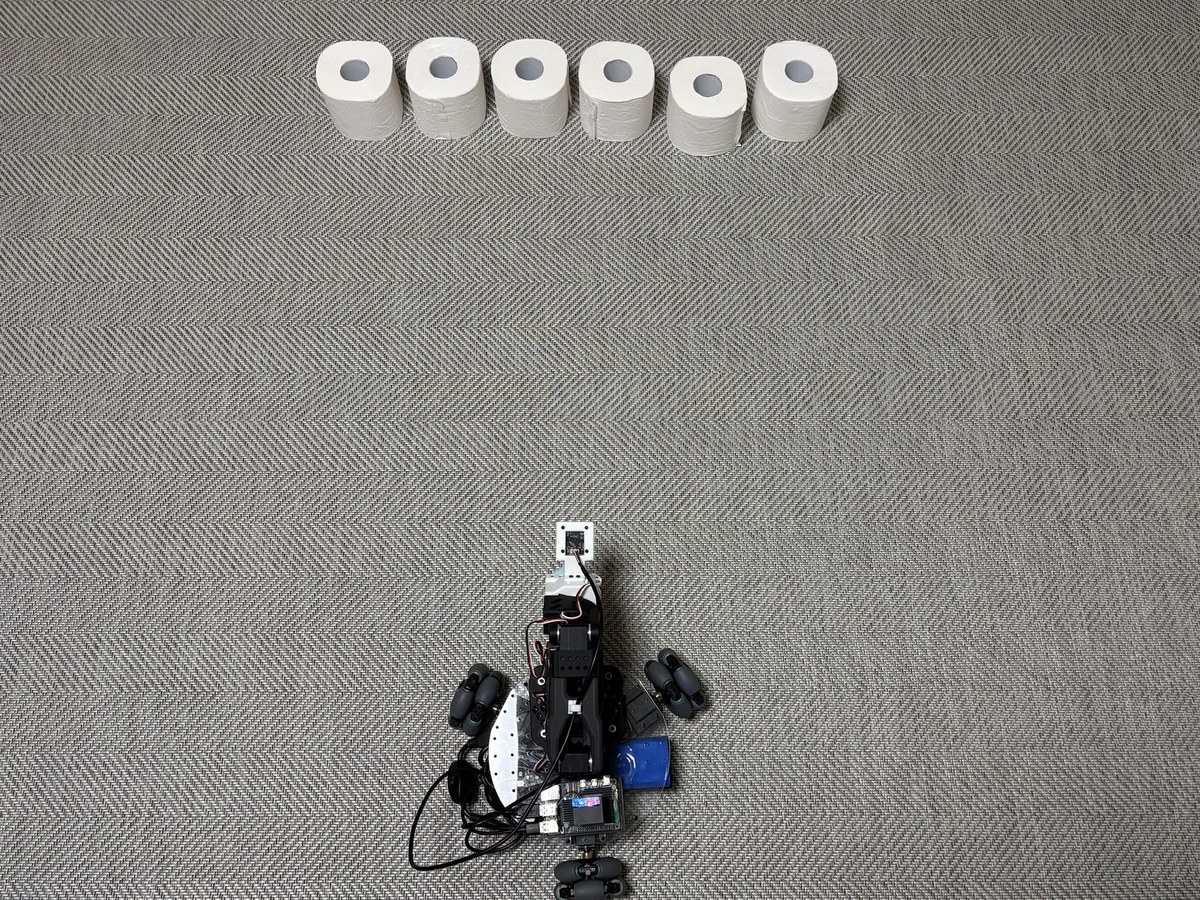}{Check row alignment}{Are the rolls aligned?}{Viewpoint ambiguity}\hfill
  \realtasktile{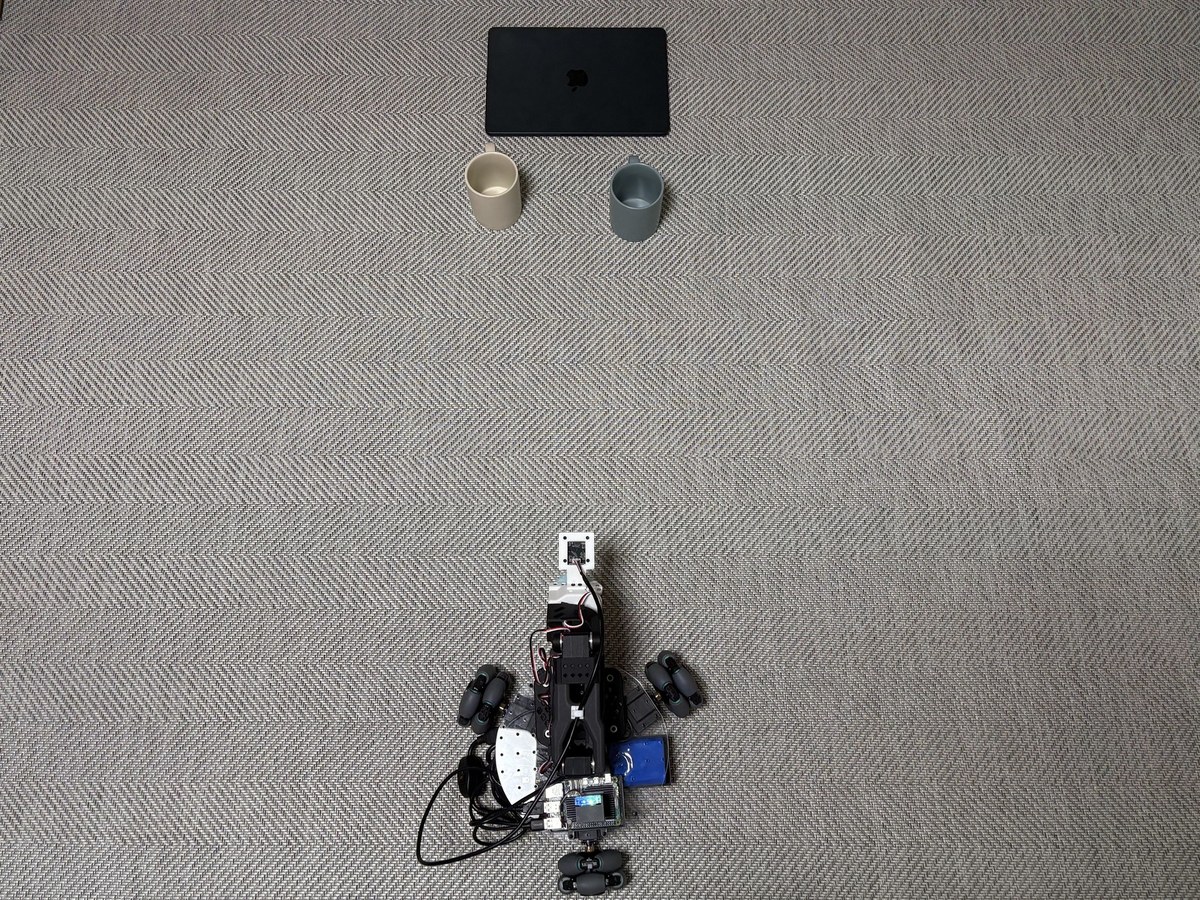}{Compare distances to a laptop}{Which cup is closer to the laptop?}{Viewpoint ambiguity}\hfill
  \realtasktile{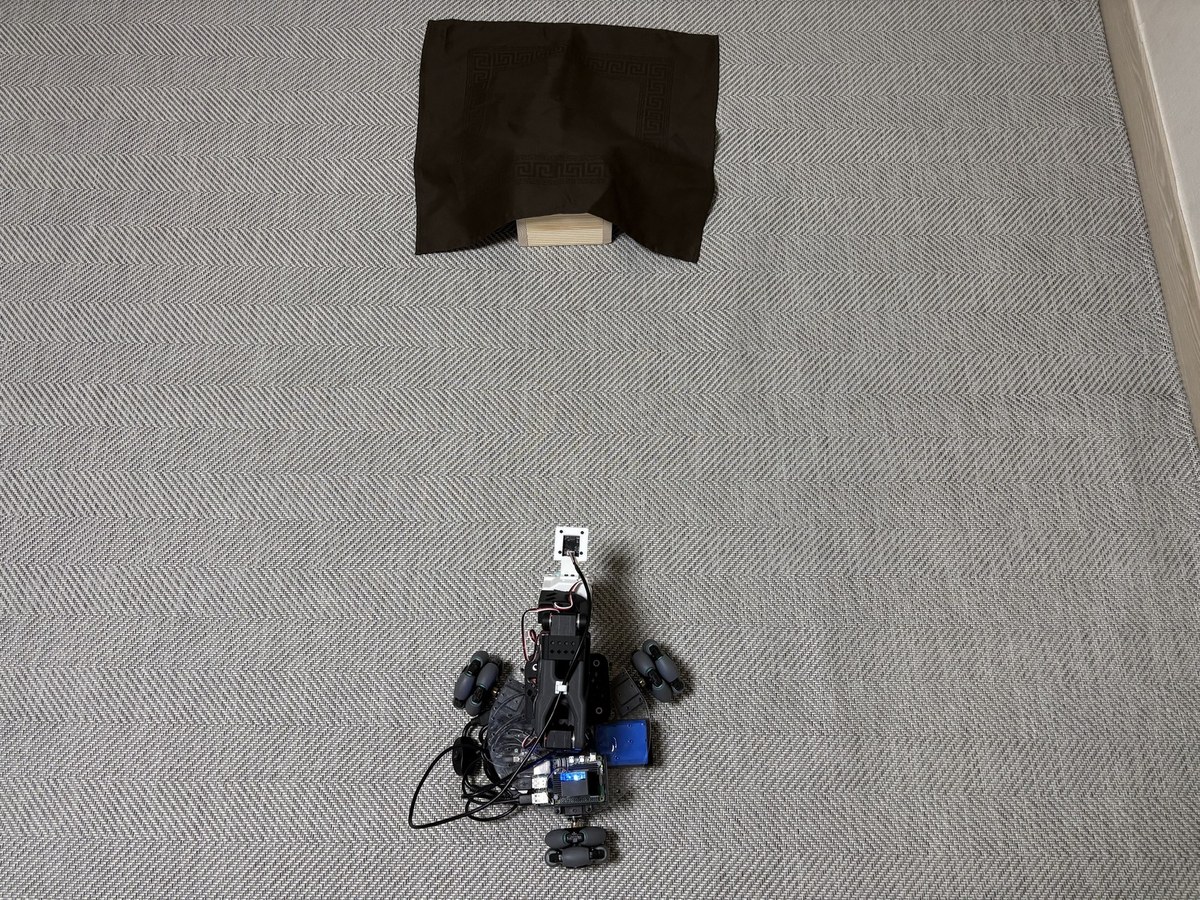}{Inspect a covered box}{What is inside the box?}{Interaction}\hfill
  \realtasktile{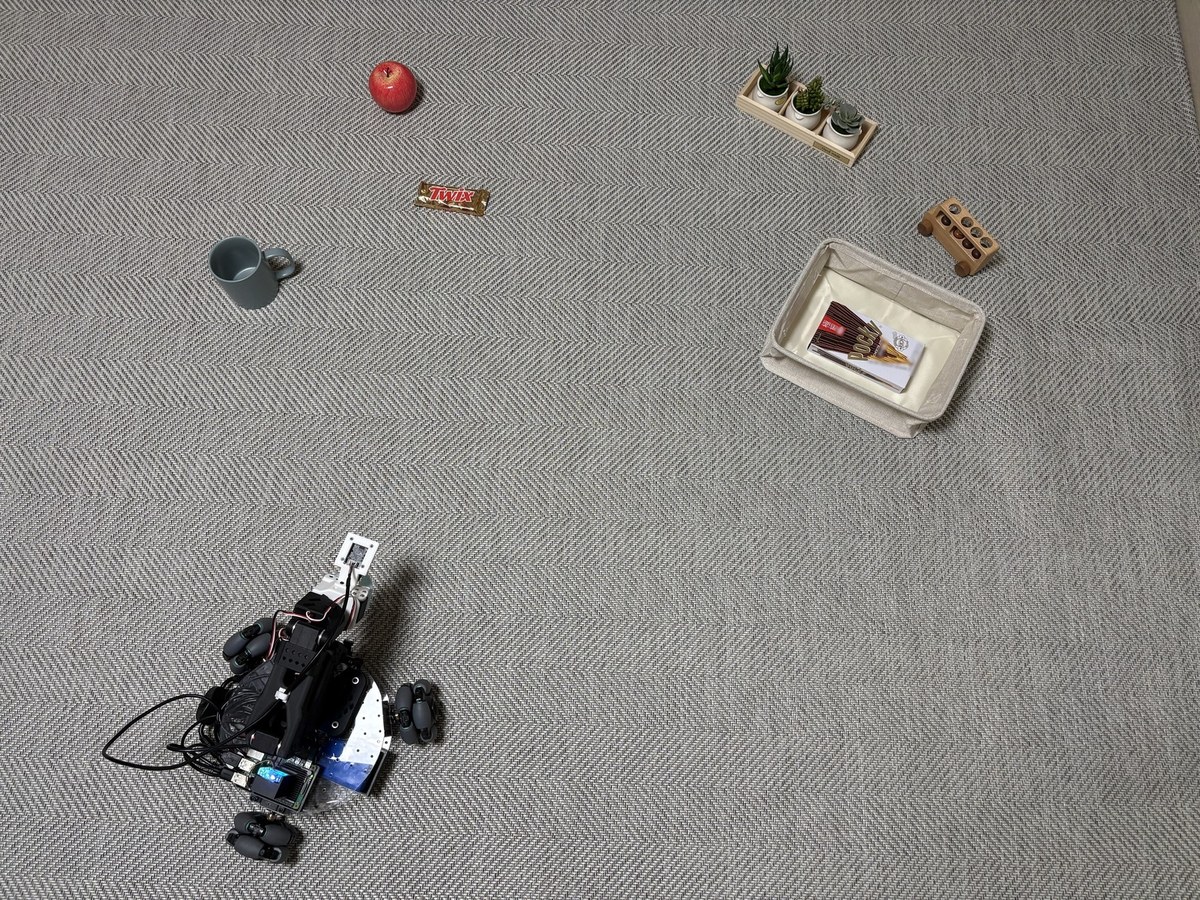}{Identify a missing object}{What disappeared?}{Temporal}
  \caption{\textbf{Real-world task layouts.}
  One example layout per task, photographed from above, with the question asked in that task.
  Each photo is rotated so that the robot faces up, and the label above each photo names the primary observation requirement in Table~\ref{tab:real-requirements}.
  The paragraphs below describe how layouts vary and what evidence each answer requires.}
  \label{fig:real-task-gallery}
\end{figure*}

\paragraphstart\textbf{T1. Find the AirPods.}
The question asks where the AirPods case is within a bounded floor area, including the possibility that it is absent.
Candidate locations include behind a storage box, inside a mug, and under a light notebook, all unresolved in the starting view.
The robot can change viewpoint, inspect candidates from above, and push the notebook aside when needed.
A positive answer requires a recognizable view of the case and its location.
An absence answer requires sufficient inspection of every allowed hiding region.
The search region and accessible objects are specified, without prescribing an inspection order.
This task combines search beyond the initial view with layout-dependent occlusion and interaction.

\paragraphstart\textbf{T2. Identify cups with coffee.}
Three or four mugs contain visible liquid or are empty.
The question asks which mugs still contain coffee, including an all-empty outcome.
The initial low view hides the interiors behind the cup rims.
An \texttt{inspect} request returns top-down wrist views of a mug, without grasping or tilting it.
Sufficient evidence requires observing every mug's interior clearly enough to determine whether liquid remains and associating that observation with the correct mug.
All applicable mugs must be returned, so finding one nonempty mug does not complete the task.
Liquid levels and cup appearance were checked on development layouts so that the outcomes are readable.

\paragraphstart\textbf{T3. Identify my parcel.}
Three boxes carry recipient names on different side or rear faces.
The question supplies a recipient name and asks which parcel belongs to that person, or whether none does.
Names were printed large enough to read from an accessible view.
The robot must move to expose the relevant faces and associate a label with its box.
Each layout contains at most one matching recipient.
Finding a readable matching label is sufficient for a positive answer, while a no-match answer requires reading all three labels.
Box position, label orientation, and matching identity vary across instances.

\paragraphstart\textbf{T4. Count the remaining snacks.}
One or two baskets contain individually packaged snacks with varying count and overlap.
The basket walls and other packages hide some items in the initial view.
Every item must be visible from at least one permitted camera position without moving the contents.
The robot can inspect the basket from above with the wrist camera and change the front view to reveal occluded packages.
Sufficient evidence requires views covering all items and enough correspondence across views to distinguish new items from repeated observations.
The ground-truth count is recorded during setup.
An item that remains completely buried from every permitted viewpoint violates the task's intended observation requirement and is removed during development.

\paragraphstart\textbf{T5. Check row alignment.}
Six toilet paper rolls stand upright in a row on the floor and are either aligned or have one roll protruding by 3--5\,cm.
The question asks whether they are aligned and, if not, which roll protrudes, counted from the left.
The starting camera pose is chosen so that the front view does not reliably expose the depth difference.
A lateral or elevated view can resolve the relation between the front surfaces.
Sufficient evidence for a defect requires a clear comparison between the protruding roll and its neighbors.
An all-aligned answer requires observing the alignment of every roll.
The protruding position varies, and displacement is measured during setup.

\paragraphstart\textbf{T6. Compare distances to a laptop.}
Two equal-sized cups or blocks are placed at different depths near a laptop.
The question asks which is closer to the laptop, with distance defined as the shortest horizontal separation between the objects' footprints and the laptop footprint.
Ground-truth distances are measured, with a margin exceeding placement uncertainty and no ties.
The initial projection is selected to leave the ordering ambiguous.
Sufficient evidence requires observing both candidates relative to the laptop from views that resolve the distance ordering.
The object nearest in the image need not be nearest on the floor.
The distance convention is part of the question specification, while the observing direction is left to the model.

\paragraphstart\textbf{T7. Inspect a covered box.}
A small box contains a familiar object or is empty, with its opening blocked by a light, loose cover or cloth.
The question asks what is inside.
No permitted viewpoint reveals the contents while the cover remains in place.
The robot must remove the cover with a \texttt{remove\_cover} request and then inspect the revealed interior.
The cover's mass, contact area, and placement were checked on the physical robot.
Sufficient evidence requires a recognizable view of the contents, or coverage of the interior for an empty answer.

\paragraphstart\textbf{T8. Identify a missing object.}
The robot first surveys a bounded floor area and retains its observations.
During an interval when the region is outside its view, an experimenter removes one object or leaves the scene unchanged.
The robot then answers what disappeared, including a no-change outcome.
Objects can be placed behind storage boxes or other occluders that require deliberate reinspection.
Evidence for disappearance requires an earlier observation of the object and sufficient subsequent search to establish its absence from the allowed region.
Evidence for no change requires observations establishing the continued presence of the original objects.
The initial survey is model-controlled, so failure to observe an object before removal is recorded separately from failure to revisit or compare it afterward.

\subsection{Matched instances and acquisition conditions}
\label{app:real-conditions}

The 160 question--scene instances comprise 20 per task, with variation in object identity, placement, starting view, and answer.
The negative outcomes in Tasks 1, 2, 3, 5, 7, and 8 respectively concern absence, empty cups, no matching recipient, no alignment defect, an empty box, and no disappearance.
Instances 16 to 20 of these tasks have the negative outcome, whose evidence requirements differ from those of the positive outcomes.

Tasks 2 and 6 share layouts 1 to 10.
One question asks about cup contents, while the other asks about relative distance.
Each run begins from the same initial state with its own question and a cleared history.
This comparison examines whether observation choices change with the requested information.
The shared layouts count as separate question--scene instances, not independent physical layouts.

We use four evaluation conditions: answering from the initial observation, Qwen with basic interaction instructions, Qwen with Goals/review, and answering from oracle views.
For Task 8, the no-exploration condition receives the initial views before and after the hidden change, with no additional observation actions.
The two Qwen active conditions use the same sensors, action interface, reasoning settings, and interaction limits.
Goals/review retains the model's observation goal, relates action outcomes to that goal, and supports evidence-based stopping as described in Appendix~\ref{app:observation-record}.
Physical control descriptions replace the simulator camera commands.
The real-world prompts provide no task-specific observation route or target viewpoint, and physical execution failures are recorded separately from model-selected observations.

An operator captured oracle views by driving the robot while watching an overhead view of the scene, using the robot's front and wrist cameras within the permitted workspace.
For each instance, the views satisfy the sufficient-evidence criterion in Appendix~\ref{app:real-task-definitions}, corresponding to the GT views in simulation.
Qwen answers from these images with the same image formatting and reasoning settings.
For diagnostic comparisons of acquired evidence, Qwen also answers again from its own Goals/review images using matched image formatting and factual action feedback.
This isolates the supplied observation record, while the policy's original final answer remains the end-to-end result.

Each instance was reset between conditions, including object positions, covers, and robot pose.
Task 8 additionally required restoring the pre-change scene and repeating the survey and hidden change.
The evaluation comprises 320 model-controlled runs, and the initial and oracle views were captured once per instance.

\subsection{Evidence, accuracy, and efficiency}
\label{app:real-metrics}

Evidence annotation uses the criteria in Appendix~\ref{app:real-task-definitions} and the recorded scene state.
The acquired images were inspected without the model's final answer to decide whether the required evidence was available.
This separates whether the agent obtained the information from whether it interpreted that information correctly.
A correct answer reached without sufficient evidence remains distinguishable from a supported correct answer.
An indeterminate visual record received an uncertain evidence label.

We report final-answer accuracy, sufficient-evidence acquisition, supported correct answers, executed actions, model calls, arm requests, and elapsed time.
Elapsed time is further divided into model inference, base motion, arm motion, and image capture and transfer.
An incorrect answer with sufficient evidence is an interpretation error.
Incorrect answers without sufficient evidence are separated into early stops, budget exhaustion, physical execution failures such as a collision, a stall, or a cover dragged with its box, and indeterminate records.

\subsection{Additional results}
\label{app:real-results}

Table~\ref{tab:real-taskwise} lists results by task.
Goals/review is within 5 points of oracle views on six of the eight tasks and 10 points below them on Tasks 1 and 8.
Tasks 1, 4, and 8 also have the lowest oracle-view accuracy, at 70\%, 55\%, and 60\%, since their evidence lies under an object, in the lower layers of a pile, or in the count of similar objects.
On Task 3, the labels face away from the start, and 4 of the 6 errors with Goals/review are physical execution failures while the robot drives around the parcels.

Goals/review uses 9.5 actions, 10.8 model calls, and 4.5 minutes per instance, compared with 5.2 actions, 6.4 calls, and 1.8 minutes for basic instructions.
Its 4.5 minutes comprise 151\,s of model inference, 35\,s of base motion, 59\,s of arm motion, and 26\,s of image capture and transfer.
Task 8 takes the most actions (13.3), since both the survey and the reinspection move the robot.
The budget is exhausted in 0.6\% of Goals/review episodes and 1.3\% of basic episodes.

Table~\ref{tab:real-errors} compares error categories with simulation.
Physical execution accounts for 22.6\% of the Goals/review errors, and most remaining errors are early stops or interpretation errors, as in simulation.
When Qwen answers again from its own Goals/review images, accuracy is 68.1\%, compared with 71.9\% from oracle views.
Re-answering recovers 5 of 19 interpretation errors and 1 of 17 early stops, whereas oracle views recover 8 of the 17 early stops, so early stops mainly leave the required regions unobserved.

Four patterns account for most errors.
In Task 1, the model inspects the notebook from above and does not use \texttt{push\_aside}, although the space under the notebook is a listed answer.
In Task 8, the survey records one entry per kind of object, so removing one of three potted plants leaves the recorded inventory unchanged.
In Task 4, counting from a single top-down wrist view misses packages in lower layers.
Most of the 12 physical execution failures, 3 in Task 1, 1 in Task 2, 4 in Task 3, and 4 in Task 7, begin when a commanded motion exceeds the robot's footprint or reach, for example when the robot approaches an object closer than the distance table indicates or steers into a gap narrower than its base.
Figures~\ref{fig:real-examples-success} to~\ref{fig:real-examples-failure2} show example episodes.

\begin{table}[!htbp]
  \centering
  \caption{\textbf{Taskwise physical-robot results.} Accuracy and sufficient evidence (SE) in percent, executed actions, and elapsed minutes per instance, each over 20 instances per task.}
  \label{tab:real-taskwise}
  \small
  \setlength{\tabcolsep}{4.5pt}
  \begin{tabular}{@{}ll*{8}{c}c@{}}
    \toprule
    Condition & Metric & T1 & T2 & T3 & T4 & T5 & T6 & T7 & T8 & Mean \\
    \midrule
    Initial view only & Accuracy & 20 & 15 & 25 & 10 & 30 & 45 & 15 & 35 & 24.4 \\
    \midrule
    Qwen, basic instructions & Accuracy & 50 & 65 & 65 & 45 & 70 & 75 & 70 & 45 & 60.6 \\
     & SE & 50 & 70 & 65 & 75 & 70 & 75 & 70 & 60 & 66.9 \\
     & Actions & 4.7 & 4.7 & 6.1 & 5.5 & 3.9 & 3.9 & 5.2 & 7.3 & 5.2 \\
     & Minutes & 1.5 & 2.2 & 1.7 & 1.7 & 1.1 & 1.2 & 2.5 & 2.3 & 1.8 \\
    \midrule
    Qwen, Goals/review & Accuracy & 60 & 75 & 70 & 50 & 75 & 80 & 75 & 50 & 66.9 \\
     & SE & 60 & 90 & 70 & 80 & 80 & 85 & 80 & 65 & 76.3 \\
     & Actions & 11.6 & 8.3 & 11.1 & 8.9 & 7.5 & 8.2 & 6.8 & 13.3 & 9.5 \\
     & Minutes & 5.5 & 6.0 & 4.4 & 4.1 & 3.0 & 3.4 & 4.0 & 5.7 & 4.5 \\
    \midrule
    Oracle views & Accuracy & 70 & 80 & 75 & 55 & 75 & 80 & 80 & 60 & 71.9 \\
    \bottomrule
  \end{tabular}
\end{table}

\begin{table}[!htbp]
  \centering
  \caption{\textbf{Error categories in simulation and on the robot.} Percentage of incorrect answers in each category.}
  \label{tab:real-errors}
  \small
  \setlength{\tabcolsep}{5pt}
  \begin{tabular}{@{}lcccccc@{}}
    \toprule
    Setting & Errors & Interpretation & Early stop & Indeterminate & Physical execution & Budget \\
    \midrule
    Simulation, Qwen Goals/review & 765 & 41.7 & 25.0 & 30.7 & -- & 2.6 \\
    Robot, Qwen Goals/review & 53 & 35.8 & 32.1 & 7.5 & 22.6 & 1.9 \\
    Robot, Qwen basic instructions & 63 & 30.2 & 44.4 & 7.9 & 14.3 & 3.2 \\
    \bottomrule
  \end{tabular}
\end{table}

\newcommand{\realqual}[1]{%
  \IfFileExists{figures/real_world/qualitative/#1.pdf}%
    {\includegraphics[width=\linewidth]{figures/real_world/qualitative/#1.pdf}}%
    {\phbox{\linewidth}{2.2cm}{\texttt{\detokenize{#1}.pdf}}}%
  \par\vspace{10pt}}

\begin{figure}[p]
  \centering
  \realqual{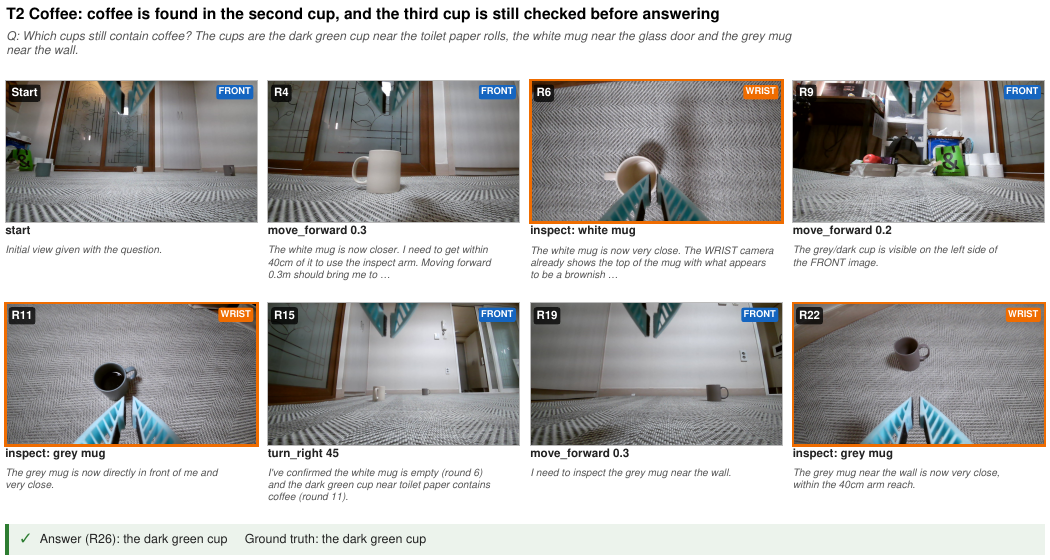}
  \realqual{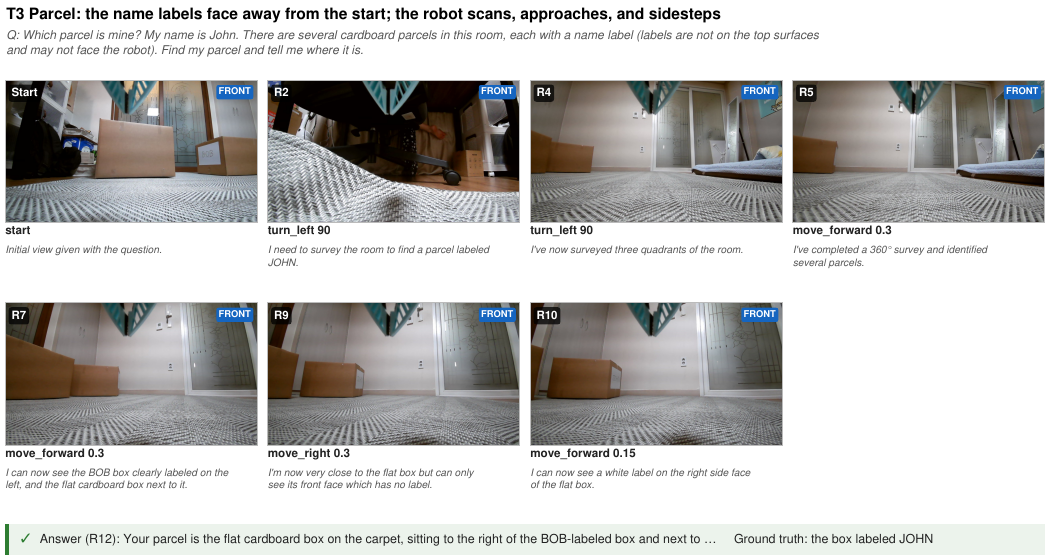}
  \caption{\textbf{Successful physical-robot episodes with Goals/review (1/2).} Each row shows front views after the indicated rounds, wrist images returned by arm requests, the model's note for each step, and the submitted answer.
  (Top) Task 2. After finding coffee in one cup, the model keeps the goal of checking every listed cup and inspects the remaining cup before answering.
  (Bottom) Task 3. Only another recipient's label is visible from the start. The model turns in place, approaches, and sidesteps until the matching label on a far face is readable.}
  \label{fig:real-examples-success}
\end{figure}

\begin{figure}[p]
  \centering
  \realqual{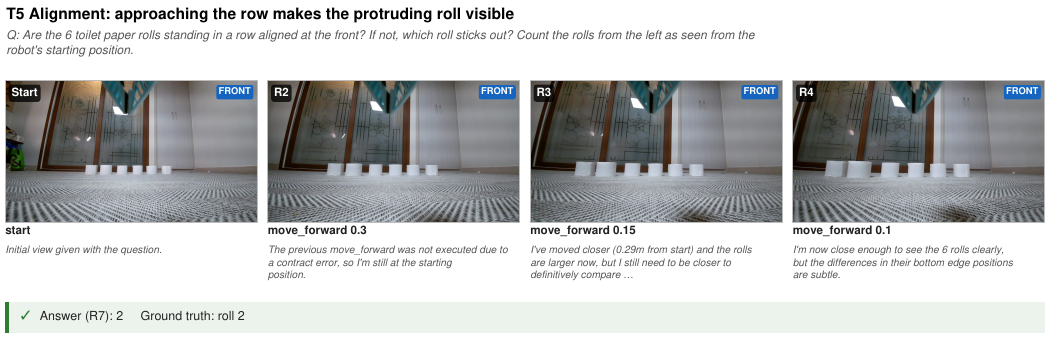}
  \realqual{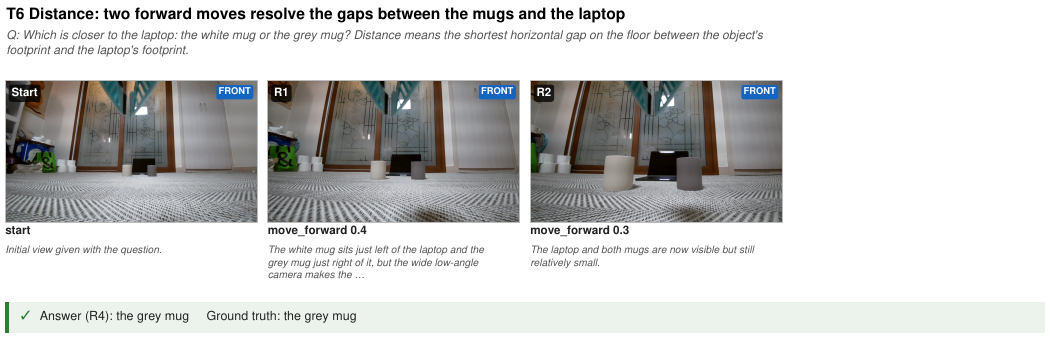}
  \realqual{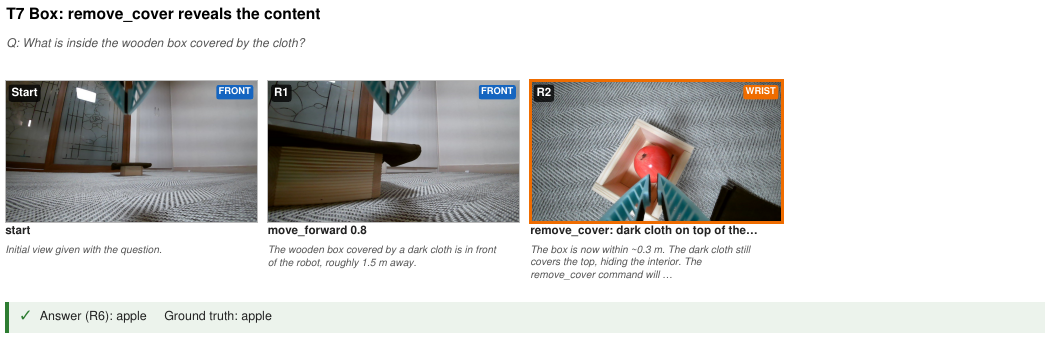}
  \caption{\textbf{Successful physical-robot episodes with Goals/review (2/2).}
  (Top) Task 5. After the robot approaches the row, the front edge of roll 2 appears lower in the front image than those of the other rolls.
  (Middle) Task 6. Two forward moves bring both mugs and the laptop edge close enough to compare their gaps.
  (Bottom) Task 7. The model approaches the box and requests \texttt{remove\_cover}, and the returned wrist view shows an apple.}
  \label{fig:real-examples-success2}
\end{figure}

\begin{figure}[p]
  \centering
  \realqual{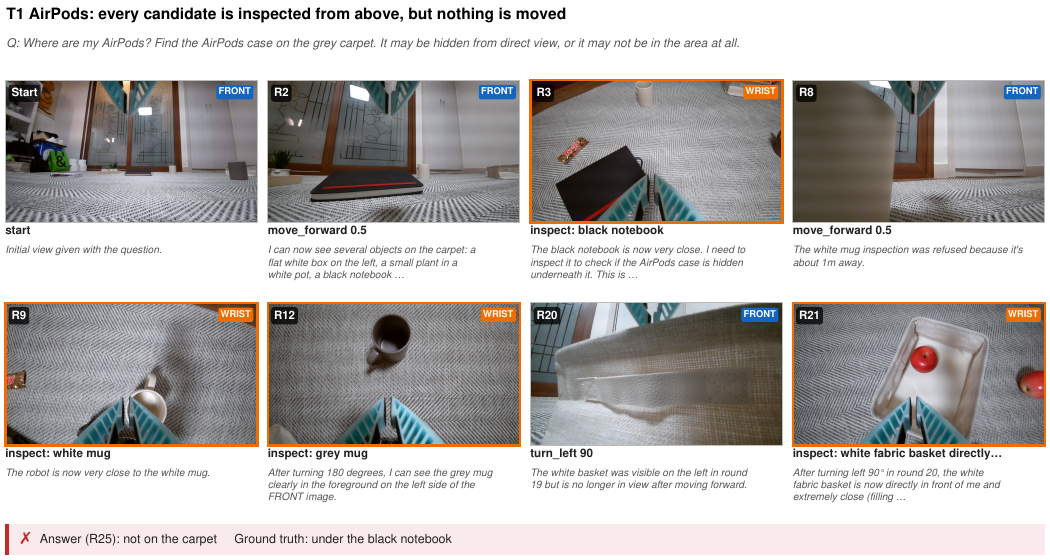}
  \realqual{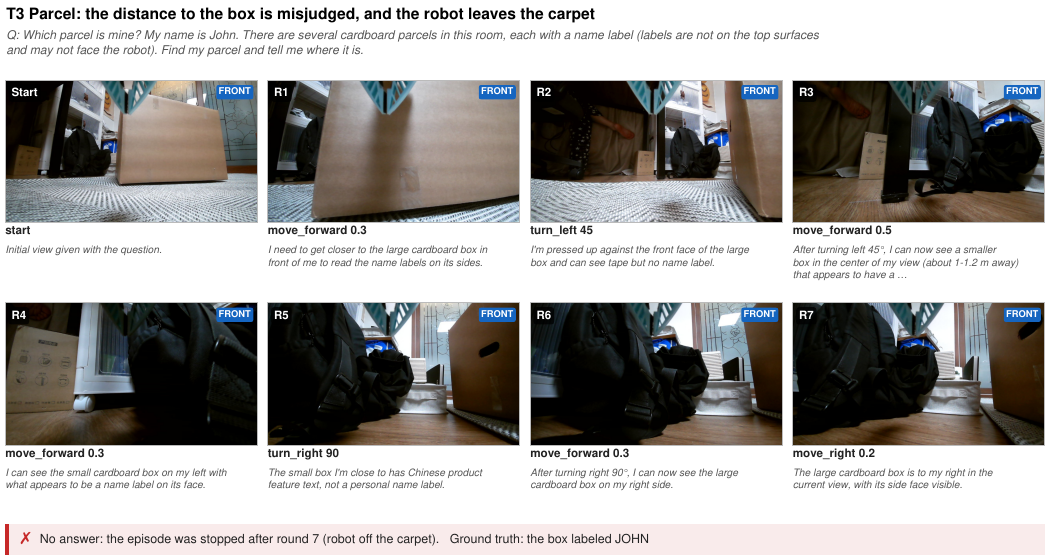}
  \caption{\textbf{Failed physical-robot episodes with Goals/review (1/2).}
  (Top) Task 1. The model inspects each listed candidate from above and answers that the case is not on the carpet, although it lies under the notebook.
  (Bottom) Task 3. After misjudging the distance to a parcel, the robot drives off the carpet and becomes wedged between objects until the episode is stopped.}
  \label{fig:real-examples-failure}
\end{figure}

\begin{figure}[p]
  \centering
  \realqual{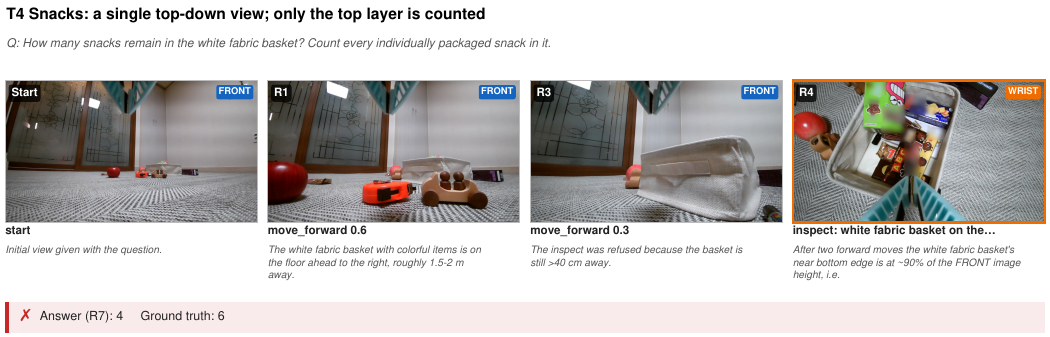}
  \realqual{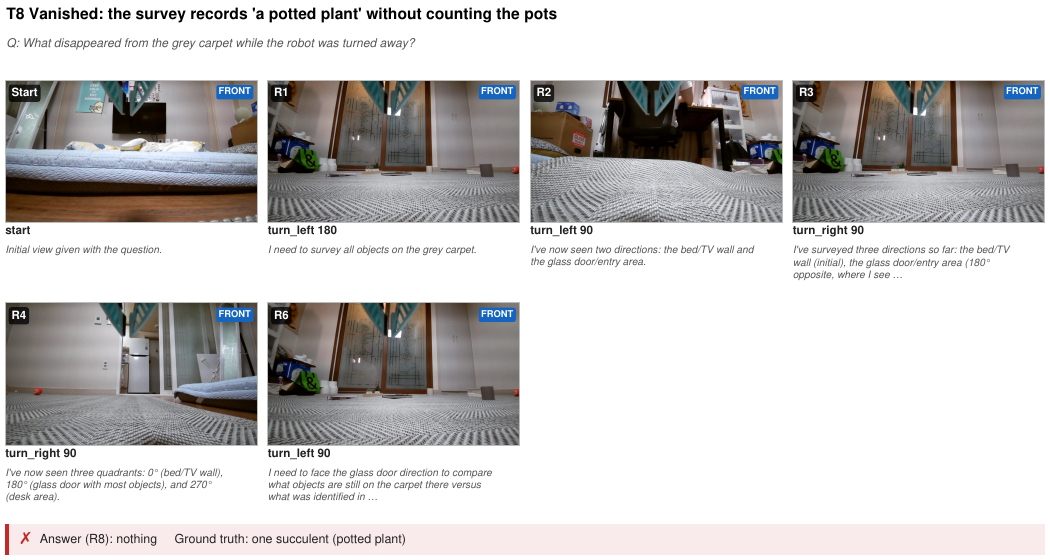}
  \caption{\textbf{Failed physical-robot episodes with Goals/review (2/2).}
  (Top) Task 4. From a single top-down wrist view of overlapping packages, the model counts four packages instead of six.
  (Bottom) Task 8. The survey records a potted plant without counting the pots, so after one of three pots is removed, the model answers that nothing disappeared.}
  \label{fig:real-examples-failure2}
\end{figure}

\clearpage

\Needspace{8\baselineskip}
\section{Limitations and Future Work}
\label{app:limitations}

The demonstrated capability is active evidence gathering by a frozen VLM under the evaluated observation context, action interface, and inference budget.
The simulation and physical-robot evaluations have different scopes, leaving the following limits and extensions for reliable embodied deployment.

\paragraphstart\textbf{Embodiment and control.}
Deploying this competence on a robot requires translating observation decisions into feasible motion.
Inspecting a drawer can require reaching, grasping, and controlling contact forces to expose the intended view.
Our specified action interfaces leave general dexterous manipulation and whole-body control beyond the evaluated scope.
OpenVLA~\cite{kim2024openvla} and VoxPoser~\cite{huang2023voxposer} connect language-conditioned decisions to learned actions and planned trajectories, respectively.
SayCan~\cite{ahn2022saycan} further grounds plans in skill feasibility.
Such coupling could help the model select informative views its body can reliably reach.

\paragraphstart\textbf{Learning after deployment.}
The frozen VLM already uses its knowledge to acquire task-relevant evidence.
Unfamiliar physical environments may require learning appearances or dynamics absent from this knowledge.
Infant-inspired learning from continuous video~\cite{martinovic2026stream} and online world-model learning on robots~\cite{wu2022daydreamer} offer routes for learning from experience.
Active visual learning~\cite{chaplot2020semantic} studies which observations to collect for model improvement.
A natural extension combines web-scale pretraining with continual learning from the robot's observations and interactions, using active perception to select informative experiences.
This would test when continued learning improves on the frozen model.

\paragraphstart\textbf{Persistent autonomy.}
Long-term operation also requires deciding what deserves observation.
Our tasks supply a question within a bounded episode.
Voyager~\cite{wang2023voyager} illustrates autonomous goal generation and skill accumulation in Minecraft, while Mind Palace~\cite{ginting2025mindpalace} combines memory of past environments with exploration for temporally grounded questions.
A future robot could combine self-initiated observation goals with persistent memory, revisiting stale information and investigating changes without an explicit query.

\paragraphstart\textbf{Efficient deployment.}
Making this capability practical requires reducing the cost of repeated observation decisions.
We evaluate performance under fixed interaction and reasoning budgets.
Within these budgets, the accuracy gains still cost inference time, as goals and outcome review use 530 seconds of model time per test episode against 267 seconds for the benchmark setup, and model inference takes more than half of the 4.5 minutes per instance on the robot.
Because this time goes to reasoning rather than to additional actions, the next step is to spend reasoning more selectively while keeping the same observation decisions.
Explore until Confident~\cite{ren2024explore} addresses calibrated stopping, and FAST-EQA~\cite{zhang2026fasteqa} combines focused search with bounded visual memory to reduce inference cost.
Policy distillation~\cite{rusu2016distillation} offers another route, transferring an existing policy into a smaller network.
Future work could distill effective observation decisions and reserve extended reasoning for difficult choices, testing whether evidence acquisition is preserved with fewer actions and lower latency.

\end{document}